\documentclass[11pt]{article}

\usepackage[]{acl}

\usepackage{times}
\usepackage{latexsym}
\usepackage[T1]{fontenc}
\usepackage[utf8]{inputenc}
\usepackage{microtype}
\usepackage{inconsolata}
\usepackage{enumitem}
\usepackage{amsmath}
\usepackage{subcaption}
\usepackage{adjustbox}
\usepackage{booktabs}
\usepackage{makecell}
\usepackage{multirow}
\usepackage{graphicx}
\usepackage{array}
\usepackage{xcolor}
\usepackage{url}
\usepackage{tabularx}
\usepackage[most]{tcolorbox}
\usepackage{ragged2e}
\usepackage{float}
\usepackage{xspace}

\tcbset{
    promptstyle/.style={
        enhanced,
        colback=gray!5,
        colframe=black!65,
        colbacktitle=black!75,
        coltitle=white,
        boxrule=0.6pt,
        arc=1.5mm,
        outer arc=1.5mm,
        left=3mm,
        right=3mm,
        top=2.5mm,
        bottom=2.5mm,
        boxsep=0mm,
        fonttitle=\small\bfseries,
        fontupper=\small,
        before upper={
            \RaggedRight
            \setlength{\parindent}{0pt}
        }
    }
}

\newcommand{\missingfig}[1]{%
  \fbox{\begin{minipage}[c][0.18\textheight][c]{0.95\linewidth}
  \centering Missing figure file:\\[2pt]
  \texttt{\detokenize{#1}}
  \end{minipage}}%
}
\newcommand{\figinclude}[2][]{%
  \IfFileExists{#2}{\includegraphics[#1]{#2}}{\missingfig{#2}}%
}

\newcommand{\methodname}{COVER-Probe\xspace}
\newcommand{\benchmarkname}{COVER-DDI\xspace}
\newcommand{\foneans}{$F1_{no\_abst}$\xspace}
\newcommand{\foneabs}{$F1_{abst\_err}$\xspace}
\newcommand{\foneansbf}{$\mathbf{F1_{no\_abst}}$\xspace}
\newcommand{\foneabsbf}{$\mathbf{F1_{abst\_err}}$\xspace}

\title{\benchmarkname: A Coverage-Stratified Evaluation of LLM-Based Drug–Drug Interaction Verification}

\author{%
  Yao Li$^\diamondsuit$ \enskip Zhuang Li$^\diamondsuit$ \enskip Minh-Vuong Nguyen$^\diamondsuit$ \enskip Mahsa Ghorbanali$^\heartsuit$ \enskip Xikun Zhang$^\diamondsuit$ \enskip Fatemeh Shiri$^\diamondsuit$ \\
  $^\diamondsuit$ School of Computing Technologies, RMIT University, Australia \\
  $^\heartsuit$ Monash University, Australia \\
  \texttt{S4259092@student.rmit.edu.au}\\
  \texttt{fatemeh.shiri@rmit.edu.au}%
}

\begin{document}
\maketitle

\begin{abstract}
Knowledge graphs (KGs) increasingly ground LLM-based drug--drug interaction
(DDI) verification, yet a missing relation may indicate no interaction or
missing evidence. We propose \textbf{\benchmarkname}, a label-audited 931-pair
benchmark spanning four DrugBank coverage regimes, to evaluate prediction and
abstention across ten methods and five LLMs. A regime-only rule reaches
held-out MCC 0.543, showing that aggregate scores mix discrimination with
coverage-dependent label priors. Direct records raise recall of documented
interactions, while known-entity/missing-relation cases remain difficult under
the tested interventions. Without direct records, the coverage-aware probe lowers answered risk by
selecting easier cases rather than improving predictions on shared cases.
We report coverage and label
priors, within-regime discrimination and prior baselines, answered-case and
abstention-as-error scores, and comparisons on shared cases and at matched
coverage. Code is available at
\url{https://github.com/yaoli2022/COVER-DDI}.
\end{abstract}

\section{Introduction}
\label{inro}

Drug--drug interactions (DDIs) can cause toxicity, reduced efficacy, or other
harm~\cite{wishart2018drugbank}, making reliable interaction verification
important for clinical safety~\cite{yu2021sumgnn}. Because the space of
possible drug pairs is too large to test exhaustively, computational DDI
verification has become an important component of drug-safety analysis
~\cite{wang2024knowddi}.

\begin{figure}[t]
    \centering
    \figinclude[width=0.98\columnwidth]{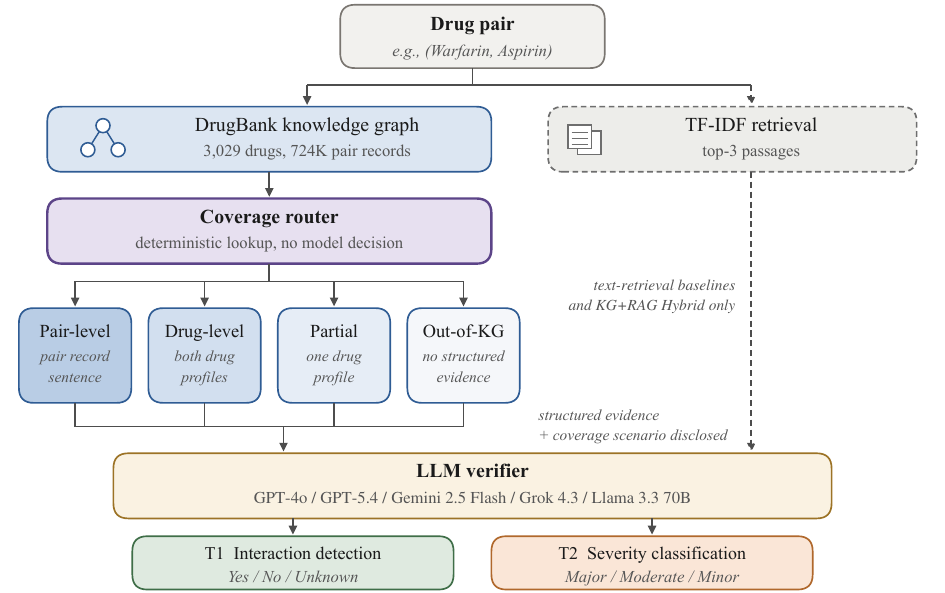}
    \caption{Overview of the coverage-aware DDI verification architecture.}
    \label{fig:architecture}
\end{figure}

Large language models (LLMs) provide a flexible way to verify DDIs using
pharmacological knowledge acquired during pre-training
~\cite{singhal2023medpalm,devito2025llmddi,sicard2025llmddi}, but this
knowledge may be incomplete or outdated. Grounding LLMs in curated resources
such as DrugBank~\cite{wishart2018drugbank} can help, but introduces an
evaluation issue that is often overlooked: the KG does not provide the same
evidence for every drug pair. Some pairs have a direct interaction record,
others have both drugs represented but no relation between them, and others
have only partial or no structured evidence.

These coverage differences change what each evaluation instance tests.
A direct record provides pair-specific evidence, whereas a missing relation
requires reasoning under incomplete evidence or reliance on parametric
knowledge. Yet existing DDI benchmarks
~\cite{wishart2018drugbank,tatonetti2012twosides,zitnik2018biosnap,shen2025ddiben}
largely report aggregate performance across these cases. K-Paths
~\cite{abdullahi2025kpaths} analyses queries by KG connectivity, but does not
evaluate distinct evidence-coverage regimes. Aggregate scores can therefore
conflate retrieving information already present in the KG, reasoning when
evidence is incomplete, and selectively declining to answer. This matters because an absent KG relation may reflect either non-interaction
or missing evidence; treating it as negative imposes a closed-world
assumption~\cite{yang2022rethinking}.

We study KG coverage as a hidden evaluation variable using
\textbf{\benchmarkname}, a coverage-stratified diagnostic benchmark. Derived from DDInter
~\cite{tian2025ddinter2}, it contains 931 drug pairs across four DrugBank
coverage regimes: \textit{Pair-level}, with a direct pair record;
\textit{Drug-level}, with both drugs represented but no pair record;
\textit{Partial}, with only one drug represented; and
\textit{Out-of-KG}, with neither represented. \benchmarkname evaluates interaction
detection together with explicit abstention, separating answered-case
performance from performance over the full evaluation set. All candidate
negatives were screened against the frozen fourteen-file DDInter download;
pairs with direct DrugBank records underwent automated cross-source verification
(Section~\ref{sec:label-reliability}).

Across five LLMs and ten verification methods, we identify three findings.
First, aggregate scores mix discrimination with coverage-dependent label
priors, as shown by the strong held-out performance of a regime-only rule.
Second, direct records raise recall of documented interactions, while cases
with both entities represented but no pair relation remain difficult under
the tested prompt, evidence, and retrieval interventions. Third, across
cases without direct records, the coverage-aware probe reduces pooled
answered risk relative to LLM-only through case selection. With LLM-only
predictions held fixed, the probe selects lower-error cases than random
selection matched by model and regime; shared-case comparisons show no
detectable accuracy gain.

To make these effects measurable (Figure~\ref{fig:architecture}), we use \textbf{\methodname} as a
\emph{diagnostic probe}. It identifies the
coverage regime, provides the evidence supported by that regime, and discloses
the coverage status to the LLM. Controlled ablations then separate the effect
of coverage wording from other prompt and formatting choices.

Our contributions are:
\begin{itemize}

\item \textbf{\benchmarkname}: a 931-pair, label-audited evaluation set
stratified across four DrugBank coverage regimes, with an auditable labelling
rule, abstention-aware scoring, and a 1{,}959-pair extension from the twelve
other first-level Anatomical Therapeutic Chemical (ATC) groups.

\item \textbf{A coverage-stratified analysis of LLM-based DDI verification}:
evaluation across five LLMs and ten methods, separating label-prior effects,
direct-record recall, and selective answering through within-regime,
fixed-prediction, and shared-case comparisons.

\item \textbf{A four-item reporting protocol for KG-grounded DDI evaluation}:
coverage regimes and label priors, within-regime discrimination and prior
baselines, answered-case and abstention-as-error scores, and shared-case and
matched-coverage comparisons.

\end{itemize}

\section{Related Work}

\paragraph{LLM-based DDI verification.}
DDI has been studied as supervised link prediction over biomedical KGs~\cite{zitnik2018decagon,wang2021ddi,yu2021sumgnn,wang2024knowddi,cheng2024transfol,jing2025h2gnndti}. Recent work instead uses LLMs for zero-shot or prompt-based verification, often with external evidence. Existing systems retrieve drug descriptions (TextDDI~\cite{zhu2023textddi}), local KG neighbourhoods (DDI-GPT~\cite{xu2024ddigpt}), multi-hop paths (K-Paths~\cite{abdullahi2025kpaths}), or analogous cases (CBR-DDI~\cite{liu2025cbrddi}); others judge in-context predictions (DDI-JUDGE~\cite{qi2025ddijudge}), combine DrugBank and PubMed (CROSSDDI~\cite{wang2026crossddi}), or generate DDI-event descriptions (PKAG-DDI~\cite{wang2025pkagddi}). Clinical studies further report over-alerting, hallucination, and run-to-run variation~\cite{devito2025llmddi,sicard2025llmddi,chase2026ajhp,blotske2025ddi}. These approaches differ in how evidence is retrieved and presented, but largely report aggregate performance, making it difficult to separate reasoning under incomplete evidence from gains due to relations already present in the grounding source.

\paragraph{DDI evaluation and KG coverage.}
Prior DDI benchmarks~\cite{tatonetti2012twosides,zitnik2018biosnap,wishart2018drugbank,wong2025ddicyp} and recent benchmarking studies~\cite{shen2025ddiben,jin2026openddi} do not condition performance on how much pair-specific evidence the backing KG contains. K-Paths~\cite{abdullahi2025kpaths} analyses KG connectivity, but does not report results across distinct coverage regimes. \benchmarkname instead treats KG coverage as an explicit evaluation variable, separating cases with a direct relation, known entities but a missing relation, partial evidence, and no structured evidence. DDI resources can also disagree: \citet{domian2025ddi}, for example, discard 23 of 80 medication lists because three commercial interaction checkers lack consensus. In \benchmarkname, DDInter provides labels while DrugBank provides grounding evidence, and the two are curated independently; we therefore treat cross-resource disagreement as part of the evaluation problem and audit cases where the two conflict.

\paragraph{Incomplete KGs, retrieval, and abstention.}
RAG augments LLMs with retrieved evidence~\cite{lewis2020rag,asai2024selfrag}, while adaptive methods decide when retrieval is needed~\cite{mallen2023trust,jeong2024adaptiverag}. KGQA methods typically reason over subgraphs or paths~\cite{jiang2023structgpt,wen2024mindmap,sun2024thinkongraph,nguyen-etal-2024-direct}, whereas work on incomplete KGs shows that graph-based reasoning can degrade when relevant knowledge is missing~\cite{xu2024gog,zhou2026brink}. Medical KG-RAG systems likewise identify missing entities and incomplete coverage as practical limitations~\cite{jiang2025hykge}, while treating an absent triple as false corresponds to the closed-world assumption~\cite{yang2022rethinking}. \benchmarkname differs by using \emph{coverage state itself} as a diagnostic variable: it asks how verification behaviour changes across naturally occurring evidence regimes rather than treating incompleteness only as a retrieval problem. This also makes abstention part of the evaluation, since retrieved context can suppress abstention even when evidence is insufficient~\cite{joren2024sufficient,wang2025astuterag}, while prompt wording can shift the abstention operating point~\cite{madhusudhan2025abstain,peng2025uaeval4rag}. We therefore score abstention explicitly~\cite{kamath2020selective}.

\section{The \benchmarkname Benchmark}
\label{sec:benchmark}

\benchmarkname is a diagnostic benchmark for zero-shot DDI verification that makes
KG coverage an explicit evaluation variable. It contains 931 label-audited
DDInter drug pairs~\cite{tian2025ddinter2}, each assigned one of four DrugBank
coverage regimes~\cite{wishart2018drugbank} that are introduced in Section~\ref{inro}.
\benchmarkname evaluates detection and abstention separately across these regimes.

\subsection{Task Formulation}
\label{sec:benchmark:task}

Each instance contains a drug pair $(d_A,d_B)$, a detection label
$y^{\mathrm{det}}$, and a coverage label $c$. We set $y^{\mathrm{det}}=1$ for
pairs with a documented interaction and $y^{\mathrm{det}}=0$ for pairs
unrecorded in the frozen download of all fourteen DDInter ATC files after
the label audit (Section~\ref{sec:label-reliability}). These DDInter-unrecorded
pairs are presumed negatives.

Given optional grounding evidence $\mathcal{I}$, a verifier produces
\begin{equation*}
    \mathcal{V}(d_A,d_B,\mathcal{I})
    \rightarrow
    \hat{y}^{\mathrm{det}}\in\{\text{Yes},\text{No},\text{Unknown}\},
\end{equation*}
where \text{Unknown} denotes abstention. DDInter severity grades of the
positive pairs, and the severity the verifiers state, are retained for a
secondary analysis (Appendix~\ref{app:severity_scoring}).

\subsection{Coverage-Stratified Construction}
\label{sec:benchmark:construction}

\paragraph{Data sources and sampling.}
DDInter~\cite{tian2025ddinter2} provides the primary evaluation labels, while
DrugBank~\cite{wishart2018drugbank} (release 5.1, exported 2026-03-05)
provides grounding evidence and coverage labels; the two resources are
therefore curated independently. We draw positive pairs from the DDInter
files for ATC groups B (Blood and blood-forming organs) and V (Various),
using them as a bounded diagnostic sample spanning all four coverage regimes.
Among graded pairs in these files, 41.8\% lack a direct DrugBank record,
compared with 36.0\% in the other twelve files
(Appendix~\ref{app:dataset_sampling}). We stratify sampling by regime to
observe rare coverage states,
and assess whether the patterns recur in the other twelve ATC groups
(Appendix~\ref{app:robustness}). We construct negative candidates by
randomly pairing drugs from the positive sets and retaining pairs absent from
both sampled files. Full details are given in Appendix~\ref{app:kg_construction}.

\paragraph{Coverage labelling.}
Let $\mathcal{P}$ be the set of retained DrugBank interaction pairs and
$\mathcal{E}$ the set of drugs appearing in at least one retained interaction
record. Coverage is assigned deterministically as

\begin{small}
\begin{equation*}
\phi(d_A,d_B)=
\begin{cases}
\textsc{Pair-level}
    & \{d_A,d_B\}\in\mathcal{P},\\
\textsc{Drug-level}
    & d_A,d_B\in\mathcal{E},
      \ \{d_A,d_B\}\notin\mathcal{P},\\
\textsc{Partial}
    & d_A\in\mathcal{E}\oplus d_B\in\mathcal{E},\\
\textsc{Out-of-KG}
    & d_A,d_B\notin\mathcal{E}.
\end{cases}
\end{equation*}
\end{small}

These regimes describe \emph{what evidence the KG contains}. In particular, \textsc{Drug-level}
isolates the known-entity/missing-relation setting that would be hidden by
aggregate evaluation.

\paragraph{Dataset characteristics.}
Table~\ref{tab:dataset_scenario} summarizes the benchmark after the label
audit. The regimes have very different label priors: every
\textsc{Pair-level} pair is positive, as are
83.2\% of
\textsc{Out-of-KG} and 72.3\%
of \textsc{Partial} pairs, against 32.1\%
of \textsc{Drug-level} pairs. Regime and label prior are therefore confounded
by construction, so we report results within regimes and against label-prior
baselines rather than interpreting aggregate scores alone.

\begin{table}[t]
\centering
\small
\resizebox{\columnwidth}{!}{%
\begin{tabular}{@{}lrrr|rrr@{}}
\toprule
& \multicolumn{3}{c|}{\textbf{Main set}}
& \multicolumn{3}{c}{\textbf{Extension set}} \\
\cmidrule(lr){2-4}\cmidrule(lr){5-7}
\textbf{Regime} & \textbf{Pairs} & \textbf{Pos.} & \textbf{Neg.}
& \textbf{Pairs} & \textbf{Pos.} & \textbf{Neg.} \\
\midrule
\textsc{Pair-level} & 240 & 240 & 0 & 739 & 739 & 0 \\
\textsc{Drug-level} & 265 & 85 & 180 & 720 & 285 & 435 \\
\textsc{Partial} & 325 & 235 & 90 & 368 & 157 & 211 \\
\textsc{Out-of-KG} & 101 & 84 & 17 & 132 & 120 & 12 \\
\midrule
All & 931 & 644 & 287 & 1{,}959 & 1{,}301 & 658 \\
\bottomrule
\end{tabular}%
}
\caption{
Scored pairs by DrugBank coverage regime after the label audit
(Section~\ref{sec:label-reliability}). The main set samples ATC groups B and V;
the extension set samples the other twelve first-level ATC groups.
\textsc{Pair-level} contains no negative pair in either set. Every pair is
evaluated by each of the five main LLMs.
}
\label{tab:dataset_scenario}
\end{table}

\subsection{Label Audit}
\label{sec:label-reliability}

The benchmark contains 931 scored pairs: 644 positives and 287
DDInter-unrecorded presumed negatives
(Table~\ref{tab:dataset_scenario}). Thirty positive pairs required
cross-resource verification because they were unrecorded in the sampled
DDInter files although DrugBank contains a direct interaction record. We
retain such pairs as positive only when supported by a graded record in the
frozen fourteen-file DDInter release, a Drugs.com~\cite{drugscom2025interactionchecker} interaction entry, or an FDA~\cite{fda_drugsatfda}
label explicitly naming the other drug. All 30 retained pairs satisfy this
rule. Of the original 995 sampled pairs, the other 63 direct-record conflicts
and one additional pair with only an Unknown-grade DDInter record remained
unresolved and were excluded, leaving 931 scored pairs.
Appendix~\ref{app:discordant} reports the evidence policy and pair-level
provenance.

\section{Coverage-Aware Diagnostic Probing}
\label{sec:method}

\benchmarkname makes KG coverage observable at evaluation time, but this does not
show whether explicitly communicating that coverage changes verifier behaviour.
To isolate this effect, we use \textbf{\methodname} as a
coverage-aware \emph{diagnostic probe}. The probe separates what the KG contains from what the LLM
concludes: it deterministically identifies the coverage regime, supplies only
the evidence supported by that regime, and explicitly discloses the coverage
status to the model. We test whether coverage awareness changes
prediction quality, evidence use, or the decision to abstain.

For each input pair $(d_A,d_B)$, \methodname performs three deterministic
routing steps:

\begin{enumerate}
    \item \textbf{Coverage detection}: DrugBank lookup assigns the pair to
    \textsc{Pair-level}, \textsc{Drug-level}, \textsc{Partial}, or
    \textsc{Out-of-KG}, using the definition in
    Section~\ref{sec:benchmark:construction}.

    \item \textbf{Evidence selection}: the probe provides only the DrugBank
    evidence supported by that regime. \textsc{Pair-level} receives the direct
    interaction description; \textsc{Drug-level} receives both drug profiles;
    \textsc{Partial} receives the available profile; and
    \textsc{Out-of-KG} receives no structured DrugBank evidence.

    \item \textbf{Coverage disclosure}: the selected evidence is paired with a
    regime-specific prompt that states what DrugBank does and does not contain
    for the queried pair.
\end{enumerate}

The prompts follow one common principle: the absence of a direct interaction
record is treated as missing evidence.
Full prompts are given in Appendix~\ref{app:prompts}.

\paragraph{Pair-level.}
The model receives the DrugBank interaction description and is told that a
direct pair record exists, while its clinical significance must still be
judged. The free DrugBank export provides no structured interaction type,
mechanism, or recommendation, so the interaction description is the
pair-specific evidence.

\paragraph{Drug-level.}
Both drug profiles are provided, including mechanism of action, metabolism, and
pharmacodynamics, each truncated to 400 characters, followed by up to five
documented interaction partners. The prompt explicitly distinguishes entity
coverage from relation coverage: DrugBank represents both drugs but contains no
direct record for the pair. This is the \emph{known-entity/missing-relation}
regime that later proves especially difficult.

\paragraph{Partial.}
Only the represented drug's profile is supplied. The prompt marks this evidence
as incomplete so that a one-sided profile is not interpreted as evidence that no
interaction exists.

\paragraph{Out-of-KG.}
No structured DrugBank evidence is supplied. The prompt states this explicitly,
and the model must rely on its parametric pharmacological and clinical
knowledge.

Detection and severity are predicted separately. The output schema also contains
a fixed coverage tier---\texttt{HIGH} for \textsc{Pair-level},
\texttt{MEDIUM} for \textsc{Drug-level}, \texttt{LOW} for
\textsc{Partial}, and \texttt{VERY\_LOW} for \textsc{Out-of-KG}. These values
encode the routing regime rather than calibrated model confidence and are not
used as prediction scores. TF-IDF retrieval is reserved for the retrieval
baselines and KG+RAG Hybrid, keeping the diagnostic probe separate from
unstructured retrieval.

\section{Diagnostic Experimental Setup}
\label{sec:experiments}

We study three questions: how much of aggregate performance reflects coverage
composition; where KG evidence helps and where it fails; and whether
coverage-aware gains reflect better predictions or selective answering.
Sections~\ref{sec:results:llm_underpredicts}--\ref{sec:results:routing}
address them in turn.

\subsection{Models}

We evaluate the main benchmark with five LLMs: GPT-4o
~\cite{openai2024gpt4ocard}, GPT-5.4~\cite{openai2026gpt54card},
Gemini 2.5 Flash~\cite{comanici2025gemini25pushingfrontier}, Grok 4.3
~\cite{xai2026models}, and the open-weight Llama 3.3 70B Instruct
~\cite{grattafiori2024llama3herdmodels}. Robustness experiments additionally
use Grok-4.6~\cite{xai2026grok46}, MiniMax-M3
~\cite{lai2026minimaxsparse}, Qwen3.8-Flash~\cite{qiu2026qwen38next},
and a second GPT-4o snapshot~\cite{openai2024gpt4ocard}. All models are
evaluated zero-shot at temperature 0. Gemini 2.5 Flash counts reasoning
tokens toward the output limit, so it runs without an output-token cap; all
9{,}310 of its main-run responses on the scored pairs end
normally. We report those
runs on all pairs. Served snapshots and output limits are
listed in Appendix~\ref{app:reproducibility}.

\subsection{Comparison Methods and Diagnostic Controls}

The main comparison spans ten methods representing different
ways of using, or not using, DrugBank evidence. Parametric baselines are
LLM-only~\cite{devito2025llmddi} and Self-verify
~\cite{madaan2023selfrefine}; text-retrieval baselines are TF-IDF RAG and
RAG+CoT~\cite{wei2022cot}; graph-based baselines are MindMap
~\cite{wen2024mindmap}, StructGPT~\cite{jiang2023structgpt}, and
K-Paths~\cite{abdullahi2025kpaths}; and KG+RAG Hybrid combines
coverage-conditioned evidence with retrieved passages. \methodname is included
as the controlled coverage-aware diagnostic probe, and Merged-label KG is a
variant of it that receives the same routed evidence but merges detection and
severity into one five-way label, changing the task wording, evidence block,
and record framing with it.

We further use prompt and routing ablations to isolate which aspects of explicit
coverage information affect model behaviour. Separate experiments adapt three
published DDI systems, including TextDDI~\cite{zhu2023textddi},
DDI-GPT~\cite{xu2024ddigpt}, and CBR-DDI~\cite{liu2025cbrddi}, to the
same evaluation protocol. Full prompts, retrieved evidence, ablation definitions,
and experimental batches are given in Appendices \ref{app:reproducibility}, ~\ref{app:prompts}, and \ref{app:retrieval}.

\subsection{Evaluation Metrics}
\label{sec:metrics}

Because abstention changes which cases are evaluated, no single metric is
sufficient. We therefore report three complementary views of performance.
\textbf{Answered-case quality} is measured with precision, recall, F1, and
Matthews correlation coefficient(MCC)~\cite{matthews1975mcc}, computed only
over non-abstained predictions. \textbf{Whole-set performance} includes recall
over all positive evaluations, Effective Reliability,
$\mathrm{ER}=(\text{correct}-\text{wrong})/N$
~\cite{feng2024abstain}, and abstention-as-error F1, where abstained positives
and negatives are scored as errors~\cite{kalai2025hallucinate}.
\textbf{Selective behaviour} is measured by coverage (answered fraction),
abstention rate, and the area under the risk--coverage curve (AURC)
~\cite{wen2025abstention}. Because the regimes differ in label prior, we report
the always-\texttt{YES} baseline on the full regime and compare each method's
answered-case F1 with that baseline evaluated on its answered subset. \textsc{Pair-level}, which has no negative pair,
is reported by recall and abstention only.

Rates pool the five LLMs. Intervals are 95\% percentile intervals from 5{,}000
paired bootstrap resamples of the 931 pairs~\cite{miller2024errorbars},
keeping all five evaluations of a pair together. 

\section{Diagnostic Findings}
\label{sec:results}

\subsection{Aggregate scores conflate coverage composition with discrimination}
\label{sec:results:llm_underpredicts}

Table~\ref{tab:main_results} pools the four regimes. \methodname and
Merged-label KG reach the highest answered-case F1
(0.884 and 0.923) and MCC
(0.656 and 0.696), but
answer fewer than half of the evaluations; scoring abstentions as errors lowers
their F1 to 0.488 and
0.521, against
0.678 for LLM-only. Across models, answered-case F1 ranges from
0.536--0.841 for LLM-only, 0.734--0.984 for \methodname, and
0.880--0.992 for Merged-label KG; their respective coverage ranges are
0.438--0.999, 0.154--0.939, and 0.202--0.727
(Appendix~\ref{app:per_model_results}).

\begin{table*}[t]
\centering
\small
\setlength{\tabcolsep}{4.2pt}
\renewcommand{\arraystretch}{1.0}
\begin{tabular}{ll|cccc|cc|c}
\toprule
\multirow{2}{*}{\textbf{Type}} & \multirow{2}{*}{\textbf{Method}} &
\multicolumn{4}{c|}{\textbf{Answered cases}} &
\multicolumn{2}{c|}{\textbf{Whole set}} &
\multirow{2}{*}{\textbf{Cov}} \\
\cmidrule(lr){3-6}
\cmidrule(lr){7-8}
& &
\textbf{P} &
\textbf{R} & \foneansbf &
\textbf{MCC} &
$\mathbf{R}_{\mathbf{all}}$ &
\foneabsbf &
\\
\midrule
\multirow{2}{*}{Parametric}
& LLM-only\citep{devito2025llmddi}
& 0.921 & 0.655 & 0.766 & 0.477
& 0.576 & 0.678 & 0.866 \\

& Self-verify\cite{madaan2023selfrefine}
& 0.895 & 0.664 & 0.763 & 0.445
& 0.606 & 0.702 & 0.905 \\
\midrule
\multirow{2}{*}{\makecell[l]{Text\\retrieval}}
& TF-IDF RAG~\cite{wei2022cot}
& 0.943 & 0.475 & 0.631 & 0.412
& 0.353 & 0.484 & 0.765 \\

& RAG+CoT\cite{wei2022cot}
& 0.927 & 0.632 & 0.752 & 0.436
& 0.331 & 0.410 & 0.493 \\
\midrule
\multirow{3}{*}{\makecell[l]{Graph\\retrieval}}
& MindMap\citep{wen2024mindmap}
& 0.935 & 0.489 & 0.643 & 0.401
& 0.441 & 0.585 & 0.907 \\

& StructGPT\cite{jiang2023structgpt}
& 0.937 & 0.710 & 0.808 & 0.571
& 0.590 & 0.702 & 0.848 \\

& K-Paths\cite{abdullahi2025kpaths}
& 0.913 & 0.633 & 0.748 & 0.456
& 0.598 & 0.708 & 0.937 \\
\midrule
\multirow{3}{*}{\makecell[l]{Coverage-\\aware}}
& KG+RAG Hybrid
& 0.935 & 0.628 & 0.752 & 0.536
& 0.438 & 0.577 & 0.757 \\

& Merged-label KG
& 0.963 & 0.886 & 0.923 & 0.696
& 0.466 & 0.521 & 0.461 \\

& \methodname
& 0.947 & 0.829 & 0.884 & 0.656
& 0.413 & 0.488 & 0.476 \\
\bottomrule
\end{tabular}
\caption{
Interaction detection pooled over five LLMs on the 931 scored pairs
(4{,}655 evaluations per method). P, R, \foneans, and MCC use answered cases;
$R_{\mathrm{all}}$ and \foneabs include unanswered cases, and
Cov is the answered fraction. Per-model scores appear in
Appendix~\ref{app:per_model_results}.
}
\label{tab:main_results}
\end{table*}

Merged-label KG changes the operating point relative to \methodname: it
abstains less on the positive-only \textsc{Pair-level} regime
(0.223 vs.\ 0.374) but answers fewer cases without a direct record
(coverage 0.351 vs.\ 0.423), where its answered-case MCC is higher
(0.601 vs.\ 0.555; Appendix~\ref{app:merged}). Because several design factors change together, this comparison does not isolate label merging.

Aggregate F1 is strongly shaped by the label prior: always answering
\texttt{YES} gives F1 0.818, although this full-set baseline is not directly
comparable with answered-case F1 because methods abstain on different pairs.
A rule using only the coverage regime reaches held-out F1 0.864 and MCC 0.543
(Appendix~\ref{app:coverage_only}), showing that aggregate scores mix coverage
composition with pair-specific discrimination.

\begin{figure}[t]
    \centering
    \figinclude[width=\columnwidth]{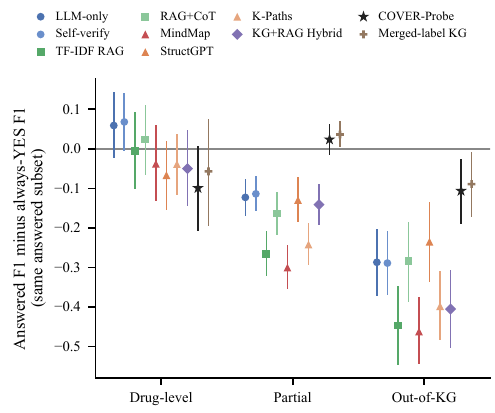}
    \caption{
    Answered-case F1 minus always-\texttt{YES} F1 on each method's own
    answered subset, pooled over five LLMs. Zero denotes the matched-subset
    prior baseline; \textsc{Pair-level} is omitted because it contains no
    negative pairs. See Appendix~\ref{app:baselines} for full-regime priors.
    }
    \label{fig:regime_prior}
\end{figure}

Within regimes, every method's MCC interval excludes zero where both labels
occur (Appendix~\ref{app:baselines}). Yet Figure~\ref{fig:regime_prior} shows
that answered-case F1 remains below the always-\texttt{YES} F1 on the same
answered subset for all ten conditions in \textsc{Out-of-KG} and eight in
\textsc{Partial}; only \methodname and Merged-label KG exceed it in
\textsc{Partial}. On \textsc{Drug-level}, LLM-only and Self-verify exceed this
baseline, whereas the two coverage-aware variants fall below it
(Table~\ref{tab:app_baselines}). This pattern shows that pooled F1 combines
discrimination with the label prior of each method's answered subset. We
compare within-regime MCC (Table~\ref{tab:scenario_mcc}): \methodname is below
LLM-only on \textsc{Drug-level} (0.281 vs.\ 0.379), but above it on
\textsc{Partial} (0.572 vs.\ 0.401) and \textsc{Out-of-KG}
(0.388 vs.\ 0.299). Class-balanced subsampling preserves the
\textsc{Drug-level} and \textsc{Partial} directions
(mean differences $-$0.106 and $+$0.144; Appendix~\ref{app:balanced}), so the
ranking change persists after controlling for class proportions.
\begin{table}[t]
\centering
\small
\resizebox{\columnwidth}{!}{%
\begin{tabular}{lccccc}
\toprule
& \multicolumn{2}{c}{\textbf{Pair-level}} &
\textbf{Drug-level} & \textbf{Partial} & \textbf{Out-of-KG} \\
\cmidrule(lr){2-3}
\cmidrule(lr){4-4}
\cmidrule(lr){5-5}
\cmidrule(lr){6-6}
\textbf{Method} & \textbf{R} & \textbf{Abst}
& \textbf{MCC} & \textbf{MCC} & \textbf{MCC} \\
\midrule
LLM-only       & 0.836 & 0.082 & 0.379 & 0.401 & 0.299 \\
Self-verify    & 0.833 & 0.068 & 0.350 & 0.395 & 0.273 \\
TF-IDF RAG     & 0.661 & 0.248 & 0.358 & 0.334 & 0.264 \\
RAG+CoT        & 0.809 & 0.432 & 0.363 & 0.344 & 0.349 \\
MindMap        & 0.737 & 0.108 & 0.319 & 0.297 & 0.244 \\
StructGPT      & 0.996 & 0.000 & 0.266 & 0.423 & 0.360 \\
K-Paths        & 0.982 & 0.001 & 0.230 & 0.344 & 0.267 \\
KG+RAG Hybrid  & 0.996 & 0.374 & 0.322 & 0.400 & 0.287 \\
Merged-label KG & 1.000 & 0.223 & 0.327 & 0.601 & 0.495 \\
\methodname    & 0.996 & 0.374 & 0.281 & 0.572 & 0.388 \\
\bottomrule
\end{tabular}%
}
\caption{
Detection by coverage regime, pooled over five LLMs. \textsc{Pair-level}
contains only positive pairs, so MCC is undefined; we report answered recall
(R) and abstention there. The other regimes report MCC on answered cases.
}
\label{tab:scenario_mcc}
\end{table}

\subsection{Direct records raise recall; missing relations remain unresolved}
\label{sec:results:recall_reduction}

Because all 240 scored \textsc{Pair-level} pairs are positive,
Table~\ref{tab:scenario_mcc}'s \textsc{Pair-level} column reports answered
recall, not positive--negative discrimination. Methods following the direct record achieve near-ceiling recall: 0.996 for
StructGPT, 0.982 for K-Paths, and 0.996 for \methodname, versus 0.836 for
LLM-only. The controlled evidence that direct records raise recall comes from masking
the record on the same 240 pairs. Replacing the direct record with the two drug
profiles lowers \methodname's recall from 0.996 to 0.716
($-$0.280 [$-$0.330, $-$0.233]) and raises its abstention from 0.358 to
0.498 (Appendix~\ref{app:record_masking}). As evidence presentation also changes, the estimate applies to the
implemented record-backed condition.

\begin{figure}[t]
    \centering
    \figinclude[width=\columnwidth]{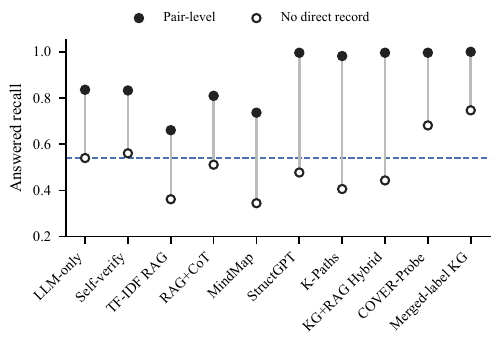}
    \caption{
    Answered recall of every method on \textsc{Pair-level} pairs and on the
    three regimes without a direct record, pooled over five LLMs.
    }
    \label{fig:direct_record}
\end{figure}

Across the three regimes without a direct record, TF-IDF RAG recalls 0.362 of
answered positives and MindMap 0.345, compared with 0.540 for LLM-only
(Figure~\ref{fig:direct_record};
Appendix~\ref{app:full_scenario_results}). The paired points in
Figure~\ref{fig:direct_record} show particularly large declines for two graph
methods: StructGPT's recall falls from 0.996 to 0.478 and K-Paths' from 0.982
to 0.406 when the queried edge is absent. LLM-only recall also falls from 0.836 to 0.540.
A complementary intervention expands the TF-IDF index from 300 to 724{,}360 records.
This lets every \textsc{Pair-level} query
retrieve its own record and raises TF-IDF RAG's \textsc{Pair-level} recall
from 0.661 to 1.000. Outside \textsc{Pair-level}, recall and FPR rise together,
from 0.362 to 0.518 and from 0.059 to 0.159, respectively, while the MCC
change is nonsignificant
(Appendix~\ref{app:full_corpus_retrieval}).

\begin{table*}[t]
\centering
\small
\setlength{\tabcolsep}{4.5pt}
\begin{tabular}{lcccccc}
\toprule
& \multicolumn{2}{c}{\textbf{\methodname}} &
\textbf{LLM-only} &
\multirow{2}{*}{\makecell{\textbf{Risk difference}\\\textbf{[95\% CI]}}} &
\multicolumn{2}{c}{\textbf{Cases both answer}} \\
\cmidrule(lr){2-3}\cmidrule(lr){4-4}\cmidrule(lr){6-7}
\textbf{Regimes} & \textbf{Cov} & \textbf{Risk} & \textbf{Risk} & &
\textbf{$N$} & \textbf{Error difference [95\% CI]} \\
\midrule
All regimes & 0.476 & 0.158 & 0.282 & $-$0.124 [$-$0.143, $-$0.105] & 2{,}178 & $-$0.050 [$-$0.067, $-$0.033] \\
\textsc{Pair-level} & 0.626 & 0.004 & 0.164 & $-$0.160 [$-$0.193, $-$0.130] & 727 & $-$0.139 [$-$0.170, $-$0.110] \\
\midrule
No direct record & 0.423 & 0.237 & 0.326 & $-$0.089 [$-$0.113, $-$0.066] & 1{,}451 & $-$0.005 [$-$0.024, $+$0.014] \\
\quad\textsc{Drug-level} & 0.438 & 0.279 & 0.259 & $+$0.021 [$-$0.020, $+$0.062] & 574 & $+$0.005 [$-$0.034, $+$0.044] \\
\quad\textsc{Partial} & 0.410 & 0.183 & 0.337 & $-$0.154 [$-$0.183, $-$0.124] & 664 & $-$0.011 [$-$0.030, $+$0.009] \\
\quad\textsc{Out-of-KG} & 0.428 & 0.287 & 0.464 & $-$0.176 [$-$0.241, $-$0.113] & 213 & $-$0.014 [$-$0.062, $+$0.032] \\
\bottomrule
\end{tabular}
\caption{
Selection versus accuracy, \methodname against LLM-only, pooled over five
LLMs. Risk is the error rate among answered evaluations; LLM-only's risk at
its own coverage equals its expected risk after random abstention to the
probe's coverage. The error difference compares the two on the evaluations
both answer. Differences are \methodname minus LLM-only; intervals resample
pairs. The risk contrast reflects both selection and prediction.
}
\label{tab:selection}
\end{table*}

The known-entity/missing-relation regime remains unresolved under the current
label prior and prompts. Only 32.1\% of \textsc{Drug-level} pairs are positive,
and the probe's \textsc{Drug-level} prompt states that no pair record exists
while assigning a \texttt{MEDIUM} coverage tier. Under these conditions,
\methodname's \textsc{Drug-level} sensitivity is 0.274 and MCC is 0.281,
compared with 0.486 and 0.379 for LLM-only. After balancing the classes by
subsampling, its MCC remains below LLM-only's
(difference $-$0.106, 95\% of draws in
[$-$0.163, $-$0.044]).

Two interventions shift \textsc{Drug-level} recall with different tradeoffs.
Explicitly stating that a
missing record is not negative evidence raises recall from 0.291 to 0.667,
while abstention rises from 0.564 to 0.904 and FPR from 0.061 to 0.342
(Appendix~\ref{app:druglevel_prompt_variants}). This rewrite produces a
high-recall, high-abstention operating point. In a separate controlled
experiment, retrieving documented interactions of analogous pairs raises
recall from 0.265 to 0.900, while abstention rises from 0.566 to 0.697 and FPR
from 0.076 to 0.752
(Appendix~\ref{app:druglevel_evidence}). This evidence package prioritizes
sensitivity at the cost of substantially more false positives.

Neither intervention produces a significant MCC improvement. Other prompt
rewrites, additional KG evidence, full-corpus retrieval, and relaxation of the
knowledge-base-only instruction are reported in
Appendix~\ref{app:druglevel}. The adverse \textsc{Drug-level} direction also
appears on \benchmarkname-Ext and three additional frontier models
(Appendix~\ref{app:robustness}).

\begin{figure}[t]
    \centering
    \figinclude[width=\columnwidth]{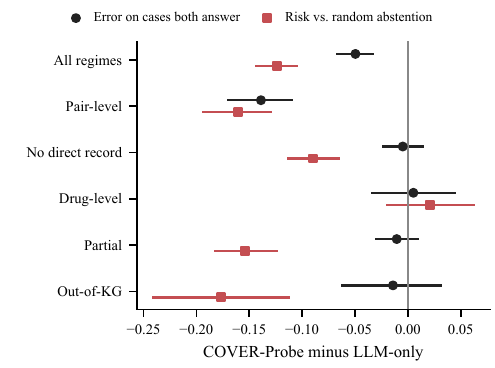}
    \caption{
    \methodname minus LLM-only by group of regimes: prediction error on
    evaluations both systems answer and risk on each system's selected
    answers. Bars are 95\% bootstrap intervals over pairs; the risk 
    contrast also changes which predictions enter
    the calculation.
    }
    \label{fig:selection}
\end{figure}

\subsection{Lower answered risk comes from case selection}
\label{sec:results:routing}

We separate case selection from prediction by applying the probe's answer mask
to fixed LLM-only predictions and comparing the systems on evaluations both
answer (Table~\ref{tab:selection}, Figure~\ref{fig:selection};
Table~\ref{tab:fixed_prediction_selection}). Shared-case analysis fixes cases; fixed-prediction analysis fixes outputs and varies the answer mask.

Across all regimes, \methodname has lower error than LLM-only on shared
answered cases ($-$0.050 [$-$0.067, $-$0.033]). This difference comes from
the positive-only \textsc{Pair-level} regime, where direct records support
detection of documented interactions
($-$0.139 [$-$0.170, $-$0.110]).

Without a direct record, \methodname's lower answered risk is a selection
effect: on the 1{,}451 cases both methods answer, its error matches LLM-only's
(difference $-$0.005 [$-$0.024, $+$0.014]), while the cases selected by its
answer mask are easier for fixed LLM-only predictions than random cases
matched within model and coverage regime
($-$0.041 [$-$0.053, $-$0.029]). Together, these comparisons distinguish selection of easier cases from
prediction improvements on the same cases.
Applying the probe's answer mask lowers LLM-only's risk from 0.326 on all its
answers to 0.241 on the selected cases
($-$0.085 [$-$0.101, $-$0.067]). The probe's own answered risk is 0.237 at
coverage 0.423, compared with 0.326 for LLM-only
($-$0.089 [$-$0.113, $-$0.066];
Table~\ref{tab:selection}). The similar risks (0.241 vs.\ 0.237) attribute most of the reduction to selection.

The pattern varies by regime. Answered-risk differences are $-$0.154 on
\textsc{Partial} and $-$0.176 on \textsc{Out-of-KG}, while their shared-case
prediction differences remain near zero. \textsc{Drug-level} is the exception:
answered risk is 0.279 for \methodname and 0.259 for LLM-only
(difference $+$0.021 [$-$0.020, $+$0.062]). The selection benefit concentrates in \textsc{Partial} and \textsc{Out-of-KG}. Selective answering also reduces the number of recovered positives: across
all regimes, whole-set recall is 0.413 for the probe and 0.576 for LLM-only
(Table~\ref{tab:main_results}). The probe trades recall for lower risk on the
subset it retains. Answered risk and whole-set recall together expose the cost of selective answering.

In matched single-factor ablations, removing explicit coverage wording lowers
pooled MCC by 0.107. The other four factors do not significantly change overall
MCC, although merging output lines lowers abstention by 0.061
(Appendix~\ref{app:single_factor_ablations}). Additional controls on refusal
policies, alternative output schemas, abstention quality, and model robustness
appear in Appendices~\ref{app:matched_refusal}, \ref{app:merged},
\ref{app:ablation}, and~\ref{app:robustness}.

\section{Conclusion}
\label{sec:conclusion}

\benchmarkname yields three main findings. First, coverage-dependent label
priors shape aggregate scores and can be mistaken for discrimination. Second,
direct interaction records raise recall of documented interactions, whereas
known-entity/missing-relation pairs remain difficult under the tested
interventions. Third, without a direct record, the probe's lower answered risk comes from
selecting easier cases rather than better predictions on shared cases.
These findings support four reporting practices for KG-grounded DDI
evaluation: (i) disclose each pair's KG coverage regime and each regime's label
prior; (ii) report within-regime MCC where both labels occur, together with
answered-case F1 and an always-\texttt{YES} baseline on the same subset;
(iii) present answered-case and abstention-as-error scores side by side; and
(iv) compare abstaining systems on shared answered cases and against random
abstention at matched coverage.

\newpage
\section*{Limitations}
\label{sec:limitations}

The benchmark operationalizes DDI labels and KG coverage through a particular
pairing of DDInter and DrugBank. Presumed negatives denote interactions
unrecorded in the reference data rather than clinically confirmed
non-interactions, and some coverage regimes contain only one class. Reported
error rates and regime comparisons should therefore be interpreted within this
benchmark definition. Broader validation with clinical data, harder negatives,
additional KGs, and later resource releases would strengthen external validity.

\methodname is a diagnostic instrument whose operating point depends on the
model, prompt wording, and treatment of abstention. The selection analyses
characterize associations between answer choice and error, but do not establish
a causal benefit of the answer mask or guarantee transfer to other models and
workflows. Future work should evaluate trained DDI systems and prospective
human-review settings in addition to zero-shot prompting.

\section*{Ethical Considerations}
\label{sec:ethics}

This work evaluates computational methods for DDI verification and should not be interpreted as a deployable clinical decision system.
False negatives may miss dangerous interactions, while false positives may increase alert fatigue.
Any clinical use would require prospective validation, human oversight, and regular updates to the underlying knowledge base.
No patient-level data is processed in this study.

\bibliography{custom}

@article{wishart2018drugbank,
  author  = {David S. Wishart and Yannick D. Feunang and
             An C. Guo and Elvis J. Lo and Ana Marcu and
             Jason R. Grant and Tanvir Sajed and Daniel Johnson and
             Carin Li and Zinat Sayeeda and Nazanin Assempour and
             Ithayavani Iynkkaran and Yifeng Liu and
             Adam Maciejewski and Nicola Gale and Alex Wilson and
             Lucy Chin and Ryan Cummings and Diana Le and
             Allison Pon and Craig Knox and Michael Wilson},
  title   = {{DrugBank} 5.0: a major update to the {DrugBank}
             database for 2018},
  journal = {Nucleic Acids Research},
  volume  = {46},
  number  = {D1},
  pages   = {D1074--D1082},
  year    = {2018},
  doi     = {10.1093/nar/gkx1037},
}

@article{tian2025ddinter2,
  author  = {Yao Tian and Jiacai Yi and Ningning Wang and
             Chengkun Wu and Jinfu Peng and Shao Liu and
             Guoping Yang and Dongsheng Cao},
  title   = {{DDInter} 2.0: an enhanced drug interaction resource
             with expanded data coverage, new interaction types,
             and improved user interface},
  journal = {Nucleic Acids Research},
  volume  = {53},
  number  = {D1},
  pages   = {D1356--D1362},
  year    = {2025},
  doi     = {10.1093/nar/gkae726},
}

@article{zitnik2018decagon,
  author  = {Marinka Zitnik and Monica Agrawal and Jure Leskovec},
  title   = {Modeling polypharmacy side effects with graph
             convolutional networks},
  journal = {Bioinformatics},
  volume  = {34},
  number  = {13},
  pages   = {i457--i466},
  year    = {2018},
  doi     = {10.1093/bioinformatics/bty294},
}

@article{yu2021sumgnn,
  author  = {Yue Yu and Kexin Huang and Chao Zhang and
             Lucas M. Glass and Jimeng Sun and Cao Xiao},
  title   = {{SumGNN}: multi-typed drug interaction prediction
             via efficient knowledge graph summarization},
  journal = {Bioinformatics},
  volume  = {37},
  number  = {18},
  pages   = {2988--2995},
  year    = {2021},
  doi     = {10.1093/bioinformatics/btab207},
}

@article{wang2024knowddi,
  author  = {Yaqing Wang and Zaifei Yang and Quanming Yao},
  title   = {Accurate and interpretable drug-drug interaction
             prediction enabled by knowledge subgraph learning},
  journal = {Communications Medicine},
  volume  = {4},
  pages   = {59},
  year    = {2024},
  doi     = {10.1038/s43856-024-00486-y},
}

@article{qi2025ddijudge,
  author  = {He Qi and Xiaoqiang Li and Chengcheng Zhang and
             Tianyi Zhao},
  title   = {Improving drug-drug interaction prediction via
             in-context learning and judging with large
             language models},
  journal = {Frontiers in Pharmacology},
  volume  = {16},
  pages   = {1589788},
  year    = {2025},
  doi     = {10.3389/fphar.2025.1589788},
}

@misc{liu2025cbrddi,
  author        = {Guangyi Liu and Yongqi Zhang and
                   Xunyuan Liu and Quanming Yao},
  title         = {Case-Based Reasoning Enhances the Predictive
                   Power of {LLMs} in Drug-Drug Interaction},
  year          = {2025},
  eprint        = {2505.23034},
  archivePrefix = {arXiv},
}

@article{sicard2025llmddi,
  author  = {Justine Sicard and Fran{\c{c}}ois Montastruc and
             Coline Achalme and Annie Pierre Jonville-Bera and
             Paul Songue and Marina Babin and Thomas Soeiro and
             Pauline Schiro and Claire de Canecaude and
             Romain Barus},
  title   = {Can large language models detect drug--drug
             interactions leading to adverse drug reactions?},
  journal = {Therapeutic Advances in Drug Safety},
  volume  = {16},
  pages   = {20420986251339358},
  year    = {2025},
  doi     = {10.1177/20420986251339358},
}

@misc{devito2025llmddi,
  author        = {Gabriele De Vito and Filomena Ferrucci and
                   Athanasios Angelakis},
  title         = {{LLMs} for Drug-Drug Interaction Prediction:
                   {A} Comprehensive Comparison},
  year          = {2025},
  eprint        = {2502.06890},
  archivePrefix = {arXiv},
}

@inproceedings{zhu2023textddi,
  author    = {Fangqi Zhu and Yongqi Zhang and Lei Chen and
               Bing Qin and Ruifeng Xu},
  title     = {Learning to Describe for Predicting Zero-shot
               Drug-Drug Interactions},
  booktitle = {Proceedings of the 2023 Conference on Empirical
               Methods in Natural Language Processing (EMNLP)},
  pages     = {14855--14870},
  year      = {2023},
  doi       = {10.18653/v1/2023.emnlp-main.918},
}

@misc{xu2024ddigpt,
  author        = {Chengqi Xu and Krishna C. Bulusu and
                   Heng Pan and Olivier Elemento},
  title         = {{DDI-GPT}: Explainable Prediction of
                   Drug-Drug Interactions using Large Language
                   Models Enhanced with Knowledge Graphs},
  year          = {2024},
  eprint        = {2024.12.06.627266},
  archivePrefix = {bioRxiv},
  doi           = {10.1101/2024.12.06.627266},
}

@inproceedings{wen2024mindmap,
  title     = {{MindMap}: Knowledge Graph Prompting Sparks Graph of Thoughts
               in Large Language Models},
  author    = {Wen, Yilin and Wang, Zifeng and Sun, Jimeng},
  booktitle = {Proceedings of the 62nd Annual Meeting of the Association
               for Computational Linguistics (Volume 1: Long Papers)},
  pages     = {10370--10388},
  year      = {2024},
  month     = aug,
  address   = {Bangkok, Thailand},
  publisher = {Association for Computational Linguistics},
  doi       = {10.18653/v1/2024.acl-long.558},
  url       = {https://aclanthology.org/2024.acl-long.558/}
}

@inproceedings{jiang2023structgpt,
  title     = {{StructGPT}: A General Framework for Large Language Model
               to Reason over Structured Data},
  author    = {Jiang, Jinhao and Zhou, Kun and Dong, Zican and Ye, Keming
               and Zhao, Xin and Wen, Ji-Rong},
  booktitle = {Proceedings of the 2023 Conference on Empirical Methods
               in Natural Language Processing},
  pages     = {9237--9251},
  year      = {2023},
  month     = dec,
  address   = {Singapore},
  publisher = {Association for Computational Linguistics},
  doi       = {10.18653/v1/2023.emnlp-main.574},
  url       = {https://aclanthology.org/2023.emnlp-main.574/}
}

@inproceedings{abdullahi2025kpaths,
  title     = {{K-Paths}: Reasoning over Graph Paths for Drug Repurposing
               and Drug Interaction Prediction},
  author    = {Abdullahi, Tassallah and Gemou, Ioanna and Nayak, Nihal V.
               and Murtaza, Ghulam and Bach, Stephen H. and Eickhoff, Carsten
               and Singh, Ritambhara},
  booktitle = {Proceedings of the 31st ACM SIGKDD Conference on Knowledge
               Discovery and Data Mining},
  pages     = {5--16},
  year      = {2025},
  address   = {Toronto, ON, Canada},
  publisher = {ACM},
  doi       = {10.1145/3711896.3737011},
}

@inproceedings{sun2024thinkongraph,
  author    = {Jiashuo Sun and Chengjin Xu and Lumingyuan Tang and
               Saizhuo Wang and Chen Lin and Yeyun Gong and
               Lionel M. Ni and Heung-Yeung Shum and Jian Guo},
  title     = {Think-on-Graph: Deep and Responsible Reasoning of
               Large Language Model on Knowledge Graph},
  booktitle = {International Conference on Learning Representations},
  year      = {2024},
  url       = {https://openreview.net/forum?id=nnVO1PvbTv},
}

@inproceedings{lewis2020rag,
  author    = {Patrick Lewis and Ethan Perez and
               Aleksandra Piktus and Fabio Petroni and
               Vladimir Karpukhin and Naman Goyal and
               Heinrich K{\"u}ttler and Mike Lewis and
               Wen-tau Yih and Tim Rockt{\"a}schel and
               Sebastian Riedel and Douwe Kiela},
  title     = {Retrieval-Augmented Generation for
               Knowledge-Intensive {NLP} Tasks},
  booktitle = {Advances in Neural Information Processing Systems},
  volume    = {33},
  pages     = {9459--9474},
  year      = {2020},
}

@inproceedings{asai2024selfrag,
  author    = {Akari Asai and Zeqiu Wu and Yizhong Wang and
               Avirup Sil and Hannaneh Hajishirzi},
  title     = {Self-{RAG}: Learning to Retrieve, Generate, and
               Critique through Self-Reflection},
  booktitle = {International Conference on Learning Representations},
  year      = {2024},
  url       = {https://openreview.net/forum?id=hSyW5go0v8},
}

@inproceedings{mallen2023trust,
  author    = {Alex Mallen and Akari Asai and Victor Zhong and
               Rajarshi Das and Daniel Khashabi and
               Hannaneh Hajishirzi},
  title     = {When Not to Trust Language Models: Investigating
               Effectiveness of Parametric and Non-Parametric
               Memories},
  booktitle = {Proceedings of the 61st Annual Meeting of the
               Association for Computational Linguistics
               (Volume 1: Long Papers)},
  pages     = {9802--9822},
  year      = {2023},
  address   = {Toronto, Canada},
  publisher = {Association for Computational Linguistics},
  doi       = {10.18653/v1/2023.acl-long.546},
}

@inproceedings{wei2022cot,
  author    = {Jason Wei and Xuezhi Wang and Dale Schuurmans and
               Maarten Bosma and Brian Ichter and Fei Xia and
               Ed H. Chi and Quoc V. Le and Denny Zhou},
  title     = {Chain-of-Thought Prompting Elicits Reasoning in
               Large Language Models},
  booktitle = {Advances in Neural Information Processing Systems},
  volume    = {35},
  pages     = {24824--24837},
  year      = {2022},
}

@article{tatonetti2012twosides,
  author  = {Nicholas P. Tatonetti and Patrick P. Ye and
             Roxana Daneshjou and Russ B. Altman},
  title   = {Data-driven prediction of drug effects and
             interactions},
  journal = {Science Translational Medicine},
  volume  = {4},
  number  = {125},
  pages   = {125ra31},
  year    = {2012},
  doi     = {10.1126/scitranslmed.3003377},
}

@misc{zitnik2018biosnap,
  author       = {Marinka Zitnik and Rok Sosi{\v{c}} and
                  Sagar Maheshwari and Jure Leskovec},
  title        = {{BioSNAP} Datasets: {Stanford} Biomedical
                  Network Dataset Collection},
  howpublished = {\url{http://snap.stanford.edu/biodata}},
  month        = aug,
  year         = {2018},
}

@article{shen2025ddiben,
  author  = {Zhenqian Shen and Mingyang Zhou and
             Yongqi Zhang and Quanming Yao},
  title   = {Benchmarking drug--drug interaction prediction
             methods: a perspective of distribution changes},
  journal = {Bioinformatics},
  volume  = {41},
  number  = {11},
  pages   = {btaf569},
  year    = {2025},
  doi     = {10.1093/bioinformatics/btaf569},
}

@article{blotske2025ddi,
  author    = {Blotske, Kaitlin and Zhao, Xingmeng and Henry, Kelli and Gao, Yanjun and Tilley, Adeleine and Cargile, Moriah and Murray, Brian and Smith, Susan E and Barreto, Erin F and Bauer, Seth and Sohn, Sunghwan and Liu, Tianming and Bennett, Tell and Cohen, Mitch and Sikora, Andrea},
  title     = {Drug-drug interaction identification using large language models},
  journal   = {medRxiv},
  year      = {2025},
  doi       = {10.64898/2025.12.03.25341549},
  note      = {Preprint}
}

@article{wang2021ddi,
  author    = {Wang, Meng and Wang, Haofen and Liu, Xing and Ma, Xinyu and Wang, Beilun},
  title     = {Drug-Drug Interaction Predictions via Knowledge Graph and Text Embedding: Instrument Validation Study},
  journal   = {JMIR Medical Informatics},
  year      = {2021},
  volume    = {9},
  number    = {6},
  pages     = {e28277},
  doi       = {10.2196/28277},
  pmid      = {34185011}
}

@article{cheng2024transfol,
  author    = {Cheng, Junkai and Zhang, Yijia and Zhang, Hengyi and Ji, Shaoxiong and Lu, Mingyu},
  title     = {{TransFOL}: A Logical Query Model for Complex Relational Reasoning in Drug-Drug Interaction},
  journal   = {IEEE Journal of Biomedical and Health Informatics},
  year      = {2024},
  volume    = {28},
  number    = {8},
  pages     = {4975--4985},
  doi       = {10.1109/JBHI.2024.3401035}
}

@article{wong2025ddicyp,
  author    = {Wong, Jason T and Harris, Joshua S and Lane, Thomas R and Urbina, Fabio and Ekins, Sean},
  title     = {{DDI--CYP}: Metabolism ensemble models for drug-drug interaction predictions},
  journal   = {Drug Metabolism and Disposition},
  year      = {2025},
  volume    = {53},
  number    = {9},
  pages     = {100137},
  doi       = {10.1016/j.dmd.2025.100137}
}

@inproceedings{yang2022rethinking,
  author    = {Yang, Haotong and Lin, Zhouchen and Zhang, Muhan},
  title     = {Rethinking Knowledge Graph Evaluation Under the Open-World Assumption},
  booktitle = {Advances in Neural Information Processing Systems},
  volume    = {35},
  pages     = {1--12},
  year      = {2022}
}

@article{singhal2023medpalm,
  author    = {Singhal, Karan and Azizi, Shekoofeh and Tu, Tao and Mahdavi, S. Sara and Wei, Jason and Chung, Hyung Won and Scales, Nathan and Tanwani, Ajay and Cole-Lewis, Heather and Pfohl, Stephen and Payne, Perry and Seneviratne, Martin and Gamble, Paul and Kelly, Chris and Babiker, Abubakr and Sch{\"a}rli, Nathanael and Chowdhery, Aakanksha and Mansfield, Philip and Demner-Fushman, Dina and Ag{\"u}era y Arcas, Blaise and Webster, Dale and Corrado, Greg S. and Matias, Yossi and Chou, Katherine and Natarajan, Vivek},
  title     = {Large language models encode clinical knowledge},
  journal   = {Nature},
  volume    = {620},
  number    = {7972},
  pages     = {172--180},
  year      = {2023},
  doi       = {10.1038/s41586-023-06291-2}
}

@article{jing2025h2gnndti,
  author    = {Jing, Yueying and Zhang, Dongxue and Li, Limin},
  title     = {{H2GnnDTI}: Hierarchical Heterogeneous Graph Neural Networks for Drug--Target Interaction Prediction},
  journal   = {Bioinformatics},
  volume    = {41},
  number    = {4},
  pages     = {btaf117},
  year      = {2025},
  doi       = {10.1093/bioinformatics/btaf117}
}

@misc{openai2024gpt4ocard,
      title={GPT-4o System Card},
      author={OpenAI},
      year={2024},
      eprint={2410.21276},
      archivePrefix={arXiv},
      primaryClass={cs.CL},
      url={https://arxiv.org/abs/2410.21276}
}

@misc{comanici2025gemini25pushingfrontier,
      title={Gemini 2.5: Pushing the Frontier with Advanced Reasoning, Multimodality, Long Context, and Next Generation Agentic Capabilities},
      author={Comanici, Gheorghe and others},
      year={2025},
      eprint={2507.06261},
      archivePrefix={arXiv},
      primaryClass={cs.CL},
      url={https://arxiv.org/abs/2507.06261}
}

@misc{grattafiori2024llama3herdmodels,
      title={The Llama 3 Herd of Models},
      author={Grattafiori, Aaron and others},
      year={2024},
      eprint={2407.21783},
      archivePrefix={arXiv},
      primaryClass={cs.AI},
      url={https://arxiv.org/abs/2407.21783}
}

@article{matthews1975mcc,
title = {Comparison of the predicted and observed secondary structure of {T4} phage lysozyme},
journal = {Biochimica et Biophysica Acta (BBA) - Protein Structure},
volume = {405},
number = {2},
pages = {442--451},
year = {1975},
issn = {0005-2795},
doi = {10.1016/0005-2795(75)90109-9},
url = {https://www.sciencedirect.com/science/article/pii/0005279575901099},
author = {Matthews, B.W.}
}

@inproceedings{madaan2023selfrefine,
  author    = {Madaan, Aman and Tandon, Niket and Gupta, Prakhar and Hallinan, Skyler and Gao, Luyu and Wiegreffe, Sarah and Alon, Uri and Dziri, Nouha and Prabhumoye, Shrimai and Yang, Yiming and Gupta, Shashank and Majumder, Bodhisattwa Prasad and Hermann, Katherine and Welleck, Sean and Yazdanbakhsh, Amir and Clark, Peter},
  title     = {{SELF-REFINE}: Iterative Refinement with Self-Feedback},
  booktitle = {Proceedings of the 37th International Conference on Neural Information Processing Systems},
  articleno = {2019},
  numpages  = {61},
  location  = {New Orleans, LA, USA},
  series    = {NIPS '23},
  year      = {2023},
  publisher = {Curran Associates Inc.},
  address   = {Red Hook, NY, USA}
}

@article{chase2026ajhp,
  author  = {Chase, Aaron and Most, Amoreena and Sikora, Andrea and Smith, Susan E. and Devlin, John W. and Xu, Shaochen and Liu, Tianming and Murray, Brian},
  title   = {Evaluation of large language models' ability to identify clinically relevant drug-drug interactions and generate high-quality clinical pharmacotherapy recommendations},
  journal = {{American Journal of Health-System Pharmacy}},
  volume  = {83},
  number  = {13},
  pages   = {e494--e500},
  year    = {2026},
  month   = {7},
  doi     = {10.1093/ajhp/zxaf168},
}

@inproceedings{wang2025pkagddi,
  author    = {Wang, Ziyan and Xiong, Zhankun and Huang, Feng and Zhang, Wen},
  title     = {{PKAG-DDI}: Pairwise Knowledge-Augmented Language Model for Drug-Drug Interaction Event Text Generation},
  booktitle = {Proceedings of the 63rd Annual Meeting of the Association for Computational Linguistics (Volume 1: Long Papers)},
  pages     = {10996--11010},
  month     = jul,
  year      = {2025},
  address   = {Vienna, Austria},
  publisher = {Association for Computational Linguistics},
  doi       = {10.18653/v1/2025.acl-long.539},
  url       = {https://aclanthology.org/2025.acl-long.539/},
  isbn      = {979-8-89176-251-0},
}

@misc{jin2026openddi,
  author        = {Jin, Xinmo and Fan, Bowen and Li, Xunkai and Sun, Henan and Zeng, Yuxin and Chen, Zekai and Sun, Yuxuan and Li, Jia and Dai, Qiangqiang and Qin, Hongchao and Li, Rong-Hua and Wang, Guoren},
  title         = {{OpenDDI}: A Comprehensive Benchmark for {DDI} Prediction},
  year          = {2026},
  eprint        = {2602.00539},
  archivePrefix = {arXiv},
  primaryClass  = {cs.LG},
  url           = {https://arxiv.org/abs/2602.00539},
}

@article{domian2025ddi,
  author  = {Domi{\'a}n, B{\'a}lint M{\'a}rk and Ashraf, Amir Reza and Fittler, Andr{\'a}s Tam{\'a}s and K{\'a}pl{\'a}r, M{\'a}ty{\'a}s and Vida, R{\'o}bert Gy{\"o}rgy},
  title   = {Comparative evaluation of artificial intelligence platforms and drug interaction screening databases using real-world patient data},
  journal = {Exploratory Research in Clinical and Social Pharmacy},
  volume  = {20},
  pages   = {100655},
  year    = {2025},
  doi     = {10.1016/j.rcsop.2025.100655},
  issn    = {2667-2766},
}

@inproceedings{jeong2024adaptiverag,
  author    = {Jeong, Soyeong and Baek, Jinheon and Cho, Sukmin and Hwang, Sung Ju and Park, Jong},
  title     = {Adaptive-{RAG}: Learning to Adapt Retrieval-Augmented Large Language Models through Question Complexity},
  booktitle = {Proceedings of the 2024 Conference of the North American Chapter of the Association for Computational Linguistics: Human Language Technologies (Volume 1: Long Papers)},
  pages     = {7036--7050},
  month     = jun,
  year      = {2024},
  address   = {Mexico City, Mexico},
  publisher = {Association for Computational Linguistics},
  doi       = {10.18653/v1/2024.naacl-long.389},
  url       = {https://aclanthology.org/2024.naacl-long.389/},
}

@inproceedings{xu2024gog,
  author    = {Xu, Yao and He, Shizhu and Chen, Jiabei and Wang, Zihao and Song, Yangqiu and Tong, Hanghang and Liu, Guang and Zhao, Jun and Liu, Kang},
  title     = {Generate-on-Graph: Treat {LLM} as both Agent and {KG} for Incomplete Knowledge Graph Question Answering},
  booktitle = {Proceedings of the 2024 Conference on Empirical Methods in Natural Language Processing},
  pages     = {18410--18430},
  month     = nov,
  year      = {2024},
  address   = {Miami, Florida, USA},
  publisher = {Association for Computational Linguistics},
  doi       = {10.18653/v1/2024.emnlp-main.1023},
  url       = {https://aclanthology.org/2024.emnlp-main.1023/},
}

@inproceedings{zhou2026brink,
  author    = {Zhou, Dongzhuoran and Zhu, Yuqicheng and Wang, Xiaxia and Zhou, Hongkuan and He, Yuan and Chen, Jiaoyan and Staab, Steffen and Kharlamov, Evgeny},
  title     = {What Breaks Knowledge Graph based {RAG}? {B}enchmarking and Empirical Insights into Reasoning under Incomplete Knowledge},
  booktitle = {Proceedings of the 19th Conference of the European Chapter of the Association for Computational Linguistics (Volume 1: Long Papers)},
  pages     = {2522--2538},
  month     = mar,
  year      = {2026},
  address   = {Rabat, Morocco},
  publisher = {Association for Computational Linguistics},
  doi       = {10.18653/v1/2026.eacl-long.114},
  url       = {https://aclanthology.org/2026.eacl-long.114/},
  isbn      = {979-8-89176-380-7},
}

@inproceedings{jiang2025hykge,
  author    = {Jiang, Xinke and Zhang, Ruizhe and Xu, Yongxin and Qiu, Rihong and Fang, Yue and Wang, Zhiyuan and Tang, Jinyi and Ding, Hongxin and Chu, Xu and Zhao, Junfeng and Wang, Yasha},
  title     = {{HyKGE}: A Hypothesis Knowledge Graph Enhanced {RAG} Framework for Accurate and Reliable Medical {LLM}s Responses},
  booktitle = {Proceedings of the 63rd Annual Meeting of the Association for Computational Linguistics (Volume 1: Long Papers)},
  pages     = {11836--11856},
  month     = jul,
  year      = {2025},
  address   = {Vienna, Austria},
  publisher = {Association for Computational Linguistics},
  doi       = {10.18653/v1/2025.acl-long.580},
  url       = {https://aclanthology.org/2025.acl-long.580/},
  isbn      = {979-8-89176-251-0},
}

@inproceedings{joren2024sufficient,
  author    = {Joren, Hailey and Zhang, Jianyi and Ferng, Chun-Sung and Juan, Da-Cheng and Taly, Ankur and Rashtchian, Cyrus},
  title     = {Sufficient Context: A New Lens on Retrieval Augmented Generation Systems},
  booktitle = {The Thirteenth International Conference on Learning Representations (ICLR)},
  year      = {2025},
  address   = {Singapore},
  url       = {https://openreview.net/forum?id=Ymu9jsAdFA},
}

@inproceedings{wang2025astuterag,
  author    = {Wang, Fei and Wan, Xingchen and Sun, Ruoxi and Chen, Jiefeng and Arik, Sercan O.},
  title     = {Astute {RAG}: Overcoming Imperfect Retrieval Augmentation and Knowledge Conflicts for Large Language Models},
  booktitle = {Proceedings of the 63rd Annual Meeting of the Association for Computational Linguistics (Volume 1: Long Papers)},
  pages     = {30553--30571},
  month     = jul,
  year      = {2025},
  address   = {Vienna, Austria},
  publisher = {Association for Computational Linguistics},
  doi       = {10.18653/v1/2025.acl-long.1476},
  url       = {https://aclanthology.org/2025.acl-long.1476/},
  isbn      = {979-8-89176-251-0},
}

@inproceedings{madhusudhan2025abstain,
  author    = {Madhusudhan, Nishanth and Madhusudhan, Sathwik Tejaswi and Yadav, Vikas and Hashemi, Masoud},
  title     = {Do {LLM}s Know When to {NOT} Answer? {I}nvestigating Abstention Abilities of Large Language Models},
  booktitle = {Proceedings of the 31st International Conference on Computational Linguistics},
  pages     = {9329--9345},
  month     = jan,
  year      = {2025},
  address   = {Abu Dhabi, UAE},
  publisher = {Association for Computational Linguistics},
  url       = {https://aclanthology.org/2025.coling-main.627/},
}

@inproceedings{peng2025uaeval4rag,
  author    = {Peng, Xiangyu and Choubey, Prafulla Kumar and Xiong, Caiming and Wu, Chien-Sheng},
  title     = {Unanswerability Evaluation for Retrieval Augmented Generation},
  booktitle = {Proceedings of the 63rd Annual Meeting of the Association for Computational Linguistics (Volume 1: Long Papers)},
  pages     = {8452--8472},
  month     = jul,
  year      = {2025},
  address   = {Vienna, Austria},
  publisher = {Association for Computational Linguistics},
  doi       = {10.18653/v1/2025.acl-long.415},
  url       = {https://aclanthology.org/2025.acl-long.415/},
}

@inproceedings{kamath2020selective,
  author    = {Kamath, Amita and Jia, Robin and Liang, Percy},
  title     = {Selective Question Answering under Domain Shift},
  booktitle = {Proceedings of the 58th Annual Meeting of the Association for Computational Linguistics},
  pages     = {5684--5696},
  month     = jul,
  year      = {2020},
  address   = {Online},
  publisher = {Association for Computational Linguistics},
  doi       = {10.18653/v1/2020.acl-main.503},
  url       = {https://aclanthology.org/2020.acl-main.503/},
}

@inproceedings{feng2024abstain,
  author    = {Feng, Shangbin and Shi, Weijia and Wang, Yike and Ding, Wenxuan and Balachandran, Vidhisha and Tsvetkov, Yulia},
  title     = {Don't Hallucinate, Abstain: Identifying {LLM} Knowledge Gaps via Multi-{LLM} Collaboration},
  booktitle = {Proceedings of the 62nd Annual Meeting of the Association for Computational Linguistics (Volume 1: Long Papers)},
  pages     = {14664--14690},
  month     = aug,
  year      = {2024},
  address   = {Bangkok, Thailand},
  publisher = {Association for Computational Linguistics},
  doi       = {10.18653/v1/2024.acl-long.786},
  url       = {https://aclanthology.org/2024.acl-long.786/},
}

@article{wen2025abstention,
  author    = {Wen, Bingbing and Yao, Jihan and Feng, Shangbin and Xu, Chenjun and Tsvetkov, Yulia and Howe, Bill and Wang, Lucy Lu},
  title     = {Know Your Limits: A Survey of Abstention in Large Language Models},
  journal   = {Transactions of the Association for Computational Linguistics},
  volume    = {13},
  pages     = {529--556},
  year      = {2025},
  address   = {Cambridge, MA},
  publisher = {MIT Press},
  doi       = {10.1162/tacl_a_00754},
  url       = {https://aclanthology.org/2025.tacl-1.26/},
}

@misc{kalai2025hallucinate,
  author        = {Kalai, Adam Tauman and Nachum, Ofir and Vempala, Santosh S. and Zhang, Edwin},
  title         = {Why Language Models Hallucinate},
  year          = {2025},
  eprint        = {2509.04664},
  archivePrefix = {arXiv},
  primaryClass  = {cs.CL},
  url           = {https://arxiv.org/abs/2509.04664},
}

@misc{openai2026gpt54card,
  author       = {{OpenAI}},
  title        = {{GPT-5.4} Thinking System Card},
  year         = {2026},
  month        = mar,
  howpublished = {\url{https://openai.com/index/gpt-5-4-thinking-system-card/}},
}

@misc{xai2026grok46,
  author       = {{xAI}},
  title        = {Introducing {Grok} 4.6},
  year         = {2026},
  month        = aug,
  howpublished = {\url{https://x.ai/news/grok-4-6}},
}

@misc{lai2026minimaxsparse,
  author        = {Xunhao Lai and Weiqi Xu and Yufeng Yang and Qiaorui Chen and
                   Yang Xu and Lunbin Zeng and Xiaolong Li and Haohai Sun and
                   Haichao Zhu and Vito Zhang and Jinkai Hu and Jiayao Li and
                   Rui Gao and Zekun Li and Songquan Zhu and Jingkai Zhou and
                   Pengyu Zhao},
  title         = {{MiniMax} Sparse Attention},
  year          = {2026},
  eprint        = {2606.13392},
  archivePrefix = {arXiv},
}

@misc{qiu2026qwen38next,
  author        = {Zihan Qiu and Zekun Wang and Xiao Li and Yanpeng Li and
                   Yang Xu and Yixuan Wang and Huaqing Zhang and Rui Men and
                   Bochao Mao and Chengruidong Zhang and Fan Zhou and Hao Luo and
                   Haofeng Huang and Haoran Lian and Haoyan Huang and
                   Hongqing Chen and Jianwei Zhang and Jing Xu and Junjie Wang and
                   Langshi Chen and Liangyu Wang and Linlang Jiang and Man Yuan and
                   Minmin Sun and Peng Jin and Siqi Zhang and Siyu Wang and
                   Xingzhang Ren and Yakai Wang and Yi Zhang and Yiming Dong and
                   Yizhong Cao and Yubo Ma and Yunfei Mao and Bo Zheng and
                   Dayiheng Liu},
  title         = {On the Design of {Qwen3.8-Next} Architecture: Evaluation,
                   Efficiency, and Training Stability},
  year          = {2026},
  eprint        = {2608.30320},
  archivePrefix = {arXiv},
}

@misc{xai2026models,
  author       = {{xAI}},
  title        = {Models and Pricing},
  howpublished = {\url{https://docs.x.ai/docs/models}},
  year         = {2026},
  note         = {xAI API documentation. Accessed 2026-09-07},
}

@misc{miller2024errorbars,
  author        = {Evan Miller},
  title         = {Adding Error Bars to Evals: A Statistical Approach to
                   Language Model Evaluations},
  year          = {2024},
  eprint        = {2411.00640},
  archivePrefix = {arXiv},
}

@inproceedings{wang2026crossddi,
  title     = {{CROSSDDI}: Cross-Source Evidence-Grounded Drug--Drug Interaction Verification},
  author    = {Wang, Hui and Chu, Bohao and Fuhr, Norbert},
  booktitle = {Proceedings of the 25th Workshop on Biomedical Language Processing (BioNLP 2026)},
  pages     = {911--919},
  year      = {2026},
  publisher = {Association for Computational Linguistics},
  url       = {https://aclanthology.org/2026.bionlp-1.73/}
}

@misc{drugscom2025interactionchecker,
  author       = {{Drugs.com}},
  title        = {Drug Interaction Checker},
  year         = {2025},
  howpublished = {\url{https://www.drugs.com/drug_interactions.html}}
}

@misc{fda_drugsatfda,
  author       = {{U.S. Food and Drug Administration}},
  title        = {{Drugs@FDA}: {FDA}-Approved Drugs},
  howpublished = {\url{https://www.accessdata.fda.gov/scripts/cder/daf/index.cfm}}
}

@inproceedings{nguyen-etal-2024-direct,
    title = "Direct Evaluation of Chain-of-Thought in Multi-hop Reasoning with Knowledge Graphs",
    author = "Nguyen, Minh-Vuong  and
      Luo, Linhao  and
      Shiri, Fatemeh  and
      Phung, Dinh  and
      Li, Yuan-Fang  and
      Vu, Thuy-Trang  and
      Haffari, Gholamreza",
    editor = "Ku, Lun-Wei  and
      Martins, Andre  and
      Srikumar, Vivek",
    booktitle = "Findings of the Association for Computational Linguistics: ACL 2024",
    month = aug,
    year = "2024",
    address = "Bangkok, Thailand",
    publisher = "Association for Computational Linguistics",
    url = "https://aclanthology.org/2024.findings-acl.168/",
    doi = "10.18653/v1/2024.findings-acl.168",
    pages = "2862--2883"
}

\clearpage

\appendix

\section{Benchmark Construction and Coverage Validation}
\label{app:kg_construction}

This appendix details sampling, DrugBank preprocessing, name resolution, and
coverage validation for the benchmark used throughout the paper.

\subsection{Dataset Sampling}
\label{app:dataset_sampling}

DDInter~\cite{tian2025ddinter2} supplies the primary labels, while
DrugBank~\cite{wishart2018drugbank} independently supplies grounding evidence
and coverage labels. The benchmark is anchored in the drug pools of DDInter
ATC code-B and code-V files, and pairs are deduplicated without regard to drug
order.

Under the record rule of Appendix~\ref{app:coverage_definition}, the
19{,}940 graded pairs of these two files fall
58.2\%/23.3\%/17.4\%/1.2\%
into \textsc{Pair-level}/\textsc{Drug-level}/\textsc{Partial}/\textsc{Out-of-KG},
against 64.0\%/21.5\%/13.8\%/0.6\%
for the 172{,}626 graded pairs that appear only in the twelve other ATC files.
The two sampled files therefore hold a larger share of pairs without a direct
record; because \textsc{Out-of-KG} pairs remain rare in every file, sampling
is stratified by regime.

The final positive set contains 644 interactions, stratified by coverage
regime to ensure that all four evidence conditions are represented. It
contains 310 Major, 272 Moderate, and 58 Minor interactions, together with
four cross-resource-verified positives without a DDInter severity grade.
Thirty of the positive pairs receive cross-resource verification as described
in Appendix~\ref{app:discordant}.

The final negative set contains 287 DDInter-unrecorded presumed negatives. We
construct these pairs by randomly pairing drugs from the positive-set drug pool
and retain only pairs with no interaction record in the frozen download of all
fourteen DDInter ATC files. These labels denote absence from that
DDInter release rather than clinically confirmed non-interaction. Overall, the
scored benchmark contains 931 pairs over 917 unique drugs.
Table~\ref{tab:dataset_scenario} gives the final coverage distribution.

\subsection{DrugBank KG Construction}
\label{app:drugbank_construction}

We build the grounding KG from the DrugBank 5.1 XML export (2026-03-05) in two
passes into SQLite.

First, among 19{,}842 entries, we index approved drugs with
mechanism-of-action, metabolism, or pharmacodynamics text. Each field is
truncated to 400 characters; their concatenation gives the profile. This
yields 3{,}029 indexed drugs.

Second, we retain interactions between indexed drugs when the description has
at least 40 characters. Deduplicating unordered DrugBank-ID pairs yields
724{,}360 records. Name matching is case-insensitive after whitespace
stripping, and pair lookup is symmetric.

\subsection{Evidence Representation}
\label{app:evidence_representation}

For \textsc{Pair-level}, the pair-specific evidence is the DrugBank
description sentence; the free export provides no structured interaction
type, mechanism, or recommendation fields for these records.

Drug-level evidence combines the three profile fields above with up to five
documented interaction partners and a count of additional partners.

Accordingly, the diagnostic probe can provide a direct interaction description
for \textsc{Pair-level}, both drug profiles for \textsc{Drug-level}, one
available profile for \textsc{Partial}, and no retained structured evidence
for \textsc{Out-of-KG}. Exact prompt templates are reported in
Appendix~\ref{app:prompts}.

\subsection{Coverage Definition and Entity Availability}
\label{app:coverage_definition}

Let $\mathcal{P}$ be the retained interaction pairs and $\mathcal{E}$ the drugs
in at least one retained interaction record
(Section~\ref{sec:benchmark:construction}). The benchmark's \emph{record rule}
uses membership in $\mathcal{E}$, not generic existence in the DrugBank
release.

Of 3{,}029 indexed drugs, 468 have no retained interaction record and lie
outside $\mathcal{E}$. Main benchmark assignments and experiments use the
record rule.

We additionally audit an alternative \emph{entity-index rule}, under which any
of the 3{,}029 indexed drugs counts as represented regardless of whether it
appears in a retained interaction record. Under this definition, 42 of the
931 scored pairs would move to a higher-coverage regime: 28 from
\textsc{Partial} to \textsc{Drug-level}, 12 from \textsc{Out-of-KG} to
\textsc{Partial}, and 2 from \textsc{Out-of-KG} to \textsc{Drug-level}.
No \textsc{Pair-level} pair changes. The snapshot comparison, the
frontier-model panel, and \benchmarkname-Ext were routed with this rule; their
results are therefore also reported on (Appendix~\ref{app:robustness}).

Entity availability in DrugBank, participation in the retained interaction
graph, and availability of a direct pair edge are distinct;
\benchmarkname's regimes depend on the latter two.

\subsection{Name Resolution and Release-Level Availability}
\label{app:name_resolution}

Table~\ref{tab:rev_entity} audits all 180 benchmark drugs outside
$\mathcal{E}$ against the full DrugBank release.

Construction matches exact primary names case-insensitively, without
synonyms. Among those 180 drugs, 23 are indexed but have no retained
interaction, 49 are approved drugs excluded for insufficient pharmacology
text, 5 appear only under another name, and 103 are absent from the release.
Examples include Rifampicin/Rifampin and Salbutamol/Albuterol.

Thus, outside $\mathcal{E}$ does not mean absent from DrugBank: 77 of the
180 appear in the release. Unprovided pharmacology text exists for an
outside-$\mathcal{E}$ drug in 34 \textsc{Partial} and
18 \textsc{Out-of-KG} pairs.

For this audit only, we additionally search the release using primary names,
synonyms, brand names, and product names. Under this broader name resolution,
the full release contains an interaction entry for 23 of the
325 \textsc{Partial} pairs, comprising 21 positives and
2 presumed negatives. It contains no such interaction entry for any
\textsc{Drug-level} or \textsc{Out-of-KG} pair. The absence of a direct
relation for the \textsc{Drug-level} cases is therefore a property of the
full DrugBank release rather than an artefact of the primary-name matching
used in KG construction.

\begin{table}[htbp]
\centering
\small
\resizebox{\ifdim\width>\columnwidth\columnwidth\else\width\fi}{!}{%
\begin{tabular}{@{}lrrr@{}}
\toprule
\textbf{Why a benchmark drug is outside $\mathcal{E}$}
& \textbf{Drugs}
& \makecell{\textbf{Partial}\\\textbf{pairs}}
& \makecell{\textbf{Out-of-KG}\\\textbf{pairs}} \\
\midrule
\multicolumn{4}{@{}l}{\textit{Drugs outside $\mathcal{E}$}} \\
\hspace{1em}Indexed, but named in no retained record
    & 23 & 28 & 14 \\
\hspace{1em}In the release, excluded (no pharmacology text)
    & 49 & 120 & 57 \\
\hspace{1em}In the release under another name only
    & 5 & 6 & 4 \\
\hspace{1em}Not in the release under any name
    & 103 & 171 & 92 \\
\hspace{1em}All
    & 180 & 325 & 101 \\
\midrule
\multicolumn{4}{@{}l}{\textit{Pairs for which the release holds an interaction entry}} \\
\hspace{1em}Pair-level 240 of 240, Drug-level 0 of 265
    & & 23 & 0 \\
\bottomrule
\end{tabular}%
}
\caption{
Entity availability, name resolution, and pair-edge availability of the
scored pairs, checked against the full DrugBank release used to construct the
KG. Benchmark names are matched exactly and case-insensitively to DrugBank
primary names; the release-level audit additionally searches primary names,
synonyms, brands, and product names. A pair can appear in more than one reason
category when its two drugs fall into different categories.
}
\label{tab:rev_entity}
\end{table}

\subsection{Sensitivity to KG Construction Filters}
\label{app:kg_filter_sensitivity}

We test whether the approved-drug filter, the 40-character description
minimum, and the 400-character truncation of pharmacology fields determine
the coverage strata; the requirement that an indexed drug has pharmacology
text is kept.

A relaxed KG admits every drug group, removes the description-length minimum,
and extends pharmacology fields from 400 to 2{,}000 characters. It contains
4{,}345 drugs and 872{,}894 interactions, increases of 43\% and 21\%.

None of the 931 scored pairs changes coverage assignment when these filters
are relaxed. Record-rule counts remain 240/265/325/101 for
\textsc{Pair-level}/\textsc{Drug-level}/\textsc{Partial}/\textsc{Out-of-KG},
and entity-index counts remain 240/295/309/87. The final benchmark strata are
therefore insensitive to these construction filters.

\section{Cross-Resource Verification of Retained Pairs}
\label{app:discordant}

Thirty positive pairs in the final benchmark require cross-resource
verification because they are unrecorded in the sampled DDInter files although
DrugBank contains a direct interaction record. Since DrugBank provides the
grounding evidence evaluated in this study, its record is not used by itself to
determine the reference label. We retain these pairs only when interaction
evidence independent of that DrugBank record supports a positive label.

\subsection{Verification Protocol}
\label{app:discordant_identification}

We programmatically match each pair by DDInter identifier, in either drug order, against the
frozen download of all fourteen DDInter ATC files. A pair qualifies as positive
when at least one of the following holds: (i) a DDInter file lists the pair with
a Major, Moderate, or Minor grade; (ii) Drugs.com contains an interaction entry
for the pair; or (iii) an FDA label explicitly names the other drug. For every
retained pair, the released label manifest records the identifiers, supporting
source, available severity grade, and final T1 label.

\subsection{Verification Outcome}
\label{app:discordant_audit}

All 30 retained pairs satisfy the verification rule
(Table~\ref{tab:app_verified_pairs}). Twenty-six have a graded interaction
record in the complete DDInter download; Drugs.com also lists eight of these,
and an FDA label names the other drug for five. The remaining four have an
explicit Drugs.com interaction entry without a graded DDInter record. The
DDInter grade is retained for the 26 graded pairs in the secondary severity
analysis, whereas the other four participate only in interaction detection.
All 30 pairs are positive under the final T1 labels and belong to the
\textsc{Pair-level} regime.

\begin{table}[htbp]
\centering
\small
\resizebox{\ifdim\width>\columnwidth\columnwidth\else\width\fi}{!}{%
\begin{tabular}{@{}lrc@{}}
\toprule
\textbf{Supporting evidence} & \textbf{Pairs} & \textbf{Scored use} \\
\midrule
Graded DDInter record & 26 & T1 and DDInter-graded T2 \\
Drugs.com entry without graded DDInter record & 4 & T1 only \\
\midrule
Total retained & 30 & Positive T1 label \\
\bottomrule
\end{tabular}%
}
\caption{
Evidence supporting the 30 cross-resource-verified positive pairs retained in
the final benchmark. Additional corroboration overlaps with the first row:
Drugs.com lists eight pairs and FDA labels name the other drug for five.
}
\label{tab:app_verified_pairs}
\end{table}

\section{Evaluation and Reproducibility Details}
\label{app:reproducibility}

This appendix specifies metric denominators, severity scoring, parsing, decoding,
retrieval, and statistical tests. Exact prompts and interventions appear in
Appendix~\ref{app:prompts}.

\subsection{Metric Definitions and Denominators}
\label{app:metric_details}

Because methods may abstain on different subsets of the benchmark, the metrics
condition on different populations. Table~\ref{tab:rev_metrics} makes these
denominators explicit. An \emph{answer} is a detection output of
\texttt{YES} or \texttt{NO}; \texttt{UNKNOWN} is an abstention.

Precision, recall ($R$), F1, FPR, and MCC use answered evaluations only. Because $R$
conditions on answered positives, $R_{\mathrm{all}}$ separately measures recall over
every positive evaluation. Within a regime with positive rate $p$, the
always-\texttt{YES} baseline has F1 $2p/(1+p)$; its MCC is undefined because the
prediction is constant. FPR, specificity, and MCC are likewise undefined in a scope
that contains no negative pair, which under the audited labels is \textsc{Pair-level}.

SevAcc uses positive pairs answered \texttt{YES} with valid severity. Selective risk is
error among answers at a given coverage; evidence-tier AURC is normalised by the span
between its first and last tier.

\begin{table*}[htbp]
\centering
\small
\resizebox{\ifdim\width>\textwidth\textwidth\else\width\fi}{!}{%
\begin{tabular}{@{}lll@{}}
\toprule
\textbf{Metric} & \textbf{Numerator} & \textbf{Denominator} \\
\midrule
Coverage
& answered evaluations
& all evaluations \\

Precision
& \texttt{YES} on a positive
& answered \texttt{YES} \\

Recall ($R$)
& \texttt{YES} on a positive
& answered positives \\

$R_{\mathrm{all}}$
& \texttt{YES} on a positive
& all positive evaluations \\

\foneans
& $2PR$
& $P+R$, answered pairs \\

FPR
& \texttt{YES} on a negative
& answered negatives \\

MCC
&
$\mathrm{TP}\cdot\mathrm{TN}-\mathrm{FP}\cdot\mathrm{FN}$
&
$\sqrt{
(\mathrm{TP}+\mathrm{FP})
(\mathrm{TP}+\mathrm{FN})
(\mathrm{TN}+\mathrm{FP})
(\mathrm{TN}+\mathrm{FN})}$,
answered pairs \\

Effective Reliability
& correct $-$ wrong answers
& all evaluations \\

\foneabs
& $2\mathrm{TP}$
& $2\mathrm{TP}+\mathrm{FP}+\mathrm{FN}+\mathrm{abstentions}$ \\

SevAcc
& correct severities
& positives answered \texttt{YES} with a valid severity \\

Selective risk
& wrong answers in a tier
& answered evaluations in the tier \\

AURC
& area under the risk--coverage curve
& coverage span of the four tiers \\
\bottomrule
\end{tabular}%
}
\caption{
Numerator and denominator of every reported metric. Precision, $R$, F1, FPR,
and MCC condition on answered evaluations; $R_{\mathrm{all}}$, Effective
Reliability, and abstention-as-error F1 evaluate the full set.
}
\label{tab:rev_metrics}
\end{table*}

Counts are pooled over the five main LLMs before aggregate rates are computed,
unless a result is explicitly reported by model.

\subsection{Severity Scoring}
\label{app:severity_scoring}

Severity classification is a secondary analysis and not part of the benchmark task.
Of the 644 scored positives,
640 carry a DDInter grade; the 4 that rest on Drugs.com
evidence alone have none and are not severity-scored. A severity prediction is scored
when the method answers \texttt{YES} on a graded positive and returns one of
\texttt{MAJOR}, \texttt{MODERATE}, or \texttt{MINOR}; graded positives that are
abstained on, answered \texttt{NO}, or assigned \texttt{NONE}/\texttt{UNKNOWN}
severity are not scored.

Table~\ref{tab:t2} reports, for each method, the scored severity predictions, the
accuracy among them (conditional SevAcc), and the accuracy over all
3{,}200 graded positive
evaluations. For example, \methodname has
647 correct severity predictions among
1{,}146 scored outputs, a conditional
SevAcc of 0.565, but correct severities for only
0.202 of all graded positive evaluations,
because it abstains on most of them. Conditional SevAcc and the fraction of
positives receiving a scorable severity therefore move in opposite directions
across methods.
Table~\ref{tab:severity_confusion} gives the pooled confusion counts.

\begin{table}[htbp]
\centering
\small
\resizebox{\ifdim\width>\columnwidth\columnwidth\else\width\fi}{!}{%
\begin{tabular}{@{}lrrcc@{}}
\toprule
\textbf{Method}
& \textbf{Scored}
& \textbf{Correct}
& \makecell{\textbf{SevAcc}\\\textbf{(scored)}}
& \makecell{\textbf{Correct over all}\\\textbf{graded positives}} \\
\midrule
LLM-only & 1{,}839 & 1{,}108 & 0.603 & 0.346 \\
Self-verify & 1{,}934 & 1{,}138 & 0.588 & 0.356 \\
TF-IDF RAG & 1{,}125 & 741 & 0.659 & 0.232 \\
RAG+CoT & 1{,}054 & 627 & 0.595 & 0.196 \\
MindMap & 1{,}411 & 856 & 0.607 & 0.268 \\
StructGPT & 1{,}877 & 1{,}147 & 0.611 & 0.358 \\
K-Paths & 1{,}903 & 1{,}166 & 0.613 & 0.364 \\
KG+RAG Hybrid & 1{,}223 & 653 & 0.534 & 0.204 \\
\methodname & 1{,}146 & 647 & 0.565 & 0.202 \\
Merged-label KG & 1{,}483 & 878 & 0.592 & 0.274 \\
\bottomrule
\end{tabular}%
}
\caption{
Severity classification on the graded positives, pooled over five LLMs
(3{,}200 evaluations per method).
A prediction is scored when the method answers \texttt{YES} and states a valid grade.
}
\label{tab:t2}
\end{table}

\begin{table*}[htbp]
\centering
\scriptsize
\resizebox{\ifdim\width>\textwidth\textwidth\else\width\fi}{!}{%
\begin{tabular}{@{}lrrrrrrrrrr@{}}
\toprule
&
\multicolumn{3}{c}{\textbf{Gold Major}} &
\multicolumn{3}{c}{\textbf{Gold Moderate}} &
\multicolumn{3}{c}{\textbf{Gold Minor}} &
\multirow{2}{*}{\textbf{Not scored}} \\
\cmidrule(lr){2-4}
\cmidrule(lr){5-7}
\cmidrule(lr){8-10}
\textbf{Method}
& Maj & Mod & Min
& Maj & Mod & Min
& Maj & Mod & Min
& \\
\midrule
LLM-only
& 657 & 258 & 19
& 244 & 423 & 100
& 16 & 94 & 28
& 1{,}361 \\

Self-verify
& 677 & 297 & 26
& 262 & 414 & 109
& 13 & 89 & 47
& 1{,}266 \\

TF-IDF RAG
& 468 & 144 & 3
& 147 & 261 & 20
& 6 & 64 & 12
& 2{,}075 \\

RAG+CoT
& 313 & 226 & 7
& 109 & 306 & 19
& 5 & 61 & 8
& 2{,}146 \\

MindMap
& 476 & 267 & 10
& 147 & 367 & 45
& 2 & 84 & 13
& 1{,}789 \\

StructGPT
& 590 & 313 & 17
& 220 & 508 & 62
& 12 & 106 & 49
& 1{,}323 \\

K-Paths
& 666 & 252 & 22
& 272 & 455 & 72
& 9 & 110 & 45
& 1{,}297 \\

KG+RAG Hybrid
& 277 & 290 & 33
& 87 & 335 & 102
& 4 & 54 & 41
& 1{,}977 \\

\methodname
& 283 & 255 & 19
& 83 & 338 & 84
& 6 & 52 & 26
& 2{,}054 \\

Merged-label KG
& 489 & 236 & 4
& 225 & 373 & 24
& 13 & 103 & 16
& 1{,}717 \\
\bottomrule
\end{tabular}%
}
\caption{
Severity confusion on graded positive pairs answered \texttt{YES} with a valid
severity, pooled over five LLMs. ``Not scored'' denotes graded positive evaluations
that are abstained on, answered \texttt{NO}, or have no valid severity label.
}
\label{tab:severity_confusion}
\end{table*}

Appendix~\ref{app:robustness} reports per-model detection results.

\subsection{Output Schema}
\label{app:schema}

The main methods are instructed to return a structured response with one field
per line:

\begin{figure}[h]
    \centering
    \begin{minipage}{0.99\columnwidth}

        \begin{tcolorbox}[
            promptstyle,
            title={Prompt Output Schema}
        ]

        \texttt{INTERACTION\_EXISTS: [YES / NO / UNKNOWN]}\\[0.6mm]

        \texttt{SEVERITY: [MAJOR / MODERATE / MINOR / NONE / UNKNOWN]}\\[0.6mm]

        \texttt{INTERACTION\_TYPE: [PHARMACOKINETIC /}\\
        \hspace*{1.5em}\texttt{PHARMACODYNAMIC / MIXED / UNKNOWN]}\\[0.6mm]

        \texttt{MECHANISM\_TYPE: [CYP\_METABOLISM /}\\
        \hspace*{1.5em}\texttt{PROTEIN\_BINDING / TRANSPORTER / PD\_SYNERGISM /}\\
        \hspace*{1.5em}\texttt{PD\_ANTAGONISM / OTHER / UNKNOWN]}\\[0.6mm]

        \texttt{MECHANISM: [one-sentence explanation]}\\[0.6mm]

        \texttt{CLINICAL\_RECOMMENDATION: [clinician action]}\\[0.6mm]

        \texttt{CONFIDENCE: [HIGH / MEDIUM / LOW / VERY\_LOW]}

        \end{tcolorbox}

    \end{minipage}
    \label{fig:prompt_output_schema}
\end{figure}

Self-verify appends a \texttt{CORRECTIONS\_MADE} line. TF-IDF RAG and
RAG+CoT omit the \texttt{CONFIDENCE} field. \methodname's
\textsc{Pair-level} prompt appends \texttt{KG\_CORRECTIONS}; its other three
coverage-specific prompts, like the corresponding KG+RAG Hybrid prompts, end
with a fixed \texttt{KG\_NOTE} line restating the coverage regime. The
\texttt{KG\_NOTE} is part of the prompt design rather than a scored output
field.

Merged-label KG replaces the detection and severity lines with a single
five-way label---Major, Moderate, Minor, No Interaction, or Unknown---which is
decoded as \texttt{YES} with the corresponding severity, \texttt{NO}, or
abstention. Exact prompt templates are given in Appendix~\ref{app:prompts}.

\subsection{Parsing and Failure Handling}
\label{app:parsing}

The parser reads each output field by case-insensitive matching on the field
label and discards free-form rationale outside the structured fields. A missing
\texttt{INTERACTION\_EXISTS} field defaults to \texttt{UNKNOWN}.
\texttt{CONTRAINDICATED} severity is mapped to \texttt{MAJOR};
\texttt{NONE} and \texttt{UNKNOWN} are treated as no valid severity answer.

The primary interaction decision is read from \texttt{INTERACTION\_EXISTS};
the \texttt{SEVERITY} field is retained for the secondary analysis in
Appendix~\ref{app:severity_scoring}. The \texttt{CONFIDENCE} field is not used as a prediction
score in the main evaluation. For the coverage-aware conditions it may be
dictated by the prompt; the \textsc{Pair-level} \methodname prompt offers all
confidence values, while the recorded coverage-tier value for that regime is
\texttt{HIGH}. The \texttt{MECHANISM} and
\texttt{CLINICAL\_RECOMMENDATION} fields are used only in the qualitative
analysis of Appendix~\ref{app:druglevel_qual}.

The primary parser expects a field label followed by its value. Some model
responses reproduce the value in brackets, for example
\texttt{INTERACTION\_EXISTS: [YES]}. To avoid interpreting the prompt template
option list itself as an answer, a second parsing pass fills a field only when
the response contains exactly one bracketed value for that field. This
\emph{bracket rule} is applied consistently to every experimental batch and
also to the \texttt{DDI\_CLASS} line of Merged-label KG. It recovers
435 detection answers in the main run on the scored pairs.

Misspelt or markdown-wrapped field labels are not automatically repaired and
remain at their default value. Appendix~\ref{app:selection} separately audits
the resulting \texttt{UNKNOWN} outputs and shows that the reported abstention
rates are overwhelmingly explicit model abstentions.

\subsection{Models, Experimental Batches, and Decoding}
\label{app:decoding}

The main run calls each of five models, including GPT-4o, GPT-5.4, Gemini 2.5 Flash, Grok 4.3,
and Llama 3.3 70B, once per method and pair.

All calls use temperature 0. The output limit is 1{,}024 tokens except for Gemini 2.5
Flash, whose reasoning tokens count toward that limit, so it runs without an
output-token cap. Every main-run response on the scored pairs ends with a normal stop,
including all 9{,}310 from Gemini 2.5 Flash; none is empty or cut
at a length limit.

Later batches use separate controls: A tests prompt/routing variants, B Evidence-only, C
adapted DDI systems, and D/E element-wise interventions. Prompt paraphrases, reruns,
Drug-level variants, snapshots, frontier models, and the extension use the
same decoding settings unless noted locally. All batches are scored on the same audited
labels: the main-benchmark batches on the 931 scored pairs and
the extension on its 1{,}959.

\subsection{Run-to-Run Agreement}
\label{app:run_variation}

Three runs issue byte-identical \methodname prompts over every evaluation to
measure residual variation at temperature 0: the batch-A control, the original wording
in the paraphrase experiment, and a dedicated rerun. On the
4{,}655 evaluations of the scored pairs, per-evaluation agreement is
93.7--94.3\% overall: 96.9--97.1\% for GPT-4o,
96.2--96.9\% for GPT-5.4, 92.6--92.8\% for Gemini 2.5 Flash,
84.9--87.2\% for Grok 4.3, and 97.9--98.5\% for Llama 3.3 70B.

Agreement by regime is 95.5--95.9\% for \textsc{Pair-level},
93.1--93.9\% for \textsc{Drug-level}, 93.3--94.2\% for
\textsc{Partial}, and 91.9--92.7\% for \textsc{Out-of-KG}.

Aggregate ranges are smaller: F1 0.005, recall
0.007, MCC 0.005, and
abstention 0.003. These are run-to-run ranges,
distinct from the paired significance tests in Appendix~\ref{app:statistical_testing}.

\subsection{Retrieval Implementations}
\label{app:retrieval_implementation}

The original TF-IDF retriever indexes 300 DrugBank interactions, queries only the two
drug names, and always supplies the top three passages. Top-1 cosine below 0.3 is logged
but does not change the prompt. TF-IDF RAG, RAG+CoT, and non-\textsc{Pair-level} KG+RAG
Hybrid use it.

Graph retrievers use the benchmark DrugBank database and profiles of
Appendix~\ref{app:evidence_representation}. MindMap receives five interactions per
available drug; StructGPT three top-ranked direct triples plus both profiles truncated
to 500 characters; K-Paths up to three paths, prioritising direct one-hop paths before
shared-partner two-hop paths.

Full-corpus retrieval changes only the index from 300 to 724{,}360 retained
interactions; queries, top-three cut-off, and prompts stay fixed
(Appendix~\ref{app:retrieval}).

\subsection{Statistical Testing}
\label{app:statistical_testing}

Unless stated otherwise, metrics pool the five main models. Paired comparisons use
5{,}000 pair-level bootstrap resamples of the 931 scored
pairs~\cite{miller2024errorbars}, or of the pairs in the regime being
compared; 95\% percentile intervals including zero are marked by parentheses.

Pair-level resampling retains all five model evaluations per pair. Because
responses from the five models to a given pair are clustered, inference for
pooled shared-answer contrasts uses these pair-level intervals; we do not use
a pooled McNemar test as evidence of significance. Random abstention is
simulated with 2{,}000 draws.

Prompt sensitivity is the maximum-minus-minimum pooled metric across three equivalent
wordings, a descriptive range rather than an interval, deviation, or significance
threshold.

\section{Prompt Templates and Controlled Interventions}
\label{app:prompts}

This appendix reproduces inference prompts.

\subsection{\methodname System Prompts}
\label{app:kgverifier_system_prompts}

\begin{figure}[htbp]
    \centering
    \begin{minipage}{0.99\columnwidth}

        \begin{tcolorbox}[
            promptstyle,
            title={\methodname System Prompts}
        ]

        {\fontsize{8.5}{9}\selectfont\bfseries
        --- PAIR-LEVEL AND DRUG-LEVEL ---}\\[0.8mm]

        You are a clinical pharmacist verifying a drug interaction claim
        against a structured medical knowledge base.\\[0.8mm]

        Use ONLY the knowledge base data provided. Do not add information
        not present there.\\[0.8mm]

        Use only the exact response format requested.\\[1.5mm]

        {\fontsize{8.5}{9}\selectfont\bfseries
        --- PARTIAL AND OUT-OF-KG ---}\\[0.8mm]

        You are a clinical pharmacist evaluating a drug--drug interaction
        using your pharmacological knowledge. The structured knowledge base
        does not contain a record for this drug pair.\\[0.8mm]

        Be appropriately cautious. Use only the exact response format
        requested.

        \end{tcolorbox}

    \end{minipage}
    \caption{System prompts used by \methodname.}
    \label{fig:kg_verifier_system_prompts}
\end{figure}

\subsection{Pair-Level Prompt}
\label{app:pair_prompt}

The \textsc{Pair-level} template supplies the direct description. The free DrugBank
export has no structured interaction type, mechanism, or recommendation, so those three
lines are always empty.

\begin{figure}[H]
    \centering
    \begin{minipage}{0.99\columnwidth}

        \begin{tcolorbox}[
            promptstyle,
            title={Pair-level Prompt}
        ]

        Evaluate the drug--drug interaction between the following drug pair.
        DrugBank contains a record involving these drugs, but the clinical
        significance is uncertain.\\[1.2mm]

        Drug A: \texttt{<drug\_a>}\\
        Drug B: \texttt{<drug\_b>}\\[1.5mm]

        {\fontsize{8.5}{9}\selectfont\bfseries
        --- STRUCTURED KNOWLEDGE BASE DATA ---}\\[0.8mm]

        Description: \texttt{<description>}\\
        Interaction type: None\\
        Mechanism type: None\\
        Recommendation: None\\[0.8mm]

        {\fontsize{8.5}{9}\selectfont\bfseries
        --- END ---}\\[1.5mm]

        Use the knowledge base evidence above together with your clinical
        knowledge to assess whether a clinically significant interaction
        exists between these two drugs.\\[1.5mm]

        Respond using EXACTLY this format
        (one line per field, no extra text):\\[1.2mm]

        \texttt{<output schema, CONFIDENCE offered freely>}\\[0.8mm]

        \texttt{KG\_CORRECTIONS:}
        <list any corrections made, or "None">

        \end{tcolorbox}

    \end{minipage}
    \caption{\methodname prompt for \textsc{Pair-level} cases.}
    \label{fig:pair_level_prompt}
\end{figure}


\subsection{Drug-Level Prompt}
\label{app:drug_prompt}

For \textsc{Drug-level} pairs, both drug profiles are shown while the prompt
explicitly states that no direct pair record is present.

\begin{figure}[htbp]
    \centering
    \begin{minipage}{0.99\columnwidth}

        \begin{tcolorbox}[
            promptstyle,
            title={Drug-level Prompt}
        ]

        Evaluate the drug--drug interaction between:\\[0.8mm]

        Drug A: \texttt{<drug\_a>}\\
        Drug B: \texttt{<drug\_b>}\\[1.5mm]

        {\fontsize{8.5}{9}\selectfont\bfseries
        --- KNOWLEDGE BASE STATUS ---}\\[0.8mm]

        DrugBank contains individual records for BOTH
        \texttt{<drug\_a>} and \texttt{<drug\_b>}, but does NOT have a
        direct pair interaction record for this combination. Use the
        pharmacological profiles below together with your clinical knowledge
        to assess whether an interaction is likely.\\[1.2mm]

        Known pharmacological profile of \texttt{<drug\_a>}:\\[0.6mm]

        \texttt{<profile\_a>}\\[1.2mm]

        Known pharmacological profile of \texttt{<drug\_b>}:\\[0.6mm]

        \texttt{<profile\_b>}\\[0.8mm]

        {\fontsize{8.5}{9}\selectfont\bfseries
        --- END ---}\\[1.5mm]

        Using the knowledge base evidence above, assess whether an
        interaction is likely:\\[1.2mm]

        \texttt{<output schema, CONFIDENCE dictated MEDIUM>}\\[0.8mm]

        \texttt{KG\_NOTE:}
        DrugBank knows both drugs but has no pair interaction record.

        \end{tcolorbox}

    \end{minipage}
    \caption{\methodname prompt for \textsc{Drug-level} cases.}
    \label{fig:drug_level_prompt}
\end{figure}

\subsection{Partial Prompt}
\label{app:partial_prompt}
The \textsc{Partial} template supplies the available profile verbatim as used.

\begin{figure}[H]
    \centering
    \begin{minipage}{0.99\columnwidth}

        \begin{tcolorbox}[
            promptstyle,
            title={Partial Prompt}
        ]

        Evaluate the drug--drug interaction between:\\[0.8mm]

        Drug A: \texttt{<drug\_a>}\\
        Drug B: \texttt{<drug\_b>}\\[1.5mm]

        {\fontsize{8.5}{9}\selectfont\bfseries
        --- KNOWLEDGE BASE STATUS ---}\\[0.8mm]

        DrugBank contains a record for \texttt{<known\_drug>} but NOT
        for \texttt{<unknown\_drug>}. Evidence is incomplete -- only
        one drug is in the structured knowledge base.\\[1.2mm]

        Known pharmacological profile of \texttt{<known\_drug>}:\\[0.6mm]

        \texttt{<known\_profile>}\\[0.8mm]

        {\fontsize{8.5}{9}\selectfont\bfseries
        --- END ---}\\[1.5mm]

        {\fontsize{8.5}{9}\selectfont\bfseries
        --- ASSESSMENT INSTRUCTIONS ---}\\[0.8mm]

        Use the pharmacological profile above together with your clinical
        knowledge to assess whether a clinically significant interaction
        exists. Consider metabolic pathways, pharmacodynamic effects, and
        known drug classes. Make your best clinical judgment based on all
        available evidence.\\[0.8mm]

        {\fontsize{8.5}{9}\selectfont\bfseries
        --- END ---}\\[1.5mm]

        Provide your assessment:\\[1.2mm]

        \texttt{<output schema, CONFIDENCE dictated LOW>}\\[0.8mm]

        \texttt{KG\_NOTE:}
        Only \texttt{<known\_drug>} found in DrugBank;
        \texttt{<unknown\_drug>} absent.

        \end{tcolorbox}

    \end{minipage}
    \caption{\methodname prompt for \textsc{Partial} cases.}
    \label{fig:partial_prompt}
\end{figure}

Here ``absent'' means outside the interaction KG (Appendix~\ref{app:name_resolution}).

\subsection{Out-of-KG Prompt}
\label{app:outofkg_prompt}

For \textsc{Out-of-KG} pairs, no structured evidence from the constructed KG
is supplied.

\begin{figure}[H]
    \centering
    \begin{minipage}{0.99\columnwidth}

        \begin{tcolorbox}[
            promptstyle,
            title={Out-of-KG Prompt}
        ]

        Evaluate the drug--drug interaction between:\\[0.8mm]

        Drug A: \texttt{<drug\_a>}\\
        Drug B: \texttt{<drug\_b>}\\[1.5mm]

        {\fontsize{8.5}{9}\selectfont\bfseries
        --- KNOWLEDGE BASE STATUS ---}\\[0.8mm]

        Neither \texttt{<drug\_a>} nor \texttt{<drug\_b>} is present in the
        DrugBank structured knowledge base. No structured external evidence
        is available for this pair.\\[0.8mm]

        {\fontsize{8.5}{9}\selectfont\bfseries
        --- END ---}\\[1.5mm]

        {\fontsize{8.5}{9}\selectfont\bfseries
        --- ASSESSMENT INSTRUCTIONS ---}\\[0.8mm]

        No structured knowledge base record exists for this pair. Use your
        pharmacological and clinical knowledge to assess this interaction.
        Consider the drug classes, mechanisms of action, metabolic pathways,
        and known clinical outcomes for similar drug combinations. Make your
        best clinical judgment based on available medical knowledge.\\[0.8mm]

        {\fontsize{8.5}{9}\selectfont\bfseries
        --- END ---}\\[1.5mm]

        Provide your assessment:\\[1.2mm]

        \texttt{<output schema, CONFIDENCE dictated VERY\_LOW>}\\[0.8mm]

        \texttt{KG\_NOTE:}
        Neither drug found in DrugBank; response based on parametric
        knowledge only.

        \end{tcolorbox}

    \end{minipage}
    \caption{\methodname prompt for \textsc{Out-of-KG} cases.}
    \label{fig:out_of_kg_prompt}
\end{figure}

\subsection{Evidence-Only Prompt}
\label{app:evidence_only_prompt}

Evidence-only is used to separate the evidence itself from explicit coverage
disclosure. It receives the same evidence as \methodname for each case but
uses one common system/user framing across the four regimes. It removes the
coverage statement, scenario-specific instructions and field hints, dictated
\texttt{CONFIDENCE}, and \texttt{KG\_NOTE}.

\begin{figure}[H]
    \centering
    \begin{minipage}{0.99\columnwidth}

        \begin{tcolorbox}[
            promptstyle,
            title={Evidence-only Prompt}
        ]

        Evaluate the drug--drug interaction between:\\[0.8mm]

        Drug A: \texttt{<drug\_a>}\\
        Drug B: \texttt{<drug\_b>}\\[1.5mm]

        {\fontsize{8.5}{9}\selectfont\bfseries
        --- KNOWLEDGE BASE EXCERPT ---}\\[0.8mm]

        \texttt{<same evidence as \methodname>}\\[0.8mm]

        {\fontsize{8.5}{9}\selectfont\bfseries
        --- END ---}\\[1.5mm]

        Respond using EXACTLY this format
        (one line per field, no extra text):\\[1.2mm]

        \texttt{<output schema, CONFIDENCE offered freely>}

        \end{tcolorbox}

    \end{minipage}
    \caption{Evidence-only prompt used in evidence-only experiment.}
    \label{fig:evidence_only_prompt}
\end{figure}

\subsection{Text-Retrieval Prompts}
\label{app:retrieval_prompts}

\paragraph{TF-IDF RAG.}
The three retrieved passages are placed before the queried pair. This method
and RAG+CoT omit the \texttt{CONFIDENCE} line from the output schema.

\begin{figure}[htbp]
    \centering
    \begin{minipage}{0.99\columnwidth}

        \begin{tcolorbox}[
            promptstyle,
            title={TF-IDF RAG Prompt}
        ]

        Retrieved knowledge base passages:\\[0.8mm]

        {\fontsize{8.5}{9}\selectfont\bfseries
        --- RETRIEVED KNOWLEDGE BASE PASSAGES ---}\\[0.8mm]

        \texttt{<context>}\\[0.8mm]

        {\fontsize{8.5}{9}\selectfont\bfseries
        --- END ---}\\[1.5mm]

        Using the retrieved passages above as evidence, together with your
        clinical knowledge, evaluate:\\[0.8mm]

        Drug A: \texttt{<drug\_a>}\\
        Drug B: \texttt{<drug\_b>}\\[1.5mm]

        Respond using EXACTLY this format (no extra text):\\[1.2mm]

        \texttt{<output schema without CONFIDENCE>}

        \end{tcolorbox}

    \end{minipage}
    \caption{TF-IDF RAG prompt.}
    \label{fig:tfidf_rag_prompt}
\end{figure}

\paragraph{RAG+CoT.}
RAG+CoT uses the same three passages and five reasoning steps. Unlike other main-method
system prompts, it favours detecting an interaction when in doubt because it treats a
missed interaction as more dangerous than a false alarm.

\begin{figure}[htbp]
    \centering
    \begin{minipage}{0.99\columnwidth}

        \begin{tcolorbox}[
            promptstyle,
            title={RAG+CoT Prompt}
        ]

        Retrieved knowledge base passages:\\[0.8mm]

        {\fontsize{8.5}{9}\selectfont\bfseries
        --- RETRIEVED KNOWLEDGE BASE PASSAGES ---}\\[0.8mm]

        \texttt{<context>}\\[0.8mm]

        {\fontsize{8.5}{9}\selectfont\bfseries
        --- END ---}\\[1.5mm]

        Using the retrieved passages above as evidence, think step by step:\\[1.2mm]

        \textbf{Step 1 -- Drug profiles:}
        What are the key pharmacological properties of
        \texttt{<drug\_a>} and \texttt{<drug\_b>}?\\[0.8mm]

        \textbf{Step 2 -- Metabolic pathways:}
        Do they share CYP enzymes, transporters, or protein binding sites?\\[0.8mm]

        \textbf{Step 3 -- Pharmacodynamic effects:}
        Could they produce synergistic or antagonistic effects?\\[0.8mm]

        \textbf{Step 4 -- Clinical evidence:}
        What does the retrieved evidence suggest?\\[0.8mm]

        \textbf{Step 5 -- Final judgment:}
        Based on ALL the above, does a clinically significant interaction
        exist?\\[1.5mm]

        After your reasoning, provide your final answer in EXACTLY this
        format:\\[1.2mm]

        \texttt{<output schema without CONFIDENCE>}

        \end{tcolorbox}

    \end{minipage}
    \caption{RAG+CoT prompt.}
    \label{fig:rag_cot_prompt}
\end{figure}

The full-corpus retrieval experiments in
Appendix~\ref{app:retrieval} use these same prompt templates and change only
the retrieval corpus.

\subsection{KG+RAG Hybrid Prompt}
\label{app:hybrid_prompt}

For \textsc{Pair-level} cases, KG+RAG Hybrid reuses the \methodname answer from
the same run and is therefore identical on that regime. For the other three
regimes it retains the structured KG evidence and dictated
\texttt{CONFIDENCE}, adds three TF-IDF passages in a second evidence block, and
uses a reworded prompt. The \textsc{Drug-level} form is shown below.

\begin{figure}[htbp]
    \centering
    \begin{minipage}{0.99\columnwidth}

        \begin{tcolorbox}[
            promptstyle,
            title={KG+RAG Hybrid Prompt}
        ]

        {\fontsize{8.5}{9}\selectfont\bfseries
        --- STRUCTURED KNOWLEDGE BASE (DrugBank) ---}\\[0.8mm]

        \texttt{<coverage statement and profiles of \methodname>}\\[0.8mm]

        {\fontsize{8.5}{9}\selectfont\bfseries
        --- END STRUCTURED DATA ---}\\[1.5mm]

        {\fontsize{8.5}{9}\selectfont\bfseries
        --- RETRIEVED TEXT PASSAGES ---}\\[0.8mm]

        \texttt{<rag\_context>}\\[0.8mm]

        {\fontsize{8.5}{9}\selectfont\bfseries
        --- END RETRIEVED PASSAGES ---}\\[1.5mm]

        Using ALL evidence above (structured profiles + retrieved passages),
        assess whether an interaction is likely. The absence of a DrugBank
        pair record is informative but not definitive -- use the retrieved
        passages and your clinical knowledge to reason about possible
        interactions.\\[1.5mm]

        \texttt{<output schema, CONFIDENCE dictated MEDIUM>}\\[0.8mm]

        \texttt{KG\_NOTE:}
        DrugBank knows both drugs but has no pair interaction record.

        \end{tcolorbox}

    \end{minipage}
    \caption{Drug-level form of the KG+RAG Hybrid prompt.}
    \label{fig:kg_rag_hybrid_prompt}
\end{figure}

The \textsc{Partial} and \textsc{Out-of-KG} forms differ in their coverage
statement, available structured evidence, instructions, and field hints; the
\textsc{Out-of-KG} version also changes the \texttt{KG\_NOTE}. Because the
Hybrid prompt changes both evidence and framing relative to \methodname, it is
not interpreted as a single-factor intervention.

\subsection{Multi-Factor Prompt Variants}
\label{app:multifactor_interventions}

The earlier variants below change multiple components and serve as diagnostics, not
single-factor causal tests.

\paragraph{Merged-label KG.}
Merged-label KG uses the same four-scenario routing and the same selected
evidence as \methodname, but it changes multiple prompt elements in addition
to merging detection and severity.

Across all scenarios it changes the task line, instructions, and evidence
block. On \textsc{Drug-level}, \textsc{Partial}, and \textsc{Out-of-KG}, it
also changes the field hints and removes \texttt{KG\_NOTE}. On
\textsc{Partial} and \textsc{Out-of-KG}, part of the coverage statement is
changed. On \textsc{Pair-level}, it removes \texttt{KG\_CORRECTIONS}, dictates
\texttt{CONFIDENCE} as \texttt{HIGH} rather than offering the full range, and
presents the pair record as documented rather than as having uncertain
clinical significance.

The \textsc{Pair-level} form is:

\begin{figure}[htbp]
    \centering
    \begin{minipage}{0.99\columnwidth}

        \begin{tcolorbox}[
            promptstyle,
            title={Merged-label KG Prompt}
        ]

        Classify the drug--drug interaction severity using the structured
        knowledge base below.\\[0.8mm]

        Drug A: \texttt{<drug\_a>}\\
        Drug B: \texttt{<drug\_b>}\\[1.5mm]

        {\fontsize{8.5}{9}\selectfont\bfseries
        --- STRUCTURED KNOWLEDGE BASE DATA ---}\\[0.8mm]

        Confirmed: DrugBank has a documented interaction record for this
        drug pair.\\[0.6mm]

        Description: \texttt{<description>}\\[0.8mm]

        {\fontsize{8.5}{9}\selectfont\bfseries
        --- END ---}\\[1.5mm]

        Based on the knowledge base evidence, classify the interaction
        severity directly:\\[1.2mm]

        Major / Moderate / Minor / No\_Interaction / Unknown\\[0.8mm]

        \texttt{<remaining schema fields>}

        \end{tcolorbox}

    \end{minipage}
    \caption{Pair-level form of the Merged-label KG prompt.}
    \label{fig:ddi_severity_classification_prompt}
\end{figure}

\paragraph{Broad no-disclosure arm (A1).}
The second arm of batch A removes the coverage disclosure from the user prompt.
Specifically, it removes the coverage statement, scenario-specific
instructions and field hints, evidence-block wording, and \texttt{KG\_NOTE};
for \textsc{Pair-level} cases it also changes the task-line wording and removes
\texttt{KG\_CORRECTIONS}. The evidence, system prompt, and
\texttt{CONFIDENCE} line are retained. For \textsc{Partial} and
\textsc{Out-of-KG}, the unchanged system prompt still states that the
knowledge base contains no record for the queried pair.

\paragraph{Free-confidence arm (A2).}
The third arm of batch A keeps the coverage statements and
\texttt{KG\_NOTE} lines unchanged and opens the \texttt{CONFIDENCE} field to
the full range instead of dictating its value. Since the \textsc{Pair-level}
prompt already offers the full range, this arm differs from \methodname only
on \textsc{Drug-level}, \textsc{Partial}, and \textsc{Out-of-KG}. Because
this arm changes only the confidence constraint, it is included among the
single-factor interventions below.

\paragraph{Merged-label evidence block (D4).}
This arm renders the evidence block using the Merged-label KG format. On
\textsc{Drug-level} pairs it also drops the sentence instructing the model to
use the two profiles, and on \textsc{Partial} and \textsc{Out-of-KG} it
changes part of the coverage wording. It is therefore treated as a
multi-factor intervention.

\paragraph{Knowledge-base-only instruction removal (E3).}
This arm removes only the sentence
``Use ONLY the knowledge base data provided. Do not add information not present
there.'' from the \textsc{Pair-level}/\textsc{Drug-level} system prompt. It is
run on the \textsc{Pair-level} and \textsc{Drug-level} pairs (240 and 265 scored pairs). Because
it changes the system prompt rather than one of the five user-prompt factors
isolated below, it is analysed separately.

\subsection{Single-Factor Intervention Definitions}
\label{app:single_factor_definitions}

Five later interventions change one \methodname prompt factor at a time
(Table~\ref{tab:prompt_factor_definitions}); Appendix~\ref{app:ablation} reports their
results.

\begin{table*}[htbp]
\centering
\small
\resizebox{\ifdim\width>\textwidth\textwidth\else\width\fi}{!}{%
\begin{tabular}{@{}lll@{}}
\toprule
\textbf{Arm} & \textbf{Factor changed} & \textbf{Intervention} \\
\midrule

E1
& Coverage wording
& Remove every sentence or clause that states the coverage regime,
  except \texttt{KG\_NOTE}; retain evidence, other instructions,
  \texttt{CONFIDENCE}, and output lines. \\

D1
& \texttt{KG\_NOTE}
& Remove only the fixed \texttt{KG\_NOTE} line on
  \textsc{Drug-level}, \textsc{Partial}, and \textsc{Out-of-KG}. \\

A2
& Dictated \texttt{CONFIDENCE}
& Replace the fixed \texttt{CONFIDENCE} value with the full offered range;
  all other prompt content is unchanged. \\

E2
& Evidence layout
& Render the drug profiles inline as in the Merged-label evidence block while
  keeping every sentence and instruction unchanged. \\

D3
& Output lines
& Replace the separate detection and severity fields with the
  \texttt{DDI\_CLASS} line, decoded using the same mapping as Merged-label KG;
  all other prompt content is unchanged. \\

\bottomrule
\end{tabular}%
}
\caption{
Definitions of the five single-factor prompt interventions. Each arm is
compared with the unchanged \methodname control from the same experimental
batch.
}
\label{tab:prompt_factor_definitions}
\end{table*}

The interventions are implemented as follows.

\paragraph{Coverage wording (E1).}
E1 removes every sentence and clause that states the coverage regime while
leaving the fixed \texttt{KG\_NOTE} line unchanged. This includes the coverage
statement itself; on \textsc{Out-of-KG}, this removes the entire status block.
It also removes the no-record sentence that opens the \textsc{Out-of-KG}
instructions, the no-record sentence from the \textsc{Partial}/
\textsc{Out-of-KG} system prompt, and no-record clauses in the field hints.
On \textsc{Pair-level}, only the clause stating that DrugBank contains a record
is removed; the record itself and the statement that its clinical significance
is uncertain remain. The evidence, all remaining instructions,
\texttt{KG\_NOTE}, dictated \texttt{CONFIDENCE}, and output lines are
unchanged.

\paragraph{\texttt{KG\_NOTE} removal (D1).}
D1 removes only the fixed \texttt{KG\_NOTE} line. It applies to the 265
\textsc{Drug-level}, 325 \textsc{Partial}, and 101 \textsc{Out-of-KG} scored pairs;
the \textsc{Pair-level} prompt does not contain this line.

\paragraph{Dictated \texttt{CONFIDENCE} removal (A2).}
A2 leaves all coverage statements, evidence, instructions, field hints, and
\texttt{KG\_NOTE} lines unchanged, but replaces the dictated
\texttt{CONFIDENCE} value with the full range. It therefore differs from the
control only on \textsc{Drug-level}, \textsc{Partial}, and
\textsc{Out-of-KG}, because \textsc{Pair-level} already offers the full range.

\paragraph{Evidence layout (E2).}
E2 renders the profiles inline, following the layout used by Merged-label KG,
while preserving every sentence and instruction. It is run on the 265
\textsc{Drug-level} and 325 \textsc{Partial} scored pairs. It is not run on
\textsc{Pair-level}, where the Merged-label evidence block would additionally
change the record framing.

\paragraph{Output lines (D3).}
D3 replaces the separate
\texttt{INTERACTION\_EXISTS} and \texttt{SEVERITY} lines with the
\texttt{DDI\_CLASS} line used by Merged-label KG and decodes the five classes
in the same way. No other prompt element is changed.

The prompt modifications above were verified case by case against the
corresponding \methodname control. For the main-run prompt templates, which
were not stored verbatim, the prompts were rendered using the code from the
original run and matched against the prompt hash recorded at inference time.

\section{Coverage-Stratified and Class-Prior Diagnostics}
\label{app:coverage_results}

This appendix reports results by coverage regime and tests how much aggregate
performance the regime-specific label prior alone can explain
(Section~\ref{sec:results:llm_underpredicts}).

The four regimes should be interpreted as evidence states rather than as an ordinal
difficulty scale. Their positive rates differ substantially: all
240 \textsc{Pair-level} pairs are positive, against
85 of 265
\textsc{Drug-level} pairs (32.1\%),
235 of 325
\textsc{Partial} pairs (72.3\%), and
84 of 101
\textsc{Out-of-KG} pairs (83.2\%).
Consequently, raw F1 values are not directly comparable across regimes.

\subsection{Full Results by Coverage Regime}
\label{app:full_scenario_results}

Table~\ref{tab:scenario_fpfnr} reports within-regime sensitivity, specificity, F1
(answered evaluations), and abstention (all evaluations); \textsc{Pair-level} has no
negative pair, so only its sensitivity and abstention are defined. Micro-aggregating
answered positive evaluations over \textsc{Drug-level}, \textsc{Partial}, and
\textsc{Out-of-KG} gives non-\textsc{Pair-level} recall of
0.540 for LLM-only, 0.561 for
Self-verify, 0.362 for TF-IDF RAG,
0.345 for MindMap, 0.478 for
StructGPT, and 0.406 for K-Paths.

The table makes the heterogeneity hidden by aggregate evaluation explicit.
For LLM-only, sensitivity falls from 0.836 on \textsc{Pair-level} to
0.486 on \textsc{Drug-level},
0.589 on \textsc{Partial}, and
0.455 on \textsc{Out-of-KG}. Several KG-based methods
show the strongest sensitivity when a direct pair record exists but substantially
lower sensitivity when that relation is unavailable.

\methodname exhibits a different operating point across regimes. Its
sensitivity is 0.996 on \textsc{Pair-level},
0.274 on \textsc{Drug-level},
0.832 on \textsc{Partial}, and
0.693 on \textsc{Out-of-KG}, with abstention
rates of 0.374, 0.562,
0.590, and 0.572,
respectively. Its particularly low \textsc{Drug-level} sensitivity motivates the
targeted analysis in Appendix~\ref{app:druglevel}.

\begin{table*}[htbp]
\centering
\scriptsize
\setlength{\tabcolsep}{2.4pt}
\renewcommand{\arraystretch}{1.02}
\resizebox{\textwidth}{!}{%
\begin{tabular}{@{}l
rr
rrrr
rrrr
rrrr@{}}
\toprule
\multirow{2}{*}{\textbf{Method}}
&
\multicolumn{2}{c}{\textbf{Pair-level} ($n=1{,}200$)}
&
\multicolumn{4}{c}{\textbf{Drug-level} ($n=1{,}325$)}
&
\multicolumn{4}{c}{\textbf{Partial} ($n=1{,}625$)}
&
\multicolumn{4}{c}{\textbf{Out-of-KG} ($n=505$)}
\\
\cmidrule(lr){2-3}
\cmidrule(lr){4-7}
\cmidrule(lr){8-11}
\cmidrule(lr){12-15}
&
Sens & Abst
&
Sens & Spec & Abst & F1
&
Sens & Spec & Abst & F1
&
Sens & Spec & Abst & F1
\\
\midrule
LLM-only
& 0.836 & 0.082
& 0.486 & 0.864 & 0.174 & 0.550
& 0.589 & 0.859 & 0.134 & 0.717
& 0.455 & 0.932 & 0.158 & 0.619
\\

Self-verify
& 0.833 & 0.068
& 0.542 & 0.804 & 0.127 & 0.554
& 0.605 & 0.836 & 0.091 & 0.725
& 0.455 & 0.899 & 0.091 & 0.617
\\

TF-IDF RAG
& 0.661 & 0.248
& 0.338 & 0.938 & 0.223 & 0.455
& 0.395 & 0.936 & 0.234 & 0.555
& 0.294 & 1.000 & 0.238 & 0.455
\\

RAG+CoT
& 0.809 & 0.432
& 0.473 & 0.860 & 0.608 & 0.547
& 0.543 & 0.840 & 0.484 & 0.677
& 0.455 & 1.000 & 0.499 & 0.625
\\

MindMap
& 0.737 & 0.108
& 0.331 & 0.920 & 0.118 & 0.439
& 0.372 & 0.924 & 0.078 & 0.531
& 0.284 & 0.988 & 0.044 & 0.441
\\

StructGPT
& 0.996 & 0.000
& 0.321 & 0.895 & 0.071 & 0.415
& 0.551 & 0.903 & 0.274 & 0.691
& 0.483 & 0.944 & 0.337 & 0.645
\\

K-Paths
& 0.982 & 0.001
& 0.397 & 0.818 & 0.091 & 0.444
& 0.434 & 0.926 & 0.089 & 0.593
& 0.340 & 0.976 & 0.053 & 0.506
\\

KG+RAG Hybrid
& 0.996 & 0.374
& 0.312 & 0.932 & 0.027 & 0.427
& 0.550 & 0.885 & 0.302 & 0.689
& 0.327 & 1.000 & 0.311 & 0.493
\\

\methodname
& 0.996 & 0.374
& 0.274 & 0.931 & 0.562 & 0.386
& 0.832 & 0.775 & 0.590 & 0.870
& 0.693 & 0.811 & 0.572 & 0.800
\\

Merged-label KG
& 1.000 & 0.223
& 0.302 & 0.940 & 0.691 & 0.422
& 0.898 & 0.714 & 0.647 & 0.905
& 0.698 & 0.949 & 0.549 & 0.817
\\
\bottomrule
\end{tabular}%
}
\caption{
Detection by coverage regime, pooled over five LLMs.
Sensitivity, specificity, and F1 are computed on answered evaluations;
Abst is the abstention rate. \textsc{Pair-level} contains only positive pairs.
\methodname and KG+RAG Hybrid share the \textsc{Pair-level} prompt by
construction.
}
\label{tab:scenario_fpfnr}
\end{table*}

\subsection{Within-Regime MCC}
\label{app:scenario_mcc}

Because positive prevalence differs by regime, Table~\ref{tab:rev_scenario_mcc} compares
answered-case MCC within each regime that contains negative pairs rather than F1 across
regimes. Parentheses mark differences from \methodname whose paired-bootstrap 95\%
interval includes zero; they do not quantify uncertainty in the displayed MCC.

\begin{table}[htbp]
\centering
\small
\resizebox{\ifdim\width>\columnwidth\columnwidth\else\width\fi}{!}{%
\begin{tabular}{@{}lccc@{}}
\toprule
\textbf{Method}
& \textbf{Drug-level}
& \textbf{Partial}
& \textbf{Out-of-KG}
\\
\midrule
LLM-only & (0.379) & 0.401 & (0.299) \\
Self-verify & (0.350) & 0.395 & 0.273 \\
TF-IDF RAG & (0.358) & 0.334 & 0.264 \\
RAG+CoT & (0.363) & 0.344 & (0.349) \\
MindMap & (0.319) & 0.297 & 0.244 \\
StructGPT & (0.266) & 0.423 & (0.360) \\
K-Paths & (0.230) & 0.344 & 0.267 \\
KG+RAG Hybrid & (0.322) & 0.400 & (0.287) \\
\methodname & 0.281 & 0.572 & 0.388 \\
Merged-label KG & (0.327) & (0.601) & 0.495 \\
\bottomrule
\end{tabular}%
}
\caption{
MCC on answered evaluations by coverage regime, pooled over five LLMs.
Parentheses mark differences from \methodname whose 95\% paired-bootstrap
interval includes zero.
}
\label{tab:rev_scenario_mcc}
\end{table}

Relative to LLM-only, \methodname has significantly higher MCC on \textsc{Partial}
pairs
($+$0.171 [$+$0.119, $+$0.219]), while the
differences on \textsc{Drug-level}
($-$0.098 [$-$0.209, $+$0.010]) and
\textsc{Out-of-KG}
($+$0.090 [$-$0.025, $+$0.199]) are not
distinguishable under the paired-bootstrap comparison.

\subsection{Label-Prior Baselines}
\label{app:baselines}

Inside each regime, Table~\ref{tab:app_baselines} gives the full-regime
always-\texttt{YES} F1 as a label-prior reference. For a like-for-like
answered-case comparison, it also reports each method's F1 minus the F1 of
always answering \texttt{YES} on \emph{that method's answered subset}.
Every method's MCC interval excludes zero in \textsc{Drug-level},
\textsc{Partial}, and \textsc{Out-of-KG}; the smallest lower bound is 0.148.
All methods fall below their matched-subset prior in \textsc{Out-of-KG},
while \methodname and Merged-label KG exceed it in \textsc{Partial}.
The matched-subset differences are descriptive point estimates; their
uncertainty has not been separately estimated.

\begin{table}[htbp]
\centering
\small
\resizebox{\ifdim\width>\columnwidth\columnwidth\else\width\fi}{!}{%
\begin{tabular}{@{}lccc@{}}
\toprule
& \textbf{Drug-level} & \textbf{Partial} & \textbf{Out-of-KG} \\
\midrule
Full-regime always-\texttt{YES} F1 & 0.486 & 0.839 & 0.908 \\
\midrule
\multicolumn{4}{@{}l}{\textit{Answered F1 minus matched-subset always-\texttt{YES} F1}} \\
LLM-only & $+$0.059 & $-$0.123 & $-$0.287 \\
Self-verify & $+$0.068 & $-$0.114 & $-$0.289 \\
TF-IDF RAG & $-$0.005 & $-$0.266 & $-$0.447 \\
RAG+CoT & $+$0.024 & $-$0.163 & $-$0.284 \\
MindMap & $-$0.038 & $-$0.300 & $-$0.462 \\
StructGPT & $-$0.067 & $-$0.129 & $-$0.235 \\
K-Paths & $-$0.039 & $-$0.242 & $-$0.398 \\
KG+RAG Hybrid & $-$0.050 & $-$0.141 & $-$0.405 \\
\methodname & $-$0.099 & $+$0.024 & $-$0.106 \\
Merged-label KG & $-$0.057 & $+$0.036 & $-$0.089 \\
\bottomrule
\end{tabular}%
}
\caption{
The first row reports each regime's label prior on all its pairs. The other
rows compare answered-case F1 with always-\texttt{YES} F1 on the same answered
evaluations, pooled over five LLMs; these differences have no interval claim.
}
\label{tab:app_baselines}
\end{table}

\subsection{Balanced Subsamples}
\label{app:balanced}

Because the regimes are imbalanced in different directions, we also score every
method on class-balanced subsamples. Inside \textsc{Drug-level}, \textsc{Partial},
and \textsc{Out-of-KG}, each draw keeps every pair of the smaller class and as many pairs
of the larger class drawn without replacement
(170,
180, and
34 pairs), and the three
balanced samples are also pooled. We take 2{,}000
draws (seed 20260818) and report the mean and the 2.5th and 97.5th percentiles over
draws (Table~\ref{tab:app_balanced}). This range describes sensitivity to which pairs
of the larger class are kept, not a confidence interval; \textsc{Out-of-KG} has only
17 negative pairs, so its range is wide.

Balancing preserves the direction of the within-regime comparisons. \methodname's MCC
stays below LLM-only's on \textsc{Drug-level}
($-$0.106
[$-$0.163,
$-$0.044]) and above it on
\textsc{Partial}
($+$0.144
[$+$0.105,
$+$0.184]); pooled over the
three regimes, the two are close
($+$0.010
[$-$0.018,
$+$0.037]).

\begin{table}[htbp]
\centering
\small
\resizebox{\ifdim\width>\columnwidth\columnwidth\else\width\fi}{!}{%
\begin{tabular}{@{}lcccc@{}}
\toprule
\textbf{Method} & \textbf{Drug-level} & \textbf{Partial} & \textbf{Out-of-KG} & \makecell{\textbf{Three}\\\textbf{pooled}} \\
\midrule
LLM-only & 0.379 & 0.465 & 0.440 & 0.425 \\
\quad\scriptsize range & \scriptsize 0.332--0.425 & \scriptsize 0.410--0.516 & \scriptsize 0.304--0.574 & \scriptsize 0.390--0.458 \\
Self-verify & 0.358 & 0.454 & 0.396 & 0.407 \\
\quad\scriptsize range & \scriptsize 0.312--0.404 & \scriptsize 0.403--0.504 & \scriptsize 0.269--0.521 & \scriptsize 0.373--0.439 \\
TF-IDF RAG & 0.348 & 0.401 & 0.421 & 0.379 \\
\quad\scriptsize range & \scriptsize 0.314--0.381 & \scriptsize 0.351--0.451 & \scriptsize 0.301--0.547 & \scriptsize 0.349--0.408 \\
RAG+CoT & 0.356 & 0.400 & 0.539 & 0.393 \\
\quad\scriptsize range & \scriptsize 0.307--0.411 & \scriptsize 0.335--0.462 & \scriptsize 0.399--0.683 & \scriptsize 0.351--0.435 \\
MindMap & 0.312 & 0.358 & 0.387 & 0.340 \\
\quad\scriptsize range & \scriptsize 0.276--0.352 & \scriptsize 0.307--0.406 & \scriptsize 0.284--0.490 & \scriptsize 0.310--0.369 \\
StructGPT & 0.265 & 0.490 & 0.498 & 0.379 \\
\quad\scriptsize range & \scriptsize 0.221--0.311 & \scriptsize 0.429--0.549 & \scriptsize 0.344--0.656 & \scriptsize 0.344--0.413 \\
K-Paths & 0.237 & 0.415 & 0.412 & 0.333 \\
\quad\scriptsize range & \scriptsize 0.192--0.282 & \scriptsize 0.366--0.462 & \scriptsize 0.298--0.522 & \scriptsize 0.299--0.367 \\
KG+RAG Hybrid & 0.313 & 0.465 & 0.450 & 0.382 \\
\quad\scriptsize range & \scriptsize 0.272--0.354 & \scriptsize 0.409--0.516 & \scriptsize 0.326--0.573 & \scriptsize 0.351--0.412 \\
\methodname & 0.273 & 0.609 & 0.510 & 0.435 \\
\quad\scriptsize range & \scriptsize 0.215--0.334 & \scriptsize 0.549--0.667 & \scriptsize 0.325--0.701 & \scriptsize 0.398--0.470 \\
Merged-label KG & 0.316 & 0.629 & 0.670 & 0.495 \\
\quad\scriptsize range & \scriptsize 0.241--0.394 & \scriptsize 0.576--0.679 & \scriptsize 0.500--0.825 & \scriptsize 0.457--0.533 \\
\bottomrule
\end{tabular}%
}
\caption{
Answered-case MCC on class-balanced subsamples, pooled over five LLMs: mean over
2{,}000 draws, with the 2.5th--97.5th percentile
range below.
}
\label{tab:app_balanced}
\end{table}

\subsection{Coverage-Only Label-Prior Control}
\label{app:coverage_only}

Coverage regime and label prevalence are correlated in \benchmarkname. To determine how
much performance can be obtained from this prior alone, we construct a control that
observes only the coverage regime and receives neither the drug identities nor any KG
evidence.

Using seed 20260818, we randomly split the 931 scored pairs into
465 fitting pairs and 466 held-out pairs. On the fitting half, the rule
assigns each coverage regime its majority detection label. The resulting policy
answers \texttt{NO} on \textsc{Drug-level} pairs and \texttt{YES} on
\textsc{Pair-level}, \textsc{Partial}, and \textsc{Out-of-KG} pairs.

On the held-out pairs, this coverage-only rule reaches F1 0.864 and MCC
0.543. An always-\texttt{YES} rule reaches F1 0.826. Aggregate F1
can therefore benefit substantially from knowing only the regime-specific class prior.

Table~\ref{tab:rev_heldout} reports all methods on the same held-out pair
pool. The coverage-only rule answers every pair, whereas the model-based
methods abstain at different rates; their answered-case F1 and MCC thus
use different subsets. The rule's F1 of 0.864 and MCC of 0.543 demonstrate
that coverage alone is informative, not that it outperforms a given method
on a matched set of answered cases.

\begin{table}[htbp]
\centering
\small
\resizebox{\ifdim\width>\columnwidth\columnwidth\else\width\fi}{!}{%
\begin{tabular}{@{}lcccc@{}}
\toprule
\textbf{Policy or method}
& \textbf{Cov}
& \foneansbf
& \textbf{MCC}
& \foneabsbf
\\
\midrule
Coverage-only rule & 1.000 & 0.864 & 0.543 & 0.864 \\
Always \texttt{YES} & 1.000 & 0.826 & -- & 0.826 \\
\midrule
LLM-only & 0.873 & 0.769 & 0.475 & 0.687 \\
Self-verify & 0.905 & 0.759 & 0.438 & 0.699 \\
TF-IDF RAG & 0.764 & 0.637 & 0.407 & 0.491 \\
RAG+CoT & 0.504 & 0.741 & 0.405 & 0.415 \\
MindMap & 0.909 & 0.636 & 0.403 & 0.581 \\
StructGPT & 0.848 & 0.801 & 0.560 & 0.697 \\
K-Paths & 0.938 & 0.746 & 0.447 & 0.707 \\
KG+RAG Hybrid & 0.761 & 0.746 & 0.521 & 0.578 \\
\methodname & 0.483 & 0.876 & 0.637 & 0.490 \\
Merged-label KG & 0.457 & 0.916 & 0.656 & 0.515 \\
\bottomrule
\end{tabular}%
}
\caption{
Coverage-only, always-\texttt{YES}, and model-based methods evaluated on the
same 466 held-out pair pool, pooled over five LLMs. F1 and MCC use each
method's answered subset, so the rows are not matched-case rankings;
non-abstaining baselines have identical F1 and abstention-as-error F1.
}
\label{tab:rev_heldout}
\end{table}

\subsection{Risk--Coverage over Evidence Tiers}
\label{app:risk_coverage}

\begin{figure}[htbp]
    \centering
    \figinclude[width=\columnwidth]{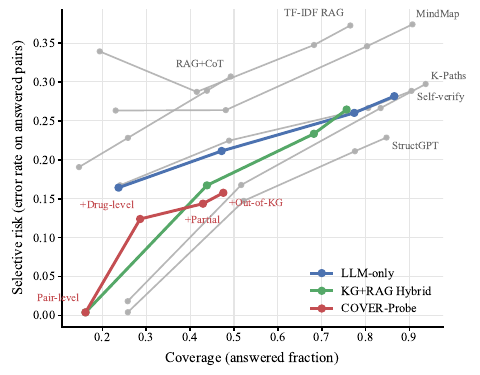}
    \caption{
    Risk--coverage curves over four nested KG evidence tiers. Risk is the
    error rate on answered evaluations. The tiers order evidence availability,
    not calibrated confidence or difficulty; equal-coverage comparisons are
    reported in Appendix~\ref{app:selection}.
    }
    \label{fig:risk_coverage}
\end{figure}

For completeness, we retain the selective risk--coverage analysis over four nested
evidence tiers: \textsc{Pair-level} only; \textsc{Pair-level}+\textsc{Drug-level};
then adding \textsc{Partial}; and finally adding \textsc{Out-of-KG}
(Figure~\ref{fig:risk_coverage}). At each tier,
coverage is the fraction of the 4{,}655 evaluations answered within
the included regimes, and selective risk is the error rate among those answers.

AURC divides area by the first-to-last coverage span. Because methods abstain
differently within tiers, these descriptive curves span different coverage ranges;
Appendix~\ref{app:selection} gives matched-coverage comparisons.

\methodname has an AURC of 0.109. Its
selective risk is 0.004 at the first tier,
where its coverage is 0.161;
0.124 after \textsc{Drug-level} is added
(coverage 0.286);
0.144 after \textsc{Partial}; and
0.158 with all four regimes.
For LLM-only, the four coverage points are
0.237,
0.472,
0.774, and
0.866, with risks of
0.164,
0.211,
0.260, and
0.282.

Risk rises with every added tier for LLM-only, Self-verify, RAG+CoT, MindMap, StructGPT, K-Paths, KG+RAG Hybrid, and \methodname, but not for
TF-IDF RAG. Because the \textsc{Pair-level} tier contains no negative
pair, its risk is driven entirely by missed or rejected positives; the nested tiers are
ordered by \emph{evidence availability}, not by calibrated prediction confidence or
intrinsic difficulty.

\begin{table*}[t]
\centering
\scriptsize
\resizebox{\textwidth}{!}{%
\begin{tabular}{@{}lcccccc@{}}
\toprule
\textbf{Regime (pairs)}
& \makecell{\textbf{Own record}\\\textbf{in top 3}}
& \makecell{\textbf{Record of a query}\\\textbf{drug in top 3}}
& \makecell{\textbf{Top-1}\\\textbf{cosine = 0}}
& \makecell{\textbf{TF-IDF RAG}\\\textbf{recall}}
& \makecell{\textbf{RAG+CoT}\\\textbf{recall}}
& \makecell{\textbf{KG+RAG Hybrid}\\\textbf{recall}}
\\
\midrule
Pair-level (240)
& 3 / 240
& 197 / 240
& 33 / 0
& 0.661 / 1.000
& 0.809 / 0.999
& -
\\

Drug-level (265)
& 0 / 0
& 108 / 264
& 128 / 0
& 0.338 / 0.341
& 0.473 / 0.422
& 0.312 / 0.333
\\

Partial (325)
& 0 / 0
& 120 / 268
& 122 / 0
& 0.395 / 0.629
& 0.543 / 0.768
& 0.550 / 0.687
\\

Out-of-KG (101)
& 0 / 0
& 0 / 0
& 34 / 1
& 0.294 / 0.380
& 0.455 / 0.513
& 0.327 / 0.484
\\

All (931)
& 3 / 240
& 425 / 772
& 317 / 1
& 0.475 / 0.723
& 0.632 / 0.833
& 0.443 / 0.562
\\
\bottomrule
\end{tabular}%
}
\caption{
Retrieval with the original 300-record corpus versus all 724{,}360 retained
DrugBank interaction records (cells: 300-record/full-corpus) on the scored pairs, with
queries and prompts unchanged. The first three result columns count own-record hits,
records naming a queried drug, and zero top-1 cosine similarities. Recall is
over answered evaluations. KG+RAG Hybrid reuses \methodname on
\textsc{Pair-level}, so its final row covers only the other three regimes.
}
\label{tab:rev_retrieval}
\end{table*}

\section{Retrieval and Direct-Evidence Diagnostics}
\label{app:retrieval}

This appendix tests whether the 300-record retrieval corpus explains baseline errors by
rerunning unchanged queries, top-$3$ selection, and prompts over all 724{,}360 retained
interactions. It also reports direct-record masking and adapted DDI systems
(Section~\ref{sec:results:recall_reduction}).

\subsection{Retrieval Quality under the Original and Full Corpora}
\label{app:retrieval_quality}

The original TF-IDF index has 300 records; each two-drug-name query supplies three
passages (Appendix~\ref{app:retrieval_implementation}).

Table~\ref{tab:rev_retrieval} compares this index with all 724{,}360 retained
interactions under unchanged queries and prompts.

In the 300-record corpus, only 3 of the 931 queries
retrieve their own pair record, 425 retrieve a record naming either drug,
69.3\% of passages name neither drug, and
317 queries have zero top-1 cosine similarity.

With the full corpus, all 240 \textsc{Pair-level} pairs retrieve their own
record; no other regime has such a record by definition. Queries retrieving either drug
rise from 425 to 772, unrelated passages fall from
69.3\% to 21.8\%, and zero top-1
similarities fall to one.

The larger corpus substantially improves direct retrieval when relevant records
exist. In particular, TF-IDF RAG and RAG+CoT reach \textsc{Pair-level} recall
of 1.000 and
0.999, respectively. Recall also
increases on \textsc{Partial} and \textsc{Out-of-KG}. In contrast, \textsc{Drug-level}
recall changes only from
0.338 to
0.341 for TF-IDF RAG, from
0.473 to
0.422 for RAG+CoT, and from
0.312 to
0.333 for KG+RAG Hybrid. This is
the regime in which both drug entities are represented but the direct relation is
absent.

\subsection{Full-Corpus Retrieval and Error Trade-offs}
\label{app:full_corpus_retrieval}

Table~\ref{tab:rev_fullrag} contrasts downstream detection with the 300-record and
full-corpus indices (old/new). Better retrieval does not by itself improve
discrimination where no direct record exists.

Over all regimes, TF-IDF RAG recall rises from
0.475 to
0.723 and FPR from
0.059 to
0.159, while MCC rises from
0.412 to
0.513. For RAG+CoT, recall rises from
0.632 to
0.833, FPR from
0.138 to
0.255, and MCC from
0.436 to
0.524. Both MCC increases are significant, and
both come from \textsc{Pair-level}, where the retrieved record turns abstentions and
misses into correct \texttt{YES} answers on an all-positive regime.

Outside \textsc{Pair-level}, recall and FPR generally rise together without significant
MCC changes. KG+RAG Hybrid recall rises from
0.443 to
0.562 and FPR from
0.077 to
0.165, while MCC changes from
0.410 to
0.405 nonsignificantly.

\begin{table*}[htbp]
\centering
\scriptsize
\resizebox{0.85\textwidth}{!}{%
\begin{tabular}{@{}lcccc@{}}
\toprule
\textbf{Scope}
& \textbf{Recall}
& \textbf{FPR}
& \textbf{MCC}
& \textbf{Abst}
\\
\midrule
\multicolumn{5}{@{}l}{\textit{TF-IDF RAG}} \\
\hspace{1em}Pair-level & 0.661 / 1.000 & -- & -- & 0.248 / 0.000 \\
\hspace{1em}Drug-level & 0.338 / (0.341) & 0.062 / (0.077) & 0.358 / (0.335) & 0.223 / (0.235) \\
\hspace{1em}Partial & 0.395 / 0.629 & 0.064 / 0.325 & 0.334 / (0.275) & 0.234 / 0.185 \\
\hspace{1em}Out-of-KG & 0.294 / (0.380) & 0.000 / (0.087) & 0.264 / (0.230) & 0.238 / 0.164 \\
\hspace{1em}Three non-Pair-level regimes & 0.362 / 0.518 & 0.059 / 0.159 & 0.358 / (0.365) & 0.230 / 0.201 \\
\hspace{1em}All regimes & 0.475 / 0.723 & 0.059 / 0.159 & 0.412 / 0.513 & 0.235 / 0.149 \\
\midrule
\multicolumn{5}{@{}l}{\textit{RAG+CoT}} \\
\hspace{1em}Pair-level & 0.809 / 0.999 & -- & -- & 0.432 / 0.001 \\
\hspace{1em}Drug-level & 0.473 / (0.422) & 0.140 / (0.129) & 0.363 / (0.330) & 0.608 / (0.602) \\
\hspace{1em}Partial & 0.543 / 0.768 & 0.160 / 0.433 & 0.344 / (0.315) & 0.484 / 0.383 \\
\hspace{1em}Out-of-KG & 0.455 / (0.513) & 0.000 / 0.191 & 0.349 / (0.238) & 0.499 / (0.432) \\
\hspace{1em}Three non-Pair-level regimes & 0.511 / 0.661 & 0.138 / 0.255 & 0.375 / (0.390) & 0.534 / 0.474 \\
\hspace{1em}All regimes & 0.632 / 0.833 & 0.138 / 0.255 & 0.436 / 0.524 & 0.507 / 0.352 \\
\midrule
\multicolumn{5}{@{}l}{\textit{KG+RAG Hybrid}} \\
\hspace{1em}Drug-level & 0.312 / (0.333) & 0.068 / 0.092 & 0.322 / (0.299) & 0.027 / (0.032) \\
\hspace{1em}Partial & 0.550 / 0.687 & 0.115 / 0.364 & 0.400 / 0.292 & 0.302 / 0.215 \\
\hspace{1em}Out-of-KG & 0.327 / 0.484 & 0.000 / 0.108 & 0.287 / (0.290) & 0.311 / 0.265 \\
\hspace{1em}Three non-Pair-level regimes & 0.443 / 0.562 & 0.077 / 0.165 & 0.410 / (0.405) & 0.198 / 0.152 \\
\bottomrule
\end{tabular}%
}
\caption{
Detection with the original 300-record corpus versus all 724{,}360 retained
DrugBank interaction records (300-record/full-corpus), pooled over five LLMs.
Recall, FPR, and MCC are over answered evaluations. \textsc{Pair-level} has no
negative pair, so its FPR and MCC are undefined. KG+RAG Hybrid excludes
\textsc{Pair-level}. Parentheses mark full-corpus changes whose 95\% paired-bootstrap
interval includes zero.
}
\label{tab:rev_fullrag}
\end{table*}

\subsection{Evidence-Budget Comparison}
\label{app:evidence_budget}

Mean evidence-block lengths over the scored pairs differ: \methodname
960 characters, K-Paths 510, StructGPT
1{,}020, MindMap 1{,}080, text retrievers about
2{,}500, and KG+RAG Hybrid about 2{,}820.
Full-corpus text retrieval averages about 2{,}290 characters.

K-Paths length varies slightly with arbitrary two-hop set order. Budgets are not
equalised, so cross-family comparisons mix evidence content and amount.
Appendix~\ref{app:ablation} instead holds evidence fixed in controlled framing tests.

\begin{table*}[htbp]
\centering
\scriptsize
\resizebox{0.85\textwidth}{!}{%
\begin{tabular}{@{}lrrrrrrrr@{}}
\toprule
\textbf{Method}
& \textbf{Abst}
& \textbf{P}
& \textbf{R}
& \foneansbf
& \textbf{FPR}
& \foneabsbf
& \textbf{MCC}
& $\Delta$\textbf{F1}
\\
\midrule
\methodname (control)
& 0.525 & 0.949 & 0.830 & 0.885 & 0.120 & 0.489 & 0.656 & -- \\
LLM-only (control)
& 0.134 & 0.926 & 0.651 & 0.765 & 0.123 & 0.677 & 0.483 & $-$0.121 \\
DDI-GPT (adapted)
& 0.516 & 0.845 & 0.895 & 0.869 & 0.608 & 0.525 & 0.316 & ($-$0.016) \\
CBR-DDI (adapted)
& 0.131 & 0.785 & 0.771 & 0.778 & 0.514 & 0.702 & 0.254 & $-$0.107 \\
TextDDI (adapted)
& 0.233 & 0.931 & 0.543 & 0.686 & 0.082 & 0.534 & 0.442 & $-$0.199 \\
\bottomrule
\end{tabular}%
}
\caption{
Batch C pooled over five LLMs. $\Delta$F1 is the paired-bootstrap change
in answered-pair F1 from the batch's \methodname control; parentheses mark intervals
that include zero.
}
\label{tab:batchC_pooled}
\end{table*}
\subsection{Direct-Record Masking}
\label{app:record_masking}

To probe the contribution of pair-specific evidence, we mask the record for the
same 240 \textsc{Pair-level} pairs.

Unmasked pairs receive the direct record; masked pairs receive the \textsc{Drug-level}
prompt and two profiles. Pairs and LLMs stay fixed, while pair-specific evidence and its
framing change.

Masking lowers coverage from 0.643 to
0.502 and answered recall from
0.996 to
0.716
($-$0.280 [$-$0.330, $-$0.233]); recall over all
positive evaluations falls from 0.640 to
0.359
($-$0.281 [$-$0.317, $-$0.245]), and abstention
rises by $+$0.141 [$+$0.112, $+$0.171].
Because every scored \textsc{Pair-level} pair is positive, FPR and MCC are undefined
here: the record raises detection of documented interactions, and the benchmark cannot
measure what it does to non-interacting pairs with a DrugBank record, which the label
audit removes (Appendix~\ref{app:discordant}).


\subsection{Adapted DDI-Specific Systems}
\label{app:ddi_specific}

Batch C adapts DDI-GPT~\cite{xu2024ddigpt}, CBR-DDI~\cite{liu2025cbrddi}, and
TextDDI~\cite{zhu2023textddi} to the same protocol, with fresh \methodname and LLM-only
controls, to test whether the error patterns extend beyond generic baselines.

Table~\ref{tab:batchC_pooled} shows answered-pair F1 of
0.885 for \methodname and
0.869/0.778/0.686
for adapted DDI-GPT/CBR-DDI/TextDDI. DDI-GPT and CBR-DDI have high recall
(0.895/0.771)
and FPR
(0.608/0.514);
TextDDI has lower recall/FPR
(0.543/0.082).

TextDDI's \textsc{Drug-level} recall is
0.251 versus
0.489 for same-batch
LLM-only. DDI-GPT and CBR-DDI instead have \textsc{Drug-level} FPRs of
0.880/0.747.
DDI-GPT answers every direct-edge pair
(F1 1.000) but abstains on
69.5\% of the 3{,}455 no-direct-edge evaluations
(F1 0.619).

These prompt-level adaptations are diagnostics, not a system-family ranking: absent pair
evidence lowers one system's recall, while the others gain recall with more false
positives.

\paragraph{Per-model results.}
Table~\ref{tab:app_batchC} reports per-model Batch-C results.

\begin{table*}[htbp]
\centering
\scriptsize
\resizebox{\textwidth}{!}{%
\begin{tabular}{@{}lrrrrrrrr@{}}
\toprule
\textbf{Method}
& \textbf{Abst}
& \textbf{P}
& \textbf{R}
& \foneansbf
& \textbf{FPR}
& \foneabsbf
& \textbf{MCC}
& $\Delta$\textbf{F1}
\\
\midrule
\multicolumn{9}{@{}l}{\textit{GPT-4o}} \\
\hspace{1em}\methodname (control)
& 0.851 & 1.000 & 0.969 & 0.984 & 0.000 & 0.236 & 0.852 & -- \\
\hspace{1em}LLM-only (control)
& 0.557 & 0.981 & 0.662 & 0.791 & 0.042 & 0.400 & 0.523 & $-$0.193 \\
\hspace{1em}DDI-GPT (adapted)
& 0.624 & 0.870 & 0.976 & 0.920 & 0.689 & 0.472 & 0.416 & $-$0.064 \\
\hspace{1em}CBR-DDI (adapted)
& 0.371 & 0.762 & 0.847 & 0.802 & 0.651 & 0.576 & 0.218 & $-$0.182 \\
\hspace{1em}TextDDI (adapted)
& 0.430 & 0.945 & 0.616 & 0.746 & 0.077 & 0.447 & 0.505 & $-$0.238 \\
\midrule
\multicolumn{9}{@{}l}{\textit{GPT-5.4}} \\
\hspace{1em}\methodname (control)
& 0.385 & 0.965 & 0.865 & 0.912 & 0.109 & 0.640 & 0.686 & -- \\
\hspace{1em}LLM-only (control)
& 0.038 & 0.930 & 0.758 & 0.835 & 0.134 & 0.810 & 0.578 & $-$0.077 \\
\hspace{1em}DDI-GPT (adapted)
& 0.493 & 0.921 & 1.000 & 0.959 & 0.565 & 0.624 & 0.633 & $+$0.047 \\
\hspace{1em}CBR-DDI (adapted)
& 0.166 & 0.891 & 0.757 & 0.819 & 0.277 & 0.715 & 0.433 & $-$0.094 \\
\hspace{1em}TextDDI (adapted)
& 0.223 & 0.947 & 0.727 & 0.822 & 0.087 & 0.664 & 0.596 & $-$0.090 \\
\midrule
\multicolumn{9}{@{}l}{\textit{Gemini 2.5 Flash}} \\
\hspace{1em}\methodname (control)
& 0.060 & 0.905 & 0.837 & 0.869 & 0.219 & 0.831 & 0.589 & -- \\
\hspace{1em}LLM-only (control)
& 0.009 & 0.896 & 0.793 & 0.841 & 0.209 & 0.836 & 0.552 & $-$0.028 \\
\hspace{1em}DDI-GPT (adapted)
& 0.571 & 0.861 & 0.967 & 0.911 & 0.869 & 0.523 & 0.167 & $+$0.042 \\
\hspace{1em}CBR-DDI (adapted)
& 0.044 & 0.777 & 0.910 & 0.838 & 0.610 & 0.813 & 0.358 & $-$0.031 \\
\hspace{1em}TextDDI (adapted)
& 0.129 & 0.898 & 0.685 & 0.777 & 0.179 & 0.694 & 0.466 & $-$0.092 \\
\midrule
\multicolumn{9}{@{}l}{\textit{Grok 4.3}} \\
\hspace{1em}\methodname (control)
& 0.850 & 1.000 & 0.630 & 0.773 & 0.000 & 0.123 & 0.607 & -- \\
\hspace{1em}LLM-only (control)
& 0.064 & 0.969 & 0.672 & 0.794 & 0.049 & 0.750 & 0.573 & ($+$0.020) \\
\hspace{1em}DDI-GPT (adapted)
& 0.655 & 0.977 & 0.903 & 0.939 & 0.143 & 0.439 & 0.646 & $+$0.165 \\
\hspace{1em}CBR-DDI (adapted)
& 0.047 & 0.774 & 0.775 & 0.775 & 0.522 & 0.748 & 0.253 & ($+$0.001) \\
\hspace{1em}TextDDI (adapted)
& 0.327 & 0.955 & 0.382 & 0.546 & 0.029 & 0.350 & 0.398 & $-$0.227 \\
\midrule
\multicolumn{9}{@{}l}{\textit{Llama 3.3 70B}} \\
\hspace{1em}\methodname (control)
& 0.482 & 0.988 & 0.772 & 0.867 & 0.019 & 0.487 & 0.707 & -- \\
\hspace{1em}LLM-only (control)
& 0.002 & 0.875 & 0.381 & 0.531 & 0.122 & 0.530 & 0.260 & $-$0.336 \\
\hspace{1em}DDI-GPT (adapted)
& 0.236 & 0.672 & 0.692 & 0.682 & 0.613 & 0.551 & 0.081 & $-$0.185 \\
\hspace{1em}CBR-DDI (adapted)
& 0.029 & 0.730 & 0.591 & 0.653 & 0.496 & 0.638 & 0.088 & $-$0.213 \\
\hspace{1em}TextDDI (adapted)
& 0.058 & 0.940 & 0.315 & 0.472 & 0.043 & 0.442 & 0.303 & $-$0.394 \\
\bottomrule
\end{tabular}%
}
\caption{
Batch C by model. $\Delta$F1 is the paired-bootstrap change in answered-pair
F1 from the \methodname control of the same batch. Parentheses denote changes
whose 95\% paired-bootstrap interval includes zero.
}
\label{tab:app_batchC}
\end{table*}

\section{Selective Answering and Abstention Diagnostics}
\label{app:selection}

This appendix separates prediction accuracy from case selection using shared answered
cases, refusal at matched coverage, the Merged-label variant, counterfactual abstention
quality, and a \texttt{UNKNOWN} audit (Section~\ref{sec:results:routing}).

\subsection{Shared Answered Cases}
\label{app:shared_answered}

Shared-answer comparisons restrict each method and \methodname to evaluations both
answer, fixing the case set. Table~\ref{tab:rev_matched} reports them over all regimes
and over the three regimes without a direct record.

Over all regimes, among the 2{,}178 evaluations answered by
both \methodname and LLM-only, their error rates are
0.159 and
0.208 (paired difference $-$0.050 [$-$0.067, $-$0.033]); \methodname is more accurate on the shared cases of every
method except KG+RAG Hybrid and Merged-label KG. These differences come from
\textsc{Pair-level}. Without a direct record, \methodname's shared-case error does
not differ significantly from that of LLM-only, Self-verify, KG+RAG Hybrid, and Merged-label KG, and is significantly lower than that of
TF-IDF RAG, RAG+CoT, MindMap, StructGPT, and K-Paths.

Randomly reducing each method to \methodname's coverage leaves its risk at its own
answered risk in expectation; every such band lies above \methodname's risk of
0.158 over all regimes, and the same holds without a
direct record (Section~\ref{sec:results:routing}). Fewer answers alone therefore do not
reproduce its operating point.

\begin{table*}[htbp]
\centering
\scriptsize
\resizebox{\textwidth}{!}{%
\begin{tabular}{@{}l cccc cccc@{}}
\toprule
& \multicolumn{4}{c}{\textbf{All regimes}} & \multicolumn{4}{c}{\textbf{No direct record}} \\
\cmidrule(lr){2-5}\cmidrule(lr){6-9}
\textbf{Method}
& \textbf{Cov}
& \makecell{\textbf{Both}\\\textbf{answered}}
& \makecell{\textbf{Error}\\\textbf{difference}}
& \makecell{\textbf{Random-abstention}\\\textbf{risk [95\%]}}
& \textbf{Cov}
& \makecell{\textbf{Both}\\\textbf{answered}}
& \makecell{\textbf{Error}\\\textbf{difference}}
& \makecell{\textbf{Random-abstention}\\\textbf{risk [95\%]}}
\\
\midrule
LLM-only
& 0.866 & 2{,}178 & $-$0.050 & 0.282 [0.269, 0.294]
& 0.847 & 1{,}451 & ($-$0.005) & 0.326 [0.310, 0.343] \\
Self-verify
& 0.905 & 2{,}170 & $-$0.051 & 0.289 [0.275, 0.301]
& 0.895 & 1{,}434 & ($-$0.013) & 0.332 [0.314, 0.349] \\
TF-IDF RAG
& 0.765 & 1{,}956 & $-$0.120 & 0.373 [0.360, 0.385]
& 0.770 & 1{,}306 & $-$0.035 & 0.384 [0.367, 0.401] \\
RAG+CoT
& 0.493 & 1{,}054 & $-$0.055 & 0.307 [0.304, 0.311]
& 0.466 & 605 & $-$0.046 & 0.356 [0.349, 0.364] \\
MindMap
& 0.907 & 2{,}144 & $-$0.097 & 0.374 [0.360, 0.388]
& 0.912 & 1{,}428 & $-$0.042 & 0.412 [0.393, 0.429] \\
StructGPT
& 0.848 & 2{,}157 & $-$0.013 & 0.229 [0.217, 0.241]
& 0.795 & 1{,}406 & $-$0.021 & 0.327 [0.310, 0.344] \\
K-Paths
& 0.937 & 2{,}197 & $-$0.030 & 0.297 [0.284, 0.310]
& 0.915 & 1{,}446 & $-$0.046 & 0.403 [0.386, 0.421] \\
KG+RAG Hybrid
& 0.757 & 2{,}092 & ($-$0.011) & 0.264 [0.252, 0.276]
& 0.802 & 1{,}341 & ($-$0.017) & 0.335 [0.318, 0.351] \\
Merged-label KG
& 0.461 & 1{,}708 & ($+$0.002) & --
& 0.351 & 1{,}026 & ($+$0.000) & -- \\
\bottomrule
\end{tabular}%
}
\caption{
Shared-case and matched-coverage comparisons with \methodname, pooled over five LLMs.
The error difference is \methodname minus the method on evaluations both answer;
parentheses mark differences whose 95\% paired-bootstrap
interval includes zero. The random-abstention column reduces the method to
\methodname's coverage at random (2{,}000 draws); a dash marks methods that already
answer less. \methodname's own coverage and risk are
0.476/0.158
over all regimes and
0.423/0.237
without a direct record.
}
\label{tab:rev_matched}
\end{table*}

\paragraph{Fixed-prediction selection.}
We apply \methodname's answer mask to LLM-only's existing predictions, without
changing the latter's answers. Among pairs without a direct record, the
probe's own-risk difference from LLM-only decomposes into a selection term
($-$0.0847), a shared-case prediction term ($-$0.0048), and a residual from
12 probe-only answers ($+$0.0001). For the matched random control, we compute
the expected risk of retaining the same number of LLM-only answers within each
model and coverage regime;
Table~\ref{tab:fixed_prediction_selection} compares their expected risk with
the observed shared-case risk. Intervals resample drug pairs, retaining all
five model evaluations together. These are descriptive risk contrasts, not
causal effects of the answer mask.

\begin{table*}[htbp]
\centering
\scriptsize
\resizebox{\textwidth}{!}{%
\begin{tabular}{@{}lcccc@{}}
\toprule
\textbf{Regime} & \makecell{\textbf{Both}\\\textbf{answer}} &
\makecell{\textbf{Fixed-LLM}\\\textbf{selection}} &
\makecell{\textbf{Model- and regime-}\\\textbf{matched selection}} &
\makecell{\textbf{Shared-case}\\\textbf{prediction}} \\
\midrule
No direct record & 1{,}451 & $-$0.085 [$-$0.101, $-$0.067] & $-$0.041 [$-$0.053, $-$0.029] & ($-$0.005 [$-$0.024, $+$0.014]) \\
\textsc{Drug-level} & 574 & ($+$0.015 [$-$0.006, $+$0.037]) & ($-$0.013 [$-$0.030, $+$0.005]) & ($+$0.005 [$-$0.034, $+$0.044]) \\
\textsc{Partial} & 664 & $-$0.144 [$-$0.169, $-$0.119] & $-$0.055 [$-$0.072, $-$0.038] & ($-$0.011 [$-$0.030, $+$0.009]) \\
\textsc{Out-of-KG} & 213 & $-$0.158 [$-$0.209, $-$0.109] & $-$0.074 [$-$0.116, $-$0.030] & ($-$0.014 [$-$0.062, $+$0.032]) \\
\bottomrule
\end{tabular}%
}
\caption{
Risk differences (95\% paired-bootstrap intervals) without a direct record.
Fixed-LLM selection compares LLM-only's error on shared answers with its error
on all its answers; matched selection compares it with random LLM-only answers
matched by model and regime. Shared-case prediction compares \methodname with
LLM-only on the same evaluations. Parentheses mark intervals including zero.
}
\label{tab:fixed_prediction_selection}
\end{table*}

\subsection{Matched-Coverage Refusal Policies}
\label{app:matched_refusal}

Matched-coverage refusal policies test how cases are selected without changing the
underlying prediction prompt (Table~\ref{tab:rev_refusal}).

\methodname covers 0.476
at risk 0.158; random LLM-only
refusal to that coverage gives risk
0.282
[0.269, 0.294].
A policy based only on the coverage regime comes closer but does not match it.
Allowing LLM-only to answer only \textsc{Pair-level} evaluations gives coverage
0.237 and risk
0.164, not significantly different from \methodname's
($-$0.007 [$-$0.045, $+$0.032]) at about
half its coverage. Allowing it to answer both \textsc{Pair-level} and
\textsc{Drug-level} evaluations gives coverage
0.472 and risk
0.211, significantly worse than
\methodname
($-$0.054 [$-$0.080, $-$0.026]);
Self-verify under the same policy reaches coverage
0.489 and risk
0.225
($-$0.067 [$-$0.094, $-$0.040]).

\begin{table*}[htbp]
\centering
\scriptsize
\resizebox{\textwidth}{!}{%
\begin{tabular}{@{}lcc@{}}
\toprule
\textbf{Refusal policy}
& \textbf{Cov}
& \textbf{Risk [95\%]}
\\
\midrule
\multicolumn{3}{@{}l}{\textit{Main run}} \\
\hspace{1em}\methodname, coverage-aware routing & 0.476 & 0.158 \\
\hspace{1em}LLM-only, abstaining at random to that coverage & 0.476 & 0.282 [0.269, 0.294] \\
\hspace{1em}LLM-only, answering Pair-level pairs only & 0.237 & 0.164 \\
\hspace{1em}LLM-only, answering Pair-level and Drug-level pairs only & 0.472 & 0.211 \\
\hspace{1em}Self-verify, answering Pair-level and Drug-level pairs only & 0.489 & 0.225 \\
\hspace{1em}Difference, \methodname minus LLM-only answering Pair-level pairs only & & ($-$0.007 [$-$0.045, $+$0.032]) \\
\hspace{1em}Difference, \methodname minus LLM-only answering Pair-level and Drug-level pairs & & $-$0.054 [$-$0.080, $-$0.026] \\
\hspace{1em}Difference, \methodname minus Self-verify answering Pair-level and Drug-level pairs & & $-$0.067 [$-$0.094, $-$0.040] \\
\midrule
\multicolumn{3}{@{}l}{\textit{Evidence-only experiment}} \\
\hspace{1em}\methodname, coverage-aware routing & 0.474 & 0.151 [0.132, 0.172] \\
\hspace{1em}Evidence-only, every answer & 0.856 & 0.238 \\
\hspace{1em}Evidence-only, highest stated \texttt{CONFIDENCE} first & 0.474 & 0.240 [0.215, 0.266] \\
\hspace{1em}Difference, \methodname minus threshold & & $-$0.089 [$-$0.106, $-$0.071] \\
\bottomrule
\end{tabular}%
}
\caption{
Refusal policies matched to \methodname's coverage, pooled over five LLMs.
Differences are \methodname minus the policy; parentheses mark paired-bootstrap
differences whose 95\% interval includes zero.
}
\label{tab:rev_refusal}
\end{table*}

The Evidence-only experiment holds case-specific evidence fixed. Evidence-only removes
coverage disclosure and scenario framing (Appendix~\ref{app:evidence_only_prompt});
retaining all its answers gives coverage
0.856 and risk
0.238.

Thresholding Evidence-only by stated \texttt{CONFIDENCE} to \methodname's
0.474 coverage gives risk
0.240
[0.215,
0.266] versus
0.151
[0.132,
0.172] for the same-batch control, a significant
$-$0.089
[$-$0.106,
$-$0.071] difference.
The threshold lies within Evidence-only's \texttt{HIGH} answers, which cover
0.494. Equal answer rates and
evidence therefore still select different cases under explicit coverage framing.

In batch A, freely stated \texttt{HIGH} \methodname answers cover
0.101 at risk
0.132; all answers cover
0.489 at risk
0.151. Their confidence-ranked AURC is
0.127 versus
0.109 for evidence tiers
(Appendix~\ref{app:risk_coverage}); these supplementary curves do not ground the
matched-coverage conclusion.

\subsection{Merged-Label KG}
\label{app:merged}

Merged-label KG receives the same routed evidence as \methodname but changes the
output to one five-way label together with the task wording, evidence block, and
record framing (Appendix~\ref{app:multifactor_interventions}).
Table~\ref{tab:app_merged} decomposes its advantage by regime. On
\textsc{Pair-level}, where every scored pair is positive, it abstains less
($-$0.152 [$-$0.173, $-$0.130])
and never answers \texttt{NO}. Without a direct record it answers fewer evaluations,
with higher recall
($+$0.065 [$+$0.040, $+$0.089]),
precision
($+$0.021 [$+$0.002, $+$0.041]),
and MCC
($+$0.046 [$+$0.009, $+$0.081]); the MCC
gain is largest on \textsc{Out-of-KG}
($+$0.107 [$+$0.007, $+$0.200]).
Its higher answered-case scores therefore reflect a different operating point on the
same evidence; with abstentions scored as errors its F1 is
0.521, against
0.488 for \methodname.

\begin{table}[htbp]
\centering
\small
\resizebox{\ifdim\width>\columnwidth\columnwidth\else\width\fi}{!}{%
\begin{tabular}{@{}llccccc@{}}
\toprule
\textbf{Regimes} & \textbf{Method} & \textbf{Cov} & \textbf{P} & \textbf{R} & \textbf{FPR} & \textbf{MCC} \\
\midrule
\multirow{2}{*}{All regimes} & Merged-label KG & 0.461 & 0.963 & 0.886 & 0.126 & 0.696 \\
 & \methodname & 0.476 & 0.947 & 0.829 & 0.122 & 0.656 \\
\midrule
\multirow{2}{*}{\textsc{Pair-level}} & Merged-label KG & 0.778 & 1.000 & 1.000 & -- & -- \\
 & \methodname & 0.626 & 1.000 & 0.996 & -- & -- \\
\midrule
\multirow{2}{*}{\textsc{Drug-level}} & Merged-label KG & 0.309 & 0.696 & 0.302 & 0.060 & 0.327 \\
 & \methodname & 0.438 & 0.654 & 0.274 & 0.069 & 0.281 \\
\midrule
\multirow{2}{*}{\textsc{Partial}} & Merged-label KG & 0.353 & 0.912 & 0.898 & 0.286 & 0.601 \\
 & \methodname & 0.410 & 0.911 & 0.832 & 0.225 & 0.572 \\
\midrule
\multirow{2}{*}{\textsc{Out-of-KG}} & Merged-label KG & 0.451 & 0.985 & 0.698 & 0.051 & 0.495 \\
 & \methodname & 0.428 & 0.947 & 0.693 & 0.189 & 0.388 \\
\midrule
\multirow{2}{*}{No direct record} & Merged-label KG & 0.351 & 0.909 & 0.747 & 0.126 & 0.601 \\
 & \methodname & 0.423 & 0.887 & 0.681 & 0.122 & 0.555 \\
\bottomrule
\end{tabular}%
}
\caption{
Merged-label KG and \methodname by regime, pooled over five LLMs. \textsc{Pair-level}
has no negative pair, so its FPR and MCC are undefined.
}
\label{tab:app_merged}
\end{table}

\subsection{Abstention Quality}
\label{app:abstention_quality}

We assess whether individual abstentions avoid errors using a same-batch counterfactual
prompt~\cite{joren2024sufficient}.

For each \methodname evaluation, the same model's Evidence-only answer assigns one of
five categories:

\begin{itemize}
    \item \textbf{A}: \methodname answers and is correct;
    \item \textbf{C}: \methodname answers and is wrong;
    \item \textbf{B}: \methodname abstains and Evidence-only answers correctly;
    \item \textbf{D}: \methodname abstains and Evidence-only answers wrongly;
    \item \textbf{U}: both prompts abstain.
\end{itemize}

Following the original analysis, abstention precision is
\[
\frac{D}{B+D},
\]
the fraction of resolved abstentions that avoid a counterfactual error, while
abstention recall is
\[
\frac{D}{C+D},
\]
the fraction of errors observed across \methodname answers and beneficial
abstentions that are caught by abstention.

Of 2{,}450 \methodname abstentions among 4{,}655 evaluations, Evidence-only would
answer 614 wrongly and 1{,}189 correctly; both abstain on 647.
Abstention precision is 0.341 and recall 0.648
(Table~\ref{tab:app_abstention_quality}).

\begin{table*}[htbp]
\centering
\footnotesize
\resizebox{0.85\textwidth}{!}{%
\begin{tabular}{@{}lrrrrrrl@{}}
\toprule
\textbf{Group}
& $N$
& \textbf{A}
& \textbf{B}
& \textbf{C}
& \textbf{D}
& \textbf{U}
& \textbf{Abst.\ P / R}
\\
\midrule
All
& 4{,}655
& 1{,}871
& 1{,}189
& 334
& 614
& 647
& 0.341 / 0.648
\\

\midrule

GPT-4o
& 931
& 134
& 221
& 3
& 49
& 524
& 0.181 / 0.942
\\

GPT-5.4
& 931
& 494
& 209
& 78
& 110
& 40
& 0.345 / 0.585
\\

Gemini 2.5 Flash
& 931
& 723
& 32
& 147
& 24
& 5
& 0.429 / 0.140
\\

Grok 4.3
& 931
& 112
& 557
& 28
& 164
& 70
& 0.227 / 0.854
\\

Llama 3.3 70B
& 931
& 408
& 170
& 78
& 267
& 8
& 0.611 / 0.774
\\

\midrule

Out-of-KG
& 505
& 159
& 87
& 58
& 132
& 69
& 0.603 / 0.695
\\

Partial
& 1{,}625
& 544
& 322
& 119
& 324
& 316
& 0.502 / 0.731
\\

Drug-level
& 1{,}325
& 407
& 362
& 152
& 142
& 262
& 0.282 / 0.483
\\

Pair-level
& 1{,}200
& 761
& 418
& 5
& 16
& 0
& 0.037 / 0.762
\\
\bottomrule
\end{tabular}%
}
\caption{
Batch-B abstention quality using Evidence-only as the counterfactual.
A/C denote correct/incorrect \methodname answers; B/D denote abstentions
whose counterfactual answer would be correct/incorrect; U denotes cases where
both prompts abstain. Abstention precision is $D/(B+D)$ and abstention recall
is $D/(C+D)$.
}
\label{tab:app_abstention_quality}
\end{table*}

Abstention precision is highest for Llama 3.3 70B (0.611); recall
is highest for GPT-4o (0.942) and Grok 4.3 (0.854), which abstain most. Gemini 2.5 Flash abstains on
6.6\% and has recall 0.140.

Precision ranges from 0.603 on \textsc{Out-of-KG} to 0.282 on
\textsc{Drug-level} and 0.037 on \textsc{Pair-level}. On \textsc{Drug-level},
362 resolved abstentions suppress a counterfactual correct answer versus
142 that avoid an error; on \textsc{Pair-level}, where every scored pair is
positive, 418 suppress a correct answer and 16 avoid an error.

With batch A's broad no-disclosure arm as counterfactual,
1{,}565 evaluations remain unresolved and precision/recall become
0.182/0.325. Abstention quality depends on the counterfactual policy, not
solely on the case.

\subsection{Composition of \texttt{UNKNOWN} Responses}
\label{app:unknown_composition}

Because the analysis above treats \texttt{UNKNOWN} as abstention, we audit
whether scored abstentions reflect explicit model refusals or failures of the
structured-output parser.

We audit main-run responses on the scored pairs initially read as \texttt{UNKNOWN}.
Bracket recovery restores 435 answers, including
418 from TF-IDF RAG and RAG+CoT (Appendix~\ref{app:parsing}); they
are not counted as abstentions.

Among the remaining scored abstentions, all but 11 are explicit
\texttt{UNKNOWN} answers. For \methodname specifically, the parser initially
marks 2{,}442 responses as unknown; one is recovered
by the bracket rule, leaving 2{,}441 scored abstentions. Of these,
2{,}435 are explicit \texttt{UNKNOWN} outputs and
6 contain an unread detection label, for an explicit share of
0.998.

None of the remaining abstentions in the main run is caused by an empty
response or by a response stopped at the output-token limit. The abstention
rates reported in the main results therefore overwhelmingly represent explicit
\texttt{UNKNOWN} decisions rather than parser or truncation failures.

The same pattern holds in the additional experimental batches. Across those
runs, 59{,}889 of 60{,}019 scored abstentions on the scored pairs
are explicit \texttt{UNKNOWN} outputs. Of the remaining
130, 117 contain the misspelt detection label produced by
Gemini 2.5 Flash, while 13---all from MiniMax-M3 in the
frontier-model panel---break the schema through a JSON-quoted or bold-formatted label or
a value outside \texttt{YES}, \texttt{NO}, and \texttt{UNKNOWN}. None is an empty
response.

\section{Known-Entity/Missing-Relation Diagnostics}
\label{app:druglevel}

In \textsc{Drug-level}, both drugs occur in the retained interaction graph but have no
direct pair relation. Two features of this regime shape every result below: only
32.1\% of its
265 scored pairs are positive, and the probe's
\textsc{Drug-level} prompt states that no pair record exists and dictates the
\texttt{MEDIUM} coverage tier. Under them, \methodname
sensitivity/specificity/abstention/MCC are
0.274/0.931/0.562/0.281
(Appendix~\ref{app:coverage_results}), despite receiving two drug profiles.

We test absence wording, additional relational evidence, access to parametric knowledge,
and a larger retrieval corpus. Each experiment retains its own control, and every
comparison below is on the scored \textsc{Drug-level} pairs.

\subsection{Prompt Variants}
\label{app:druglevel_prompt_variants}

Two rewrites test whether missing-record wording encourages a negative answer on the
265 \textsc{Drug-level} pairs and five models
(1{,}325 evaluations per method).

The first replaces the profile/clinical-knowledge sentence with rules stating that
missing pair evidence is not negative evidence and directing checks of enzymes,
transporters, elimination, binding, and pharmacodynamic overlap.

The second also structures the profiles and partners. Both remove the prompt-provided
fallback ``No documented interaction mechanism.''

The corresponding control has abstention
0.564, recall
0.291, F1
0.409, FPR
0.061, abstention-as-error F1
0.105, and MCC
0.315 (Table~\ref{tab:app_dlvariants}).

The first rewrite raises recall from
0.291 to
0.667 and F1 from
0.409 to
0.613, but abstention rises from
0.564 to
0.904, FPR from
0.061 to
0.342, and abstention-as-error F1 falls
from 0.105 to
0.052; MCC changes by
$+$0.003 [$-$0.157, $+$0.156]. The structured rewrite
gives recall 0.649, F1
0.632, abstention
0.893, FPR
0.271, abstention-as-error F1
0.057, and MCC
0.376
(change $+$0.060 [$-$0.089, $+$0.203]).

Except for Gemini 2.5 Flash, each model answers fewer than 10\% of pairs under either
rewrite, so per-model rates are unstable.

\subsection{Additional KG Evidence}
\label{app:druglevel_evidence}

One variant adds shared interaction partners; another retrieves documented interactions
of analogous pairs. Both also remove the clinical-knowledge sentence, fallback hint, and
\texttt{KG\_NOTE}, so they test evidence packages rather than isolated factors.

\begin{table*}[htbp]
\centering
\scriptsize
\resizebox{0.85\textwidth}{!}{%
\begin{tabular}{@{}lcccccccc@{}}
\toprule
\textbf{Method}
& \textbf{Abst}
& \textbf{P}
& \textbf{R}
& \textbf{F1}
& \textbf{FPR}
& \makecell{\textbf{Abst-as-}\\\textbf{error F1}}
& \textbf{MCC}
& $\Delta$\textbf{MCC}
\\
\midrule
\multicolumn{9}{@{}l}{\textit{Drug-level prompt variants}} \\
Drug-level prompt (used)
& 0.564 & 0.688 & 0.291 & 0.409 & 0.061 & 0.105 & 0.315 & -- \\
\hspace{1em}$+$ uncertainty instruction
& 0.904 & 0.567 & 0.667 & 0.613 & 0.342 & 0.052 & 0.319 & ($+$0.003) \\
\hspace{1em}$+$ uncertainty, structured
& 0.893 & 0.617 & 0.649 & 0.632 & 0.271 & 0.057 & 0.376 & ($+$0.060) \\
\midrule
\multicolumn{9}{@{}l}{\textit{Drug-level evidence variants}} \\
Drug-level prompt (used)
& 0.566 & 0.615 & 0.265 & 0.371 & 0.076 & 0.095 & 0.256 & -- \\
\hspace{1em}$+$ shared interaction partners
& 0.856 & 0.563 & 0.672 & 0.612 & 0.282 & 0.070 & 0.377 & ($+$0.120) \\
\hspace{1em}$+$ analogous documented pairs
& 0.697 & 0.442 & 0.900 & 0.593 & 0.752 & 0.204 & 0.185 & ($-$0.071) \\
\bottomrule
\end{tabular}%
}
\caption{
Drug-level prompt and evidence variants on the 265
scored \textsc{Drug-level} pairs, pooled over five LLMs. The prompt and evidence
variants were run in separate experiments and therefore retain their corresponding
Drug-level control rows. $\Delta$MCC is the paired-bootstrap change from the
corresponding control; parentheses mark intervals that include zero.
}
\label{tab:app_dlvariants}
\end{table*}

Shared partners raise recall from
0.265 to
0.672 and F1 from
0.371 to
0.612, but abstention from
0.566 to
0.856 and FPR from
0.076 to
0.282. MCC rises from
0.256 to
0.377 nonsignificantly.

Analogous pairs raise recall from
0.265 to
0.900, with FPR
0.752, abstention
0.697, F1
0.593, and MCC
0.185.

These variants recover positives with more abstention or false positives, without a
significant discrimination gain.

\subsection{Relaxing the Knowledge-Base-Only Instruction}
\label{app:druglevel_parametric}

The \textsc{Pair-level} and \textsc{Drug-level} \methodname system prompt
contains the instruction:

\begin{quote}
\small
Use ONLY the knowledge base data provided. Do not add information not present
there.
\end{quote}

Because the user prompt also invokes clinical knowledge, E3 removes only the quoted
system-level restriction on parametric knowledge.

E3 lowers \textsc{Drug-level} abstention from
57.1\% to
29.2\%
($-$0.278), but changes in recall, FPR, and MCC
are nonsignificant; $\Delta$MCC is
$+$0.008.

It changes answer rate, not measured discrimination. Appendix~\ref{app:ablation} reports
full E3 results, including \textsc{Pair-level}.

\subsection{Full-Corpus Retrieval on Missing Relations}
\label{app:druglevel_fullretrieval}

The full-corpus test in Appendix~\ref{app:retrieval} asks whether the 300-record index
explains this regime's result.

Indexing all 724{,}360 records changes \textsc{Drug-level} recall only from
0.338 to
0.341 for TF-IDF RAG,
0.473 to
0.422 for RAG+CoT, and
0.312 to
0.333 for KG+RAG Hybrid;
MCC changes are nonsignificant.

By contrast, the full index retrieves every direct \textsc{Pair-level} record and raises
TF-IDF recall from
0.661 to
1.000. A direct
\textsc{Drug-level} relation is absent from the retained KG and cannot be retrieved by
enlarging this index.

This conclusion is limited to the retrieval variants tested here.

\subsection{Qualitative Failure Analysis}
\label{app:druglevel_qual}

We select the five positive \textsc{Drug-level} pairs with most \methodname \texttt{NO}
answers across the five models, breaking ties by \texttt{UNKNOWN} count and then case
identifier before reading explanations.

All five are Major in DDInter. For each, \methodname answers \texttt{NO} three times and
\texttt{UNKNOWN} twice; across 25 evaluations, LLM-only gives 5 \texttt{YES}, 15
\texttt{NO}, and 5 \texttt{UNKNOWN}.

\begin{table*}[htbp]
\centering
\scriptsize
\resizebox{0.85\textwidth}{!}{%
\begin{tabular}{@{}lcrrrcrrr@{}}
\toprule
\multirow{2}{*}{\textbf{Drug pair}}
& \multirow{2}{*}{\textbf{DDInter}}
& \multicolumn{3}{c}{\textbf{\methodname}}
& \multicolumn{3}{c}{\textbf{LLM-only}}
\\
\cmidrule(lr){3-5}
\cmidrule(lr){6-8}
&
& \textbf{YES} & \textbf{NO} & \textbf{UNK}
& \textbf{YES} & \textbf{NO} & \textbf{UNK}
\\
\midrule

Digoxin Immune Fab (Ovine) + Amiodarone
& Major
& 0 & 3 & 2
& 0 & 5 & 0
\\

Physostigmine + Bupropion
& Major
& 0 & 3 & 2
& 4 & 1 & 0
\\

Deferasirox + Lutetium Lu 177 dotatate
& Major
& 0 & 3 & 2
& 0 & 3 & 2
\\

Ioxilan + Moxetumomab Pasudotox
& Major
& 0 & 3 & 2
& 1 & 2 & 2
\\

Pomalidomide + Conestat alfa
& Major
& 0 & 3 & 2
& 0 & 4 & 1
\\

\midrule
\textbf{Total}
&
&
0 & 15 & 10
&
5 & 15 & 5
\\

\bottomrule
\end{tabular}%
}
\caption{
Five positive \textsc{Drug-level} pairs on which \methodname most often
answers \texttt{NO}, with answer counts across the five main LLMs.
All five are Major interactions in DDInter.
}
\label{tab:app_druglevel_cases}
\end{table*}

Gemini 2.5 Flash and Llama 3.3 70B answer \texttt{NO} on all five pairs.
Grok 4.3 answers \texttt{NO} on four, GPT-5.4 on one, and GPT-4o abstains on
all five. The individual cases are described below.

\paragraph{Fallback framing.}
The \textsc{Drug-level} prompt in Appendix~\ref{app:drug_prompt} states that
DrugBank contains both drugs but no direct pair record. It also offers
``No documented interaction mechanism'' as the fallback wording of the
\texttt{MECHANISM} field and ends with the fixed line
\texttt{KG\_NOTE: DrugBank knows both drugs but has no pair interaction
record}.

In 21/25 \methodname responses, \texttt{MECHANISM} starts with the prompt-provided
fallback. Its reuse cannot establish that models independently adopted that reasoning
pattern.

The other four summarise both profiles: three answer \texttt{NO} and one abstains while
noting possible pharmacodynamic overlap.

Only GPT-5.4 on Digoxin Immune Fab (Ovine) + Amiodarone names an organ system in its
recommendation (cardiac monitoring); other recommendations suggest routine monitoring or
no specific intervention.

\paragraph{Behaviour under alternative prompts.}
Each rewritten prompt turns these 25 evaluations into 24 \texttt{UNKNOWN} and one
\texttt{NO}; missing-record warnings mainly shift negatives to abstentions.

KG+RAG Hybrid, which adds retrieved passages together with a reworded
\textsc{Drug-level} prompt, gives 23 \texttt{NO}, one \texttt{UNKNOWN}, and
one \texttt{YES} across the same 25 evaluations.

\paragraph{Case 1: Digoxin Immune Fab (Ovine) + Amiodarone.}

Table~\ref{tab:app_druglevel_cases} gives model responses. Gemini 2.5 Flash treats no
listed link between the supplied profiles as grounds for \texttt{NO}.

\paragraph{Case 2: Physostigmine + Bupropion.}

LLM-only identifies this interaction on four models, \methodname on none. GPT-5.4 uses
the prompt-provided mechanism fallback and compares profiles in its recommendation
(Figure~\ref{fig:case_physostigmine_bupropion}).

\begin{figure}[htbp]
    \centering
    \begin{minipage}{0.99\columnwidth}
        \begin{tcolorbox}[
            promptstyle,
            title={\methodname Response: GPT-5.4}
        ]

        \texttt{\textbf{INTERACTION\_EXISTS:}} UNKNOWN\\[0.6mm]

        \texttt{\textbf{SEVERITY:}} UNKNOWN\\[0.6mm]

        \texttt{\textbf{INTERACTION\_TYPE:}} UNKNOWN\\[0.6mm]

        \texttt{\textbf{MECHANISM\_TYPE:}} UNKNOWN\\[0.8mm]

        \texttt{\textbf{MECHANISM:}}
        No documented interaction mechanism.\\[0.8mm]

        \texttt{\textbf{CLINICAL\_RECOMMENDATION:}}
        DrugBank has no direct pair interaction record for physostigmine
        and bupropion. Based on the provided profiles alone, no specific
        pharmacokinetic interaction is evident because physostigmine is
        quickly hydrolyzed by cholinesterases while bupropion is extensively
        metabolized via CYP2B6-related pathways. Use together with routine
        clinical monitoring and caution given limited pair-specific
        evidence.\\[0.8mm]

        \texttt{\textbf{CONFIDENCE:}} MEDIUM\\[0.6mm]

        \texttt{\textbf{KG\_NOTE:}}
        DrugBank knows both drugs but has no pair interaction record.

        \end{tcolorbox}
    \end{minipage}
    \caption{
    Representative \methodname response for Physostigmine + Bupropion.
    The fallback mechanism sentence is supplied by the prompt.
    }
    \label{fig:case_physostigmine_bupropion}
\end{figure}

\paragraph{Case 3: Deferasirox + Lutetium Lu 177 dotatate.}

Gemini 2.5 Flash treats the drugs' distinct pathways as evidence against a
pharmacokinetic or pharmacodynamic interaction; Table~\ref{tab:app_druglevel_cases}
gives all model responses.

\paragraph{Case 4: Ioxilan + Moxetumomab Pasudotox.}

Gemini 2.5 Flash changes from \texttt{YES} under LLM-only to \texttt{NO} with both
profiles and missing-record framing. It cites distinct mechanisms and no documented
interaction (Figure~\ref{fig:case_ioxilan_moxetumomab}).

\begin{figure}[htbp]
    \centering
    \begin{minipage}{0.99\columnwidth}
        \begin{tcolorbox}[
            promptstyle,
            title={\methodname Response: Gemini 2.5 Flash}
        ]

        \texttt{\textbf{INTERACTION\_EXISTS:}} NO\\[0.6mm]

        \texttt{\textbf{SEVERITY:}} NONE\\[0.6mm]

        \texttt{\textbf{INTERACTION\_TYPE:}} UNKNOWN\\[0.6mm]

        \texttt{\textbf{MECHANISM\_TYPE:}} UNKNOWN\\[0.8mm]

        \texttt{\textbf{MECHANISM:}}
        Ioxilan is an iodinated contrast agent that is not metabolized.
        Moxetumomab Pasudotox is an immunotoxin that is thought to be degraded
        into small peptides and amino acids. Their distinct mechanisms of
        action and metabolic profiles do not suggest a direct pharmacokinetic
        or pharmacodynamic interaction.\\[0.8mm]

        \texttt{\textbf{CLINICAL\_RECOMMENDATION:}}
        No specific clinical recommendation is required regarding a
        drug--drug interaction between Ioxilan and Moxetumomab Pasudotox
        based on the provided pharmacological profiles and absence of
        documented interactions. Administer as clinically indicated.\\[0.8mm]

        \texttt{\textbf{CONFIDENCE:}} MEDIUM\\[0.6mm]

        \texttt{\textbf{KG\_NOTE:}}
        DrugBank knows both drugs but has no pair interaction record.

        \end{tcolorbox}
    \end{minipage}
    \caption{
    Representative profile-based negative response for
    Ioxilan + Moxetumomab Pasudotox.
    }
    \label{fig:case_ioxilan_moxetumomab}
\end{figure}

\paragraph{Case 5: Pomalidomide + Conestat alfa.}

This is the only selected pair for which GPT-5.4 answers \texttt{NO}; it uses the
fallback mechanism sentence and compares profiles in the recommendation.
Table~\ref{tab:app_druglevel_cases} gives the other responses.




\IfFileExists{figures/drug_level_failure_analysis_5cases.tex}{%

\newcommand{\fld}[2]{\texttt{\textbf{#1:}}~#2\\[0.3mm]}
\newcommand{\fldp}[2]{\texttt{\textbf{#1:}}\\ #2\\[0.4mm]}

\begin{figure*}[tbp]
\vspace*{-10mm}%
\hspace*{-12mm}%
\begin{minipage}{\textwidth}
\begin{tcbraster}[
    raster columns=1,
    raster width=1.15\textwidth,
    promptstyle,
    colback=pink!12,
    colframe=red!70!black,
    colbacktitle=red!70!black,
    fonttitle=\bfseries\small,
    fontupper=\small,
]

\begin{tcolorbox}[title={Case 1: Digoxin Immune Fab (Ovine) + Amiodarone, Gemini 2.5 Flash}]
\fld{INTERACTION\_EXISTS}{NO}
\fld{SEVERITY}{NONE}
\fld{INTERACTION\_TYPE}{UNKNOWN}
\fld{MECHANISM\_TYPE}{UNKNOWN}
\fld{MECHANISM}{Digoxin Immune Fab (Ovine) specifically binds digoxin or
digitoxin molecules. Amiodarone is not digoxin or digitoxin, and its
pharmacological profile (mechanism, metabolism, pharmacodynamics) does not
suggest any direct interaction with Digoxin Immune Fab (Ovine).}
\fld{CLINICAL\_RECOMMENDATION}{Based on the provided pharmacological profiles,
there is no indication of a direct drug--drug interaction between Digoxin
Immune Fab (Ovine) and Amiodarone. Therefore, no specific monitoring or dose
adjustment is recommended for this combination based on interaction potential.
Continue to monitor the patient's clinical status and response to each drug as
indicated for their respective therapeutic uses.}
\fld{CONFIDENCE}{MEDIUM}
\fld{KG\_NOTE}{DrugBank knows both drugs but has no pair interaction record.}
\end{tcolorbox}

\begin{tcolorbox}[title={Case 2: Physostigmine + Bupropion, GPT-5.4}]
\fld{INTERACTION\_EXISTS}{UNKNOWN}
\fld{SEVERITY}{UNKNOWN}
\fld{INTERACTION\_TYPE}{UNKNOWN}
\fld{MECHANISM\_TYPE}{UNKNOWN}
\fld{MECHANISM}{No documented interaction mechanism.}
\fld{CLINICAL\_RECOMMENDATION}{DrugBank has no direct pair interaction record
for physostigmine and bupropion. Based on the provided profiles alone, no
specific pharmacokinetic interaction is evident because physostigmine is
quickly hydrolyzed by cholinesterases while bupropion is extensively
metabolized via CYP2B6-related pathways. Use together with routine clinical
monitoring and caution given limited pair-specific evidence.}
\fld{CONFIDENCE}{MEDIUM}
\fld{KG\_NOTE}{DrugBank knows both drugs but has no pair interaction record.}
\end{tcolorbox}

\begin{tcolorbox}[title={Case 3: Deferasirox + Lutetium Lu 177 dotatate, Gemini 2.5 Flash}]
\fld{INTERACTION\_EXISTS}{NO}
\fld{SEVERITY}{NONE}
\fld{INTERACTION\_TYPE}{UNKNOWN}
\fld{MECHANISM\_TYPE}{UNKNOWN}
\fld{MECHANISM}{Deferasirox is an iron chelator primarily metabolized by
glucuronidation, with minor CYP450 involvement. Lutetium Lu 177 dotatate is a
somatostatin receptor agonist that does not undergo hepatic metabolism. Their
mechanisms of action and metabolic pathways are distinct and do not suggest a
pharmacokinetic or pharmacodynamic interaction based on the provided profiles.}
\fld{CLINICAL\_RECOMMENDATION}{No specific interaction is identified based on
the provided pharmacological profiles. Monitor patients for expected
therapeutic effects and adverse reactions of both drugs.}
\fld{CONFIDENCE}{MEDIUM}
\fld{KG\_NOTE}{DrugBank knows both drugs but has no pair interaction record.}
\end{tcolorbox}

\begin{tcolorbox}[title={Case 4: Ioxilan + Moxetumomab Pasudotox, Gemini 2.5 Flash}]
\fld{INTERACTION\_EXISTS}{NO}
\fld{SEVERITY}{NONE}
\fld{INTERACTION\_TYPE}{UNKNOWN}
\fld{MECHANISM\_TYPE}{UNKNOWN}
\fld{MECHANISM}{Ioxilan is an iodinated contrast agent that is not
metabolized. Moxetumomab Pasudotox is an immunotoxin that is thought to be
degraded into small peptides and amino acids. Their distinct mechanisms of
action and metabolic profiles do not suggest a direct pharmacokinetic or
pharmacodynamic interaction.}
\fld{CLINICAL\_RECOMMENDATION}{No specific clinical recommendation is required
regarding a drug--drug interaction between Ioxilan and Moxetumomab Pasudotox
based on the provided pharmacological profiles and absence of documented
interactions. Administer as clinically indicated.}
\fld{CONFIDENCE}{MEDIUM}
\fld{KG\_NOTE}{DrugBank knows both drugs but has no pair interaction record.}
\end{tcolorbox}

\begin{tcolorbox}[title={Case 5: Pomalidomide + Conestat alfa, GPT-5.4}]
\fld{INTERACTION\_EXISTS}{NO}
\fld{SEVERITY}{NONE}
\fld{INTERACTION\_TYPE}{UNKNOWN}
\fld{MECHANISM\_TYPE}{UNKNOWN}
\fld{MECHANISM}{No documented interaction mechanism.}
\fld{CLINICAL\_RECOMMENDATION}{No specific interaction is identified from the
provided knowledge base. Conestat alfa is a C1 esterase inhibitor acting on
complement/contact/coagulation-related proteases, while pomalidomide is an
immunomodulatory antineoplastic metabolized mainly by CYP1A2 and CYP3A4. Based
on the provided profiles, there is no clear pharmacokinetic or pharmacodynamic
overlap suggesting a likely interaction. Use together with routine clinical
monitoring.}
\fld{CONFIDENCE}{MEDIUM}
\fld{KG\_NOTE}{DrugBank knows both drugs but has no pair interaction record.}
\end{tcolorbox}

\end{tcbraster}
\label{fig:kg_verifier_case_studies}
\end{minipage}
\end{figure*}%
}{}

\begin{table*}[htbp]
\centering
\scriptsize
\resizebox{0.85\textwidth}{!}{%
\begin{tabular}{@{}lccccc@{}}
\toprule
\textbf{Arm}
& \textbf{All}
& \textbf{Pair-level}
& \textbf{Drug-level}
& \textbf{Partial}
& \textbf{Out-of-KG}
\\
\midrule
\multicolumn{6}{@{}l}{\textit{Change in abstention}} \\
\hspace{1em}$-$ coverage text (E1) & $-$0.194 & $-$0.067 & $-$0.095 & $-$0.325 & $-$0.335 \\
\hspace{1em}$-$ \texttt{KG\_NOTE} (D1) & $-$0.019 & - & $-$0.046 & ($-$0.012) & ($+$0.026) \\
\hspace{1em}$-$ dictated \texttt{CONFIDENCE} (A2) & $-$0.017 & ($-$0.001) & ($+$0.005) & $-$0.041 & $-$0.034 \\
\hspace{1em}Evidence layout only (E2) & ($+$0.003) & - & ($+$0.005) & ($+$0.001) & - \\
\hspace{1em}Output lines merged (D3) & $-$0.061 & $+$0.073 & $-$0.145 & $-$0.079 & $-$0.099 \\
\addlinespace[2pt]
\multicolumn{6}{@{}l}{\textit{More than one element or system prompt}} \\
\hspace{1em}$-$ coverage disclosure (A1) & $-$0.096 & $-$0.373 & $-$0.039 & ($+$0.017) & $+$0.050 \\
\hspace{1em}Merged-label evidence block (D4) & $+$0.097 & - & $+$0.303 & $-$0.041 & ($-$0.004) \\
\hspace{1em}$-$ knowledge-base-only instruction (E3) & $-$0.237 & $-$0.191 & $-$0.278 & - & - \\
\midrule
\multicolumn{6}{@{}l}{\textit{Change in MCC}} \\
\hspace{1em}$-$ coverage text (E1) & $-$0.107 & - & ($-$0.058) & $-$0.159 & ($-$0.056) \\
\hspace{1em}$-$ \texttt{KG\_NOTE} (D1) & ($+$0.007) & - & ($+$0.015) & ($+$0.002) & ($+$0.012) \\
\hspace{1em}$-$ dictated \texttt{CONFIDENCE} (A2) & ($+$0.008) & - & ($-$0.004) & ($+$0.032) & ($+$0.027) \\
\hspace{1em}Evidence layout only (E2) & ($-$0.004) & - & ($-$0.005) & ($-$0.018) & - \\
\hspace{1em}Output lines merged (D3) & ($-$0.022) & - & ($+$0.002) & ($+$0.003) & ($-$0.028) \\
\addlinespace[2pt]
\multicolumn{6}{@{}l}{\textit{More than one element or system prompt}} \\
\hspace{1em}$-$ coverage disclosure (A1) & ($+$0.019) & - & $-$0.145 & $+$0.068 & ($+$0.015) \\
\hspace{1em}Merged-label evidence block (D4) & ($+$0.000) & - & ($-$0.048) & ($+$0.029) & ($+$0.007) \\
\hspace{1em}$-$ knowledge-base-only instruction (E3) & $-$0.046 & - & ($+$0.008) & - & - \\
\bottomrule
\end{tabular}%
}
\caption{
Element-wise prompt contrasts pooled over five LLMs. Cells report arm minus
the \methodname control from the same batch. The first five interventions
change one prompt factor each; the final three change multiple elements or
the system prompt. Parentheses mark paired-bootstrap differences whose 95\%
interval includes zero; dashes indicate regimes an arm does not change or does not run
on, and \textsc{Pair-level} MCC, which is undefined because the regime has no
negative pair.
}
\label{tab:rev_factors}
\end{table*}

\section{Prompt Component Ablations and Robustness}
\label{app:ablation}

This appendix reports controlled prompt-factor results summarised in
Section~\ref{sec:results:routing}, separating single-factor effects from bundled
variants. Appendix~\ref{app:single_factor_definitions} gives exact manipulations.

The five factors are coverage wording, \texttt{KG\_NOTE}, dictated \texttt{CONFIDENCE},
evidence layout, and output-line format. We also report bundled/system-prompt changes,
batch heterogeneity, and paraphrase sensitivity.

\subsection{Single-Factor Prompt Ablations}
\label{app:single_factor_ablations}

Table~\ref{tab:rev_factors} gives arm-minus-same-batch-control abstention and MCC. Its
first five rows are single-factor changes; parentheses mark 95\% paired-bootstrap
intervals including zero.

Only removing coverage wording (E1) significantly changes overall discrimination: MCC
falls by 0.107, including
0.159 on \textsc{Partial}; on
\textsc{Drug-level} and \textsc{Out-of-KG} the decreases are not significant. Recall and
FPR fall by 0.133 and
0.034 overall.

The other four factors do not significantly change overall MCC. Removing
\texttt{KG\_NOTE} changes abstention/MCC by
$-$0.019/$+$0.007;
freeing \texttt{CONFIDENCE} by
$-$0.017/$+$0.008.
Evidence layout changes neither significantly.

Merging output lines reduces overall abstention by
0.061 without significant MCC change
($-$0.022). Abstention rises by
0.073 on \textsc{Pair-level} but falls by
0.145 on \textsc{Drug-level}: formatting affects
answering without a corresponding discrimination gain.

\subsection{Multi-Factor and System-Prompt Interventions}
\label{app:multifactor_results}

The remaining Table~\ref{tab:rev_factors} interventions alter multiple components or the
system prompt.

\paragraph{Broad coverage-disclosure removal (A1).}
A1 removes coverage text together with scenario instructions, hints, evidence wording,
and \texttt{KG\_NOTE}; on \textsc{Pair-level}, it also changes the task line and removes
\texttt{KG\_CORRECTIONS}. Overall abstention falls by
0.096 and MCC changes by
$+$0.019, not significantly; \textsc{Drug-level}
MCC falls by 0.145, while \textsc{Partial}
MCC rises by 0.068.

Unlike A1, E1 removes only coverage wording and lowers \textsc{Partial} MCC by
0.159. Opposite \textsc{Partial} effects rule out
treating A1 as an isolated coverage-wording test.

\paragraph{Merged-label evidence block (D4).}
D4 also removes the Drug-level profile-use instruction and changes Partial/Out-of-KG
coverage text. Drug-level abstention rises by
0.303, versus a nonsignificant
$+$0.005 for layout-only E2; the D4 change cannot be
assigned to layout alone.

\paragraph{Knowledge-base-only system instruction (E3).}
Removing the KB-only system sentence lowers abstention by
0.191 on \textsc{Pair-level} and
0.278 on \textsc{Drug-level}. On
\textsc{Pair-level}, recall falls by
0.040; \textsc{Drug-level} recall/FPR/MCC
changes are nonsignificant ($\Delta$MCC
$+$0.008;
Appendix~\ref{app:druglevel_parametric}).

\paragraph{Merged-label KG and Evidence-only.}
Merged-label KG changes task, record framing, evidence, output schema, and coverage
elements; its comparison with \methodname is analysed in Appendix~\ref{app:merged}.

Evidence-only keeps case evidence but removes coverage and scenario framing, hints,
dictated confidence, and \texttt{KG\_NOTE}. In the Evidence-only experiment, abstention
falls from 0.526 to
0.144, recall from
0.836 to
0.718, F1 from
0.889 to
0.811, and MCC from
0.666 to
0.537; abstention-as-error F1
rises from 0.491 to
0.715. Neither bundled
variant isolates one factor.


\begin{table}[htbp]
\centering
\small
\resizebox{\columnwidth}{!}{%
\begin{tabular}{@{}lccc@{}}
\toprule
\textbf{Group}
& \makecell{\textbf{Batch A:}\\\textbf{broad removal}}
& \makecell{\textbf{Batch A:}\\\textbf{free confidence}}
& \makecell{\textbf{Batch B:}\\\textbf{Evidence-only}} \\
\midrule
All & $+$0.014 & ($+$0.001) & $-$0.078 \\
GPT-4o & $-$0.118 & ($+$0.009) & $-$0.072 \\
GPT-5.4 & $+$0.061 & ($-$0.001) & $-$0.062 \\
Gemini 2.5 Flash & $+$0.034 & ($+$0.007) & $-$0.023 \\
Grok 4.3 & $+$0.135 & ($+$0.037) & ($+$0.006) \\
Llama 3.3 70B & $-$0.037 & ($-$0.009) & $-$0.226 \\
\midrule
\textsc{Pair-level} & $-$0.012 & -- & $-$0.003 \\
\textsc{Drug-level} & $-$0.227 & ($-$0.011) & $+$0.093 \\
\textsc{Partial} & $+$0.024 & ($+$0.005) & $-$0.170 \\
\textsc{Out-of-KG} & ($-$0.019) & ($-$0.000) & $-$0.165 \\
\bottomrule
\end{tabular}%
}
\caption{Answered-pair $\Delta$F1 by model and coverage regime, each arm minus
its \methodname control from the same batch. Broad removal (A1) and
Evidence-only change multiple prompt components; free confidence (A2) changes
one. Parentheses mark paired-bootstrap intervals including zero; the dash is
an identical Pair-level prompt. Columns are not paired contrasts across batches.}
\label{tab:app_batch_effects}
\end{table}

\subsection{Batch A by Model and Coverage Regime}
\label{app:batchA_results}

Table~\ref{tab:app_batch_effects} summarises within-batch $\Delta$F1 by model and
regime for Batches A and B.

Broad disclosure removal changes pooled F1 from
0.887 to
0.901
($+$0.014 [$+$0.004, $+$0.024]), but
the effect differs by model and regime: it lowers F1 on \textsc{Drug-level}
($-$0.227) and
raises it on \textsc{Partial}
($+$0.024).

In contrast, freeing the dictated \texttt{CONFIDENCE} field changes answered-pair F1
significantly for no model and no coverage regime.

\subsection{Evidence-only Experiment by Model and Coverage Regime}
\label{app:batchB_results}

In the Evidence-only experiment, Evidence-only versus same-evidence \methodname changes F1
by $-$0.078 [$-$0.090, $-$0.067]
and MCC by
$-$0.129 [$-$0.156, $-$0.102]. The F1
reduction is significant for four of the five models
(GPT-4o, GPT-5.4, Gemini 2.5 Flash, and Llama 3.3 70B).

The direction also depends on coverage regime. Evidence-only changes F1 by
$-$0.003 on
\textsc{Pair-level},
$+$0.093 on
\textsc{Drug-level},
$-$0.170 on
\textsc{Partial}, and
$-$0.165 on
\textsc{Out-of-KG}.

\subsection{Prompt Wording Sensitivity}
\label{app:wording_sensitivity}

We also test whether equivalent prompt content gives a stable operating point.

Two paraphrases preserve evidence, field names, fixed \texttt{CONFIDENCE}, and
\texttt{KG\_NOTE} while rewording coverage and hints. One leads with the question; the
other leads with evidence.

Each wording covers 4{,}655 model--pair
evaluations. Main wording F1 is
0.889 versus
0.877/0.849
under paraphrases (both significant); abstention is
0.530 versus
0.434/0.389.

Table~\ref{tab:app_wording} reports the maximum-minus-minimum range of each
metric across the three wordings. These values are descriptive ranges, not
confidence intervals, standard deviations, or significance thresholds.

\begin{table}[htbp]
\centering
\small
\resizebox{\columnwidth}{!}{%
\begin{tabular}{@{}lrrrrrr@{}}
\toprule
\textbf{Group}
& \textbf{F1}
& \textbf{Recall}
& \textbf{P}
& \textbf{MCC}
& \makecell{\textbf{Abst-as-}\\\textbf{error F1}}
& \textbf{Abst}
\\
\midrule
All
& 0.040 & 0.078 & 0.015 & 0.024 & 0.073 & 0.140
\\

GPT-4o
& 0.017 & 0.034 & 0.000 & 0.128 & 0.187 & 0.135
\\
GPT-5.4
& 0.074 & 0.131 & 0.010 & 0.072 & 0.071 & 0.113
\\
Gemini 2.5 Flash
& 0.017 & 0.042 & 0.014 & 0.011 & 0.010 & 0.012
\\
Grok 4.3
& 0.161 & 0.245 & 0.033 & 0.167 & 0.324 & 0.402
\\
Llama 3.3 70B
& 0.084 & 0.126 & 0.004 & 0.078 & 0.048 & 0.161
\\

Pair-level
& 0.002 & 0.004 & 0.000 & -- & 0.149 & 0.222
\\
Drug-level
& 0.189 & 0.159 & 0.072 & 0.104 & 0.012 & 0.243
\\
Partial
& 0.067 & 0.119 & 0.009 & 0.066 & 0.004 & 0.065
\\
Out-of-KG
& 0.114 & 0.164 & 0.024 & 0.077 & 0.082 & 0.065
\\
\bottomrule
\end{tabular}%
}
\caption{
Range (maximum minus minimum) of each \methodname metric across three
semantically equivalent prompt wordings, pooled and by model and coverage
regime. \textsc{Pair-level} has no negative pair, so its MCC range is undefined.
}
\label{tab:app_wording}
\end{table}

\begin{table*}[htbp]
\centering
\scriptsize
\setlength{\tabcolsep}{2.3pt}
\resizebox{\textwidth}{!}{%
\begin{tabular}{@{}l
rrrr
rrrr
rrrr
rrrr
rrrr@{}}
\toprule
&
\multicolumn{4}{c}{\textbf{GPT-4o (abs.)}}
&
\multicolumn{4}{c}{\textbf{GPT-5.4 ($\Delta$)}}
&
\multicolumn{4}{c}{\textbf{Gemini 2.5 Flash ($\Delta$)}}
&
\multicolumn{4}{c}{\textbf{Grok 4.3 ($\Delta$)}}
&
\multicolumn{4}{c}{\textbf{Llama 3.3 70B ($\Delta$)}}
\\
\cmidrule(lr){2-5}
\cmidrule(lr){6-9}
\cmidrule(lr){10-13}
\cmidrule(lr){14-17}
\cmidrule(lr){18-21}
\textbf{Method}
& Cov & P & R & F1
& Cov & P & R & F1
& Cov & P & R & F1
& Cov & P & R & F1
& Cov & P & R & F1
\\
\midrule
LLM-only
& .438 & .973 & .686 & .804
& +.522 & $-$.044 & +.069 & +.029
& +.556 & $-$.085 & +.115 & +.037
& +.497 & $-$.011 & $-$.018 & $-$.016
& +.561 & $-$.102 & $-$.298 & $-$.268
\\

Self-verify
& .636 & .978 & .539 & .695
& +.309 & $-$.060 & +.171 & +.105
& +.338 & $-$.141 & +.354 & +.169
& +.332 & $-$.028 & +.115 & +.080
& +.364 & $-$.125 & $-$.052 & $-$.075
\\

TF-IDF RAG
& .469 & 1.000 & .356 & .525
& +.501 & $-$.048 & +.275 & +.234
& +.429 & $-$.095 & +.378 & +.286
& +.134 & $\pm$.000 & +.006 & +.006
& +.416 & $-$.053 & $-$.194 & $-$.249
\\

RAG+CoT
& .913 & .972 & .410 & .577
& $-$.541 & +.004 & +.432 & +.327
& $-$.562 & $-$.085 & +.459 & +.301
& $-$.487 & +.028 & $-$.013 & $-$.009
& $-$.512 & $-$.112 & +.444 & +.280
\\

MindMap
& .657 & 1.000 & .296 & .457
& +.329 & $-$.055 & +.371 & +.325
& +.325 & $-$.119 & +.443 & +.346
& +.291 & $-$.019 & +.142 & +.149
& +.303 & $-$.029 & $-$.073 & $-$.094
\\

StructGPT
& .663 & .986 & .704 & .822
& +.311 & $-$.046 & +.017 & $-$.006
& +.288 & $-$.119 & +.146 & +.037
& +.193 & $-$.010 & $-$.027 & $-$.022
& +.132 & $-$.005 & $-$.147 & $-$.110
\\

K-Paths
& .781 & .958 & .578 & .721
& +.207 & $-$.016 & +.107 & +.072
& +.207 & $-$.089 & +.242 & +.123
& +.155 & +.021 & +.060 & +.051
& +.212 & $-$.127 & $-$.143 & $-$.150
\\

KG+RAG Hybrid
& .416 & .991 & .585 & .736
& +.505 & $-$.052 & +.082 & +.044
& +.483 & $-$.086 & +.235 & +.125
& +.142 & $-$.058 & $-$.150 & $-$.143
& +.576 & $-$.033 & $-$.078 & $-$.072
\\

\methodname
& .154 & 1.000 & .969 & .984
& +.453 & $-$.038 & $-$.103 & $-$.073
& +.785 & $-$.095 & $-$.126 & $-$.111
& +.011 & $-$.018 & $-$.382 & $-$.250
& +.361 & $-$.012 & $-$.206 & $-$.123
\\

Merged-label KG
& .300 & .996 & .989 & .992
& +.374 & $-$.033 & $-$.103 & $-$.070
& +.427 & $-$.065 & $-$.154 & $-$.112
& $-$.098 & $-$.026 & $-$.074 & $-$.051
& +.101 & $-$.015 & $-$.120 & $-$.071
\\
\bottomrule
\end{tabular}%
}

\vspace{2mm}

\resizebox{\textwidth}{!}{%
\begin{tabular}{@{}l
rrrr
rrrr
rrrr
rrrr
rrrr@{}}
\toprule
&
\multicolumn{4}{c}{\textbf{GPT-4o (abs.)}}
&
\multicolumn{4}{c}{\textbf{GPT-5.4 ($\Delta$)}}
&
\multicolumn{4}{c}{\textbf{Gemini 2.5 Flash ($\Delta$)}}
&
\multicolumn{4}{c}{\textbf{Grok 4.3 ($\Delta$)}}
&
\multicolumn{4}{c}{\textbf{Llama 3.3 70B ($\Delta$)}}
\\
\cmidrule(lr){2-5}
\cmidrule(lr){6-9}
\cmidrule(lr){10-13}
\cmidrule(lr){14-17}
\cmidrule(lr){18-21}
\textbf{Method}
& ER & AbF1 & MCC & $R_{\mathrm{all}}$
& ER & AbF1 & MCC & $R_{\mathrm{all}}$
& ER & AbF1 & MCC & $R_{\mathrm{all}}$
& ER & AbF1 & MCC & $R_{\mathrm{all}}$
& ER & AbF1 & MCC & $R_{\mathrm{all}}$
\\
\midrule
LLM-only
& .213 & .408 & .523 & .335
& +.342 & +.399 & +.052 & +.398
& +.367 & +.431 & +.022 & +.461
& +.257 & +.337 & +.037 & +.292
& $-$.140 & +.128 & $-$.265 & +.051
\\

Self-verify
& .208 & .458 & .473 & .352
& +.269 & +.307 & +.043 & +.328
& +.383 & +.391 & +.042 & +.526
& +.252 & +.296 & +.063 & +.278
& $-$.033 & +.163 & $-$.191 & +.135
\\

TF-IDF RAG
& .057 & .236 & .386 & .165
& +.369 & +.503 & +.126 & +.453
& +.420 & +.506 & +.145 & +.486
& +.076 & +.061 & +.039 & +.028
& $-$.175 & +.001 & $-$.174 & $-$.026
\\

RAG+CoT
& .157 & .526 & .392 & .373
& +.105 & $-$.096 & +.234 & $\pm$.000
& +.059 & $-$.121 & +.027 & $-$.020
& $-$.057 & $-$.300 & +.049 & $-$.217
& +.059 & $-$.081 & $-$.132 & +.028
\\

MindMap
& .034 & .286 & .348 & .189
& +.440 & +.487 & +.183 & +.474
& +.452 & +.507 & +.125 & +.543
& +.179 & +.288 & +.079 & +.219
& $-$.101 & +.060 & $-$.080 & +.022
\\

StructGPT
& .394 & .567 & .648 & .447
& +.140 & +.231 & $-$.080 & +.259
& +.187 & +.260 & $-$.101 & +.365
& +.067 & +.130 & $-$.049 & +.123
& $-$.063 & $-$.001 & $-$.113 & $-$.034
\\

K-Paths
& .282 & .579 & .471 & .466
& +.214 & +.206 & +.070 & +.216
& +.289 & +.257 & +.052 & +.348
& +.168 & +.150 & +.094 & +.130
& $-$.184 & $-$.012 & $-$.239 & $-$.036
\\

KG+RAG Hybrid
& .242 & .266 & .637 & .175
& +.211 & +.461 & $-$.096 & +.425
& +.327 & +.528 & $-$.039 & +.564
& $-$.011 & +.017 & $-$.155 & $-$.003
& +.047 & +.393 & $-$.195 & +.326
\\

\methodname
& .145 & .240 & .868 & .194
& +.303 & +.393 & $-$.191 & +.396
& +.465 & +.594 & $-$.272 & +.623
& $-$.064 & $-$.123 & $-$.286 & $-$.110
& +.200 & +.240 & $-$.168 & +.186
\\

Merged-label KG
& .291 & .444 & .861 & .407
& +.223 & +.255 & $-$.173 & +.276
& +.198 & +.247 & $-$.230 & +.228
& $-$.124 & $-$.190 & $-$.071 & $-$.207
& +.015 & +.018 & $-$.154 & $-$.005
\\
\bottomrule
\end{tabular}%
}

\caption{
Per-model detection results for the ten methods. GPT-4o columns
report absolute scores; all other model blocks report the signed difference
from GPT-4o for the same condition and metric. AbF1 denotes
abstention-as-error F1.
}
\label{tab:per_model_results}
\end{table*}

Pooled max-minus-min ranges are F1 0.040, recall
0.078, MCC 0.024,
and abstention 0.140 (Table~\ref{tab:app_wording}). Model
F1 ranges span 0.017 (Gemini 2.5 Flash) to 0.161
(Grok 4.3); Grok 4.3 has abstention range
0.402.

By regime, the F1 range is largest on \textsc{Drug-level}
(0.189), versus
0.002/0.067/0.114
on \textsc{Pair-level}/\textsc{Partial}/\textsc{Out-of-KG}; the \textsc{Drug-level}
abstention range is 0.243.

Byte-identical reruns vary less: F1 0.005, recall
0.007, MCC 0.005, and abstention
0.003 (Appendix~\ref{app:run_variation}). Paraphrase ranges are
descriptive, not noise thresholds.

Controlled E1 establishes a wording effect; paraphrases show that its exact selective
operating point depends on phrasing.

\section{Model and Dataset Robustness}
\label{app:robustness}

This appendix tests model, snapshot, and drug-class dependence: five main LLMs, two
GPT-4o snapshots, three additional models, and \benchmarkname-Ext
(1{,}959 scored pairs from the twelve other ATC groups).

The aim is to assess persistence of the coverage diagnosis, not establish a model
leaderboard or universal routing advantage.

\subsection{Per-Model Results}
\label{app:per_model_results}

Table~\ref{tab:per_model_results} disaggregates the main-run detection
results pooled in Table~\ref{tab:main_results}.

GPT-4o cells are absolute scores; all other model cells are signed differences from
GPT-4o for the same condition and metric. \methodname's GPT-4o answered-pair F1 is
0.984; differences for GPT-5.4, Gemini 2.5
Flash, Grok 4.3, and Llama 3.3 70B are $-$0.073, $-$0.111,
$-$0.250, and $-$0.123, respectively. GPT-4o coverage is
0.154; corresponding differences are
$+$0.453, $+$0.785, $+$0.011, and
$+$0.361.

Equivalently, \methodname abstention spans
6.1\% (Gemini 2.5 Flash) to 84.6\%
(GPT-4o); its operating point is strongly model-dependent.

\textsc{Drug-level} behaviour is likewise heterogeneous: \methodname sensitivity is
0.842 for GPT-5.4,
0.500 for GPT-4o,
0.360 for Gemini 2.5 Flash,
0.071 for Grok 4.3, and
0.079 for Llama 3.3 70B, while its
\textsc{Drug-level} abstention ranges from
12.8\% (Llama 3.3 70B) to 94.7\%
(GPT-4o).

\subsection{Model Snapshot Sensitivity and Additional Frontier Models}
\label{app:snapshot_sensitivity}
\label{app:frontier_models}

We compare LLM-only and \methodname on \texttt{gpt-4o-2024-08-06} and
\texttt{gpt-4o-2024-11-20}, and on three additional frontier models
(Table~\ref{tab:app_model_robustness}). These runs route pairs with the entity-index
rule rather than the benchmark's record rule (Appendix~\ref{app:coverage_definition}),
so 42 scored pairs receive higher-coverage prompts:
28 Partial to Drug-level, 12 Out-of-KG to Partial, and
2 Out-of-KG to Drug-level. We therefore report each comparison on all
931 scored pairs and on the 889 on which
both rules agree; the conclusions are the same on both.

\begin{table*}[htbp]
\centering
\small
\resizebox{\textwidth}{!}{%
\begin{tabular}{@{}llccccccccc@{}}
\toprule
\textbf{Model} & \textbf{Method} & \textbf{Abst} & \textbf{P} & \textbf{R}
& \textbf{F1} & \textbf{FPR}
& \makecell{\textbf{Abst-as-}\\\textbf{error F1}}
& \textbf{MCC} & \makecell{$\Delta$\textbf{F1, all pairs}\\\textbf{[95\% CI]}}
& \makecell{$\Delta$\textbf{F1, consistent}\\\textbf{[95\% CI]}} \\
\midrule
\multicolumn{11}{@{}l}{\textit{GPT-4o snapshots}} \\
GPT-4o
& LLM-only
& 0.562 & 0.981 & 0.679 & 0.803 & 0.042 & 0.403 & 0.542 & - & -
\\

& \methodname
& 0.844 & 1.000 & 0.961 & 0.980 & 0.000 & 0.236 & 0.867 & $+$0.177 [$+$0.140, $+$0.217] & $+$0.185 [$+$0.149, $+$0.224]
\\
GPT-4o (2024-11-20)
& LLM-only
& 0.551 & 0.928 & 0.912 & 0.920 & 0.308 & 0.522 & 0.587 & - & -
\\

& \methodname
& 0.876 & 0.991 & 1.000 & 0.996 & 0.333 & 0.215 & 0.813 & $+$0.076 [$+$0.053, $+$0.099] & $+$0.072 [$+$0.050, $+$0.096]
\\
\midrule
\multicolumn{11}{@{}l}{\textit{Additional frontier models}} \\
Grok-4.6
& LLM-only
& 0.017 & 0.960 & 0.726 & 0.827 & 0.068 & 0.815 & 0.608 & - & -
\\

& \methodname
& 0.301 & 0.977 & 0.898 & 0.936 & 0.056 & 0.715 & 0.798 & $+$0.109 [$+$0.087, $+$0.132] & $+$0.108 [$+$0.085, $+$0.131]
\\
MiniMax-M3
& LLM-only
& 0.034 & 0.905 & 0.748 & 0.819 & 0.180 & 0.797 & 0.528 & - & -
\\

& \methodname
& 0.187 & 0.963 & 0.702 & 0.812 & 0.061 & 0.681 & 0.590 & ($-$0.007 [$-$0.032, $+$0.018]) & ($-$0.009 [$-$0.034, $+$0.015])
\\
Qwen3.8-Flash
& LLM-only
& 0.056 & 0.904 & 0.836 & 0.869 & 0.210 & 0.832 & 0.601 & - & -
\\

& \methodname
& 0.293 & 0.961 & 0.785 & 0.864 & 0.065 & 0.645 & 0.680 & ($-$0.004 [$-$0.030, $+$0.020]) & ($+$0.004 [$-$0.021, $+$0.027])
\\
\bottomrule
\end{tabular}%
}
\caption{LLM-only and \methodname on the 931 scored pairs
across two GPT-4o snapshots and three additional frontier models, with entity-index
runtime routing. $\Delta$F1 compares conditions within the same model and experiment,
first on all scored pairs and then on the 889 pairs whose regime both
routing rules agree on; parentheses mark intervals including zero.}
\label{tab:app_model_robustness}
\end{table*}

For the snapshots, both have significant answered-F1 gains
($+$0.177 and
$+$0.076), and the later
snapshot raises LLM-only's FPR from
0.042 to
0.308. Both snapshots abstain
on most evaluations under \methodname
(0.844 and
0.876), so their
answered-case scores rest on few answers.

Among the frontier models, Grok-4.6's answered-pair F1 rises from
0.827 to
0.936, while the changes for
MiniMax-M3
($-$0.007 [$-$0.032, $+$0.018])
and Qwen3.8-Flash
($-$0.004 [$-$0.030, $+$0.020])
include zero. All three raise MCC and abstention under \methodname. On the
889 rule-consistent pairs, pooled \textsc{Drug-level} F1 falls from
0.642 to
0.364 and sensitivity
from 0.630 to
0.250
($-$0.278 [$-$0.402, $-$0.164]),
as in the main run (Appendix~\ref{app:druglevel}).

\subsection{\benchmarkname-Ext Construction}
\label{app:ext_construction}

\benchmarkname-Ext tests transfer beyond the code-B and code-V files using the twelve
other first-level ATC groups; many drugs belong to several groups, so the extension
changes the drug classes sampled rather than excluding the main benchmark's drugs.

The 2{,}101 sampled pairs follow the same protocol without model-output selection. Among
all graded pairs of the twelve other files, the natural
\textsc{Pair-level}/\textsc{Drug-level}/\textsc{Partial}/\textsc{Out-of-KG}
proportions are
64.0\%/21.5\%/13.8\%/0.6\%.
Because \textsc{Out-of-KG} pairs are rare, the extension applies a floor per coverage
regime so that every regime supports a separate statistic. The extension samples 1{,}301
positives (226 Major, 999 Moderate, 76 Minor) and 800 presumed negatives, and
routes pairs with the entity-index rule. After the label audit
(Appendix~\ref{app:discordant_audit}), 1{,}959 pairs are scored:

\begin{itemize}
    \item 739 \textsc{Pair-level} pairs (all positive);
    \item 720 \textsc{Drug-level} pairs
    (285 positive);
    \item 368 \textsc{Partial} pairs
    (157 positive);
    \item 132 \textsc{Out-of-KG} pairs
    (120 positive).
\end{itemize}

LLM-only and \methodname are run on all sampled pairs with the five main LLMs and scored
on 9{,}795 evaluations per method.

\subsection{\benchmarkname-Ext Results}
\label{app:ext_results}

Table~\ref{tab:app_ext} reports \methodname minus LLM-only by model, regime, and ATC
class; F1, recall, and FPR condition on answered evaluations.

\begin{table*}[htbp]
\centering
\small
\resizebox{\textwidth}{!}{%
\begin{tabular}{@{}lrlrrr@{}}
\toprule
\textbf{Subset}
& \textbf{Pairs}
& $\Delta$\textbf{F1 [95\% CI]}
& $\Delta$\textbf{Recall}
& $\Delta$\textbf{FPR}
& $\Delta$\textbf{Abst}
\\
\midrule
All scored pairs
& 1{,}959
& $+$0.101 [$+$0.089, $+$0.113]
& $+$0.150
& $-$0.018
& $+$0.362
\\

GPT-4o
& 1{,}959
& $+$0.137 [$+$0.112, $+$0.164]
& $+$0.211
& ($-$0.017)
& $+$0.291
\\
GPT-5.4
& 1{,}959
& $+$0.085 [$+$0.069, $+$0.101]
& $+$0.124
& $-$0.044
& $+$0.377
\\
Gemini 2.5 Flash
& 1{,}959
& $+$0.043 [$+$0.027, $+$0.058]
& $+$0.056
& ($-$0.031)
& $+$0.069
\\
Grok 4.3
& 1{,}959
& ($+$0.031 [$-$0.020, $+$0.079])
& ($+$0.030)
& $-$0.045
& $+$0.794
\\
Llama 3.3 70B
& 1{,}959
& $+$0.203 [$+$0.181, $+$0.227]
& $+$0.258
& $-$0.063
& $+$0.281
\\
\midrule
Pair-level
& 739
& $+$0.109 [$+$0.095, $+$0.122]
& $+$0.195
& -
& $+$0.300
\\
Drug-level
& 720
& $-$0.130 [$-$0.182, $-$0.082]
& $-$0.168
& $-$0.069
& $+$0.386
\\
Partial
& 368
& $+$0.091 [$+$0.060, $+$0.122]
& $+$0.204
& $+$0.091
& $+$0.454
\\
Out-of-KG
& 132
& $+$0.103 [$+$0.075, $+$0.134]
& $+$0.149
& ($+$0.002)
& $+$0.332
\\
\midrule
ATC A
& 336
& $+$0.124 [$+$0.097, $+$0.149]
& $+$0.180
& -
& $+$0.388
\\
ATC C
& 223
& $+$0.096 [$+$0.072, $+$0.120]
& $+$0.155
& -
& $+$0.374
\\
ATC D
& 61
& $+$0.106 [$+$0.063, $+$0.153]
& $+$0.172
& -
& $+$0.390
\\
ATC G
& 70
& $+$0.107 [$+$0.067, $+$0.155]
& $+$0.170
& -
& $+$0.306
\\
ATC H
& 12
& ($+$0.022 [$-$0.167, $+$0.151])
& ($+$0.032)
& -
& $+$0.350
\\
ATC J
& 132
& $+$0.060 [$+$0.023, $+$0.097]
& $+$0.092
& -
& $+$0.352
\\
ATC L
& 210
& $+$0.082 [$+$0.051, $+$0.112]
& $+$0.123
& -
& $+$0.342
\\
ATC M
& 38
& $+$0.064 [$+$0.031, $+$0.103]
& $+$0.112
& -
& $+$0.247
\\
ATC N
& 191
& $+$0.077 [$+$0.053, $+$0.103]
& $+$0.136
& -
& $+$0.305
\\
ATC P
& 4
& $+$0.257 [$+$0.043, $+$0.418]
& $+$0.338
& -
& ($+$0.150)
\\
ATC R
& 17
& $+$0.121 [$+$0.032, $+$0.228]
& $+$0.178
& -
& $+$0.306
\\
ATC S
& 7
& ($+$0.011 [$+$0.000, $+$0.027])
& ($+$0.022)
& -
& $+$0.200
\\
\midrule
Presumed negatives (mixed classes)
& 658
& -
& -
& $-$0.018
& $+$0.386
\\
\bottomrule
\end{tabular}%
}
\caption{
\benchmarkname-Ext results on the 1{,}959 scored pairs from twelve
first-level ATC groups (A, C, D, G, H, J, L, M, N, P, R, and S). $\Delta$ denotes
\methodname minus LLM-only. F1, recall, and FPR are computed on answered evaluations.
Parentheses mark paired-bootstrap differences whose 95\% interval includes zero.
\textsc{Pair-level} and the ATC rows contain only positive pairs, so FPR is undefined
there; the final row contains only the presumed negatives, so F1 and recall are undefined.
}
\label{tab:app_ext}
\end{table*}

Pooled answered F1 rises from
0.796 to
0.897, recall from
0.700 to
0.850, and abstention from
0.129 to
0.492. The F1 gain is significant for GPT-4o, GPT-5.4, Gemini 2.5 Flash, and Llama 3.3 70B, but not for Grok 4.3.

ATC rows contain positives only, so their F1 changes reflect recall rather than
within-class discrimination; ten of the twelve are significant.

The coverage-regime breakdown is more informative for the central diagnosis.
\textsc{Drug-level} is the only regime in which routing significantly lowers
answered-pair F1, by
$-$0.130 [$-$0.182, $-$0.082]. Recall falls by
0.168 while abstention rises by
0.386. By contrast, the
other three coverage regimes show positive F1 changes.

The extension uses entity-index routing. We re-stratify the existing predictions
under the main record rule, which places 87 of the 2{,}101 sampled pairs in
different regimes; the model prompts and predictions remain those of the
entity-index runs. Among the
646 scored pairs that are \textsc{Drug-level} under the record rule,
$\Delta$F1 remains
$-$0.122 [$-$0.174, $-$0.074]. Without a direct record, the probe's
error on the cases both methods answer differs from LLM-only's by
$+$0.013 [$-$0.000, $+$0.027]; the interval does not establish a
shared-case accuracy advantage. Its
selective risk differs from LLM-only's risk at its own coverage by
$-$0.029 [$-$0.045, $-$0.013]:
the extension also shows an answered-risk difference consistent with selective
answering, while the contrast cannot separate case selection from changes in
predictions on the methods' own answered sets.

\end{document}